\documentclass{article}
\usepackage{arxiv}

\usepackage[utf8]{inputenc} 
\usepackage[T1]{fontenc}    
\usepackage{hyperref}       
\usepackage{url}            
\usepackage{booktabs}       
\usepackage{amsfonts}       
\usepackage{nicefrac}       
\usepackage{microtype}      
\usepackage{lipsum}		
\usepackage{graphicx}
\usepackage{natbib}
\usepackage{doi}
\usepackage{graphicx}

\usepackage{amsmath,amsfonts,bm}

\def\eqref#1{equation~\ref{#1}}

\def\1{\bm{1}}

\DeclareMathAlphabet{\mathsfit}{\encodingdefault}{\sfdefault}{m}{sl}
\SetMathAlphabet{\mathsfit}{bold}{\encodingdefault}{\sfdefault}{bx}{n}

\DeclareMathOperator*{\argmax}{arg\,max}

\usepackage{hyperref}
\usepackage{url}
\usepackage{amsmath}
\usepackage{amsthm, amssymb}
\usepackage{amssymb,latexsym,graphicx,array,float}
\usepackage{algorithm, algorithmic}
\usepackage{amsfonts}
\usepackage{tabularx}
\usepackage{wrapfig}
\usepackage{subcaption}
\usepackage{booktabs}
\usepackage{longtable}
\usepackage{multirow}
\usepackage{siunitx}
\usepackage{seqsplit}

\newtheorem{theorem}{Theorem}

\newtheorem{corollary}{Corollary}
\newtheorem{definition}{Definition}

\newtheorem{assumption}{Assumption}

\title{ChemSteer: Controllable Molecular Generation via Locally Linear Steering in Chemical Language Models}
\date{} 					

\author{ 
    Sathvika ~Anand \\
    	Department of Computer Science\\
    	University of California, Santa Barbara\\
    	Santa Barbara, CA 93106 \\
    	\texttt{sathvika@ucsb.edu} \\
    	\And
    \href{https://orcid.org/0000-0002-7498-2778}{\includegraphics[scale=0.06]{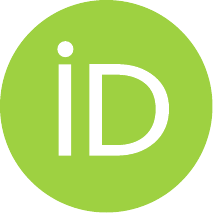}\hspace{1mm}Callie N. ~Sardina} \\
	Department of Computer Science\\
	University of California, Santa Barbara\\
	Santa Barbara, CA 93106 \\
	\texttt{calliesardina@ucsb.edu} \\
	\And
	\href{https://orcid.org/0000-0002-1997-7140}{\includegraphics[scale=0.06]{orcid.pdf}\hspace{1mm}Ambuj K.~Singh} \\
	Department of Computer Science\\
	University of California, Santa Barbara\\
	Santa Barbara, CA 93106 \\
	\texttt{ambuj@ucsb.edu} \\
}

\begin{document}
\maketitle

\begin{abstract}
    The Linear Representation Hypothesis (LRH) holds that concepts are encoded along linear directions in the activation space of pretrained models. It was formulated for semantic concepts in natural language, where a concept and its negation define a natural axis. Chemical properties are more complex because they are determined by valence, ring systems, scaffold symmetries and synthesizability constraints. As such, a single global direction cannot control these properties across the entire expanse of chemical space. We argue that property control in chemical language models is better described as locally linear because the representation manifold is curved, so a linear direction is valid only within a limited neighborhood, and different structural families require different directions. We test this directly and find that the angle between local steering directions increases systematically as the chemical similarity between their molecular neighborhoods decreases, across datasets and properties. This motivates ChemSteer, which uses spectral co-clustering to partition molecules into locally linear regions and latent dimensions into incoherent subspaces simultaneously, extracts a steering direction within each region, and superposes them into a single global vector with exactly zero interference. We validate on QM9, ZINC250K, MOSES and ChEMBL. ChemSteer increases QED to 0.92--0.95, reduces synthetic accessibility to $\approx 1.5$, and steers effectively toward higher LogP, without retraining or fine-tuning.
\end{abstract}


\section{Introduction}

The computational discovery and design of novel small molecules as therapeutic candidates represent a paramount challenge in machine learning, primarily due to the astronomical scale of the chemical search space. The technical difficulty is compounded by the necessity of solving a high-dimensional, multi-objective optimization problem; a viable drug candidate must not only bind with high specificity to a biological target but also satisfy stringent constraints regarding toxicity, metabolic stability, and synthetic accessibility \citep{hoogeboom2022equivariantdiffusionmoleculegeneration}. Traditional high-throughput screening methods often fail to navigate this non-convex landscape effectively, leading to high attrition rates in the drug development pipeline. Generative AI and geometric deep learning offers a promising path forward by representing molecular structures within structured subspaces.

Our work builds on two central ideas in machine learning: incoherent subspaces and linear representations. Incoherent subspaces rely on the geometric property that vectors from different subspaces are approximately orthogonal, enabling high-dimensional superposition where a single global vector can encode many local constituents as distributed representations \citep{Kleyko_2022, Tropp2004GreedIG}. This perspective underlies the ``Superposition Hypothesis'' in LLMs \citep{elhage2022toymodelssuperposition}, where the residual stream acts as a high-dimensional container storing many semantic features in superposition. To preserve fidelity, models learn to embed features into nearly orthogonal (incoherent) subspaces \citep{yu2023whiteboxtransformerssparserate}. From this view, transformer attention can be interpreted as dynamic projection operators that regulate information density by filtering the global state to recover relevant subspaces with high precision. The second foundation is the Linear Representation Hypothesis (LRH), which posits that semantic and functional concepts in pretrained LLMs are encoded along approximately linear directions in representation space. We expand upon the LRH in the chemical space, and motivate the need for local rather than global LRH instantiations.

The LRH holds for semantic concepts in natural language, where a concept and its negation define the two ends of an axis, and linear interpolation between them is meaningful. Even within language the assumption is not universal. Cyclic concepts such as days of the week or months of the year have been found to occupy curved rather than linear structures \citep{engels2025languagemodelfeaturesonedimensionally}. For example, steering from January toward October along a straight line does not correspond to traversing the calendar, though steering between adjacent months approximates it well, in the same way that a short chord approximates an arc.
Similarly, chemical properties are more complex than semantic concepts with natural opposites. They are emergent consequences of atomic composition, connectivity, ring systems, functional-groups, etc., and any change to a molecule must respect valence and chemical validity. Hence, a single direction across the expansive chemical activation space cannot increase a given property uniformly while remaining feasible. If the manifold on which these properties vary smoothly is curved, then a linear direction is a tangent approximation valid only near the point where it was estimated, and the distance over which it remains valid is set by the local curvature.

 We find that the LRH holds locally in chemical datasets (at least for the three properties we examine) and degrades with distance (the steering magnitude after a certain distance). The practical consequence is that a method should partition the representation space into regions where local linear directions suffice. This is precisely the design of ChemSteer, with spectral co-clustering partitioning the molecules (which region of the manifold) and latent dimensions (which coordinates carry the property signal there) simultaneously.

Existing ML methods for small molecules define a latent space using training data for the desired properties. Our proposed method relies on the representation of small molecules in the high dimensional spaces from a pre-trained LLM. There is no need for compression; the power of the method emerges due to a hierarchy of representations: first incoherent subspaces and then linear vectors for chemical properties of interest. 
We show that property-specific directions defined locally within individual subspaces can be superposed into a single global direction. Leveraging these results, we introduce a post hoc method to improve target properties without retraining or fine-tuning the underlying generative model.
Our thesis is that molecular property control in pretrained chemical language models is better described by locally linear directions associated with distinct regions of representation space, and that a joint partition of molecules and latent dimensions can identify and compose these directions into an effective global intervention. We develop a theoretical framework for this partitioning, establish conditions for exact recovery and conditional optimality, and empirically investigate the geometric and chemical structure of the resulting subspaces.
Our main contributions are as follows: 
\begin{itemize}
    \item We argue that the LRH, formulated for semantic concepts in language, describes chemical property control only locally, because the representation manifold is curved (Section~\ref{sec:curvature}). We test this directly, showing that the angle between local steering directions grows systematically as the chemical similarity of their molecular neighborhoods decreases (Section~\ref{sec:piecewise-test}).
    \item We develop a theoretical framework for joint molecule–coordinate partitioning. We prove that, under explicit assumptions, bipartite spectral co-clustering exactly recovers the paired affinity partition. We further show that this partition globally maximizes aggregate cluster-local contrastive separation when the affinity structure satisfies aligned block LRH, providing a foundation for composing locally estimated steering directions.
    \item We validate our framework on multiple molecular objectives, and benchmark against similar approaches (Section \ref{sec: exp results}). ChemSteer achieves consistent improvements on QM9, ZINC250K, MOSES, and ChEMBL, increasing QED to the 0.92–0.95 range (0.04 - 0.30 absolute improvement upon baselines), reducing synthetic accessibility (SA) to $\approx$ 1.5 (vs. 1.8–2.5 for baselines), and most effectively steering towards increased LogP values. 
    
\end{itemize}

\section{Related Work}

Prior approaches have shown molecular property control via latent space traversal in pretrained generative models \citep{du2023ChemSpacE, wei2024navigatingchemicalspacelatent}. ChemSpacE \citep{du2023ChemSpacE} frames molecular property optimization in the latent space of a variational autoencoder. ChemFlow \citep{wei2024navigatingchemicalspacelatent} models property optimization as a continuous latent vector field, allowing nonlinear and state-dependent directions. LIMO \citep{LIMOeckmann2022}, optimizes properties via latent gradient directions. These methods assume a single coherent latent space. We show that molecular representations decompose into incoherent subspaces, each with its own locally linear property structure.

The application of pre-trained LLMs to the chemical sciences marks a transition from traditional quantitative structure-property relationship (QSPR) modeling to a more flexible, linguistic understanding of molecular data. Chemical Language Models (CLMs) treat molecular representations, most commonly SMILES (Simplified Molecular Input Line Entry System) strings, as a specialized language, using transformer architectures and self-supervised pre-training on large molecular repositories to learn the underlying ``grammar'' of chemical structure \citep{chithrananda2020chembertalargescaleselfsupervisedpretraining, fabian2020molecularrepresentationlearninglanguage}. 
By pre-training on millions of unlabeled molecules, models like MolFormer develop a structured latent space where chemical similarity maps geometric proximity \citep{ross2022largescalechemicallanguagerepresentations}. Representations can then be fine-tuned for specific tasks, often requiring much less labeled data than traditional supervised methods. Recently, multi-modal models have aligned chemical structures with natural language. \citet{Deng_2025} introduce ChemLML, a modular adapter-based framework that links pretrained language models with molecular generators to enable text-guided molecule design while preserving domain-specific embedding spaces \citep{edwards2022translationmoleculesnaturallanguage}.  

Recent advances in latent flow-based models demonstrate the utility of mapping discrete molecular entities into continuous latent spaces, where generative trajectories are modeled as smooth flows that respect the synthesizable frontier \citep{haddad2025targeted, wei2024navigatingchemicalspacelatent}. Equivariant Diffusion Models generate molecular structures by treating atoms as particles in 3D space, ensuring that the learned representations remain invariant to global rotations and translations \citep{GANGWAL2024103992, hoogeboom2022equivariantdiffusionmoleculegeneration}. Human-in-the-loop interpretability is addressed by platforms like ChemSpacE, which provide interactive frameworks for exploring these high-dimensional manifolds and identifying optimized candidates within specific structural ``neighborhoods" \citep{du2023ChemSpacE}. Furthermore, Graph Neural Networks (GNNs) continue to serve as a foundational predictive backbone, modeling the topological connectivity of atoms to predict properties without the ``brittleness" associated with string-based tokenization \citep{STOKES2020688}. Concurrent work by \citep{Dimitrievikj2025.09.24.678080} applies contrastive activation addition to molecular generation, showing that a single global steering direction can be insufficient. They address this with a state-dependent vector field that recomputes the intervention direction from nearby contrastive examples. In contrast, ChemSteer models locality in the representation space itself, enabling a static inference-time intervention that retains multiple local directions and explains why local steering is needed in chemical space.

\section{Molecular Representations and Incoherent Subspaces}

\subsection{Local Linearity and Heterogeneity in Molecular Representation Space}
\label{sec:curvature}

Let $h\in\mathbb{R}^d$ be the representation of a molecule and $y$ a chemical property. The LRH posits that a property can be controlled by a single direction $v$ throughout the representation space and motivates dataset-wide contrastive activation directions. However, this global approximation need not hold uniformly across a heterogeneous molecular representation space.
Suppose molecules populate a manifold $\mathcal{M}\subset\mathbb{R}^d$, and that $y$ varies smoothly along it. The local direction of steepest property increase is given by the Riemannian gradient, $v(h)=\nabla_{\mathcal{M}}y(h) =P_{T_h\mathcal{M}}\nabla y(h)$, where $T_h\mathcal{M}$ is the tangent space at $h$ and $P_{T_h\mathcal{M}}$ is the corresponding orthogonal projection. The resulting direction can vary across the representation space for two distinct reasons, either the local tangent space may change with position, reflecting variation in representation geometry, or the property gradient may change within a fixed tangent space, reflecting nonlinear property dependence. Thus, even on a flat representation manifold, a nonlinear property may require different local steering directions. Geometric variation further contributes to the failure of a single global direction. To independently assess geometric variation in molecular representation space, we analyze local tangent spaces across clusters and find that their orientations vary systematically with inter-cluster distance across all four datasets (Appendix \ref{Appdx:tangent_variation}). These results provide independent evidence that variation in representation geometry contributes to the limitations of a single global steering direction.

This motivates a piecewise-linear approximation in which each region of the representation space admits its own locally effective steering direction. Rather than requiring one direction to generalize across chemically distinct regions, ChemSteer identifies local molecular clusters and estimates a separate contrastive activation direction within each cluster. The resulting directions can be applied within their corresponding regions and combined through the disjoint latent-coordinate supports constructed by spectral co-clustering.
We investigate the geometric contribution to this motivation independently of property-gradient variation in Section~\ref{sec:piecewise-test}. We estimate local tangent subspaces directly from molecular representations and measure their angular divergence across clusters. Their separation increases with inter-cluster distance across all four datasets, providing evidence of systematic variation in local representation geometry (Section~\ref{sec:piecewise-test}, Figure~\ref{fig:angle-tanimoto}).

\subsection{Optimization Problem Formalization}
\label{sec:theory}

Let $H \in \mathbb{R}^{N\times d}$ be the representation matrix, with row $h_i^\top = H_{i,:}$ the $d$-dimensional latent representation of molecule $i \in [N]$, and let $y \in \mathbb{R}^N$ be the property vector (LogP, QED, or SA) with $y_i$ the target value for molecule $i$. Fix the number of subspaces $k \in \mathbb{N}$ as a hyperparameter. For $D \subseteq [d]$ and $h \in \mathbb{R}^d$, write $h|_D \in \mathbb{R}^{|D|}$ for the coordinate restriction of $h$ to $D$.
For a molecule-to-subspace assignment $\pi_C: [N] \to [k]$ (inducing row partition $C_j = \pi_C^{-1}(j)$) and a dimension-to-subspace assignment $\pi_D: [d] \to [k]$ (inducing column partition $D_j = \pi_D^{-1}(j)$), let $S_j = \mathrm{span}\{e_l : l \in D_j\}$; disjoint $D_j$ give $S_j \cap S_{j'} = \{0\}$ and hence subspace incoherence $\epsilon = \|P_{S_j}P_{S_{j'}}\|_{op} = 0$.

The local objective is computed as the difference of means of the top and bottom quartile representations with respect to a given property value (we use the contrastive activation addition (CAA) approach defined in Appendix \ref{Appdx: local obj} \cite{subramani-etal-2022-extracting}). Substituting the closed form of Equation \ref{eq:caa-optimal} into the per-cluster objective and summing gives a  combinatorial outer problem over partitions:
\begin{equation}
\label{eq:subspace-opt-caa}
    \max_{\pi_C,\, \pi_D} \ \mathrm{Sep}(\pi_C, \pi_D) := \sum_{j=1}^k
    \big\|(\mu_j^+ - \mu_j^-)\big\|_2,
\end{equation}
subject to $\biguplus_j C_j = [N]$, $\biguplus_j D_j = [d]$ (disjoint partitions), and non-degeneracy $|C_j| \geq c_{\min}$, $|D_j| \geq d_{\min}$ (with $C_j^+, C_j^-$ each required to meet a minimum class size $c_{\min}^{\pm}$ for the local objective to be well-defined). The resulting joint partitioning problem is combinatorial and involves coupled discrete assignments of molecules and latent dimensions. 

The optimization problem posed in Equation \ref{eq:subspace-opt-caa} is to find the partition that maximizes the aggregate locally attainable contrastive separation, providing a piecewise-linear formulation of property control.
This is a localized version of the Linear Representation Hypothesis, where the property is a linear function of the coordinates within a given subspace. ChemSteer proceeds in three steps: (1) extracting cluster-local steering directions, (2) composing them into a global direction, and (3) injecting the resulting vector during generation (Section \ref{sec: method}). It uses spectral co-clustering partitions the representation space using only the representation $H$ (via a nonnegative affinity $A = g(H)$), and it never observes $y$. Therefore, it is an unsupervised heuristic for this problem. In general, the supervised case would result in a different partition, but Sections \ref{sec:solver} gives the precise condition under which the supervised and unsupervised methods align.

\subsection{Exact Recovery and Conditional Optimality via Spectral Co-clustering}
\label{sec:solver-main}

Let $A \in \mathbb{R}^{N \times d}_{\geq 0}$ be the nonnegative affinity for spectral co-clustering (in our implementation, this is an element-wise nonnegative transform of $H$). Note that this is distinct from the signed $H$ used to compute $\mu_j^+, \mu_j^-$. We next establish conditions under which spectral co-clustering recovers the structural partition of the affinity matrix and, under an additional alignment condition, yields an optimal solution to the supervised separation objective in Equation \ref{eq:subspace-opt-caa}. 

\begin{theorem}[Exact recovery]
\label{thm:recovery}
Under Assumptions~\ref{Assump: block structure}--\ref{Assump: non-degenerate} (Appendix \ref{Appdx: assumptions}), the
procedure (S1)--(S4) exactly recovers the paired block partition
$\pi^\star = (\pi_C^\star, \pi_D^\star)$ induced by $A$'s block structure, up to a
global relabeling of cluster indices. The recovered partition is feasible for
Equation \ref{eq:subspace-opt-caa}.
\end{theorem}

The proof is provided in Appendix~\ref{Appdx:proof}. Theorem~\ref{thm:recovery} applies to the nonnegative affinity $A=g(H)$ supplied to spectral co-clustering, not necessarily to the potentially signed representation $H$ itself; only $A$ must exhibit the assumed block structure. The joint degree-scaled embedding clusters molecules and dimensions together, ensuring consistent labels for the paired partitions $(C_j,D_j)$ required by downstream CAA steering. Independent clustering could recover both partitions with different label permutations, incorrectly pairing molecules with latent-coordinate subspaces.

Theorem~\ref{thm:recovery} guarantees recovery of the affinity partition, but its optimality for property steering requires the additional following alignment condition. Our empirical validations in Section \ref{sec:piecewise-test} and Appendix \ref{sec: sep gen} constitute evidence that aligned block LRH holds approximately in CLMs on the four benchmark datasets we study.
 
\begin{definition}[Aligned Block LRH]
\label{def:aligned}
Let $\pi^\star$ denote the paired block partition recovered from $A$ under Assumptions~\ref{Assump: block structure}--\ref{Assump: non-degenerate}. We say that aligned block LRH holds if
\[
\pi^\star \in \argmax_{\pi_C,\pi_D}
\mathrm{Sep}(\pi_C,\pi_D).
\]
\end{definition}

\begin{corollary}[CAA optimality under aligned block LRH]
\label{cor:caa-opt}
Under the assumptions of Theorem~\ref{thm:recovery} and aligned block LRH, the recovered clusters' CAA directions jointly attain the maximum feasible separation $\mathrm{Sep}(\pi^\star)=\max_{\pi_C,\pi_D}\mathrm{Sep}(\pi_C,\pi_D)$.
\end{corollary}

Further discussion of Corollary \ref{cor:caa-opt} is provided in Appendix~\ref{Appdx: cor-opt discussion}.

\subsection{Molecular Scaffolds, Symmetry, and Spectral Co-clustering}
\label{sec:clustering}

Small molecules are organized into scaffolds, groups of structurally related compounds that share a common core  but may differ by functional-group substitutions, ring modifications, or stereochemical variations. These scaffold-preserving modifications introduce structural regularities that pretrained CLMs may capture in their learned representations. We hypothesize that spectral co-clustering can recover aspects of this organization by grouping molecules according to shared patterns of latent-coordinate activation.

\paragraph{Spectral co-clustering.} 
Spectral co-clustering \citep{spectralcocluster} operates on the bipartite graph between molecules (rows) and latent representation dimensions (columns), partitioning both according to the spectral structure of the normalized adjacency matrix. Molecules that co-activate similar latent dimensions are grouped together, and the resulting clusters align with chemical scaffolds rather than arbitrary partitions (see Appendix~\ref{Appdx: spectral co-cluster}). 
This joint partition provides the structure needed for ChemSteer's piecewise-linear steering framework. The row partition identifies molecular groups within which local property directions can be estimated, while the column partition assigns disjoint latent-coordinate supports to these groups. Under aligned block LRH, these structural partitions also correspond to those maximizing local property separation.
Incoherence follows from the column partition. Each latent dimension is assigned to exactly one cluster, so the subspaces $\mathcal{S}_k = \mathrm{span}\{e_l : l \in D_k\}$ have disjoint coordinate supports and are therefore mutually orthogonal, giving worst-case operator-norm overlap $\varepsilon = \|P_iP_j\|_{\mathrm{op}} = 0$ exactly, for any dataset. This supplies exactly the incoherence required by the superposition argument in Section~\ref{sec: method}, Step 2.

Under explicit block-structure, connectivity, and non-degeneracy assumptions, we establish exact recovery of the affinity partition (Theorem \ref{thm:recovery}).
We show that the recovered partition is aligned with the optimal structure for locally linear steering (Corollary \ref{cor:caa-opt}). Appendix \ref{sec: sep gen} confirms that this holds for our chemical datasets. This evidence, together with the following analysis, and the results in Tables \ref{tab:zinc_qm9} and \ref{tab:chembl_moses} confirm the optimality and effectiveness of local steering in the incoherent subspaces defined by spectral co-clustering. We now present the rest of the evidence in turn.

\paragraph{Spectral co-clustering yields meaningful clusters.} 
\label{sec: co-cluster analysis}

Table~\ref{tab:cluster-stats} summarizes cluster quality across datasets. The majority of scaffolds appear in only one cluster, and spectral co-clustering produces far fewer scaffold--cluster edges across the bipartite cut than random assignment, indicating non-trivial alignment. Within-cluster Tanimoto similarity and Levenshtein edit distance confirm that clusters group chemically similar molecules (Appendix~\ref{Appx: cluster analysis}, Table~\ref{tab:cluster-tanimoto}; Figure~\ref{fig:example_cluster_molecules}). Clusters reflect structural patterns, scaffold symmetries, and chemical property likeness, eliciting effective steering.

\begin{table}[htbp]
\centering
\caption{Spectral co-clustering quality statistics per dataset. ``Var" is the average fraction of within-cluster variance captured by the dominant eigenvector; ``Cluster-Specific Scaf" is the percentage of scaffolds appearing in only one cluster; ``Scaf/Cluster" is the average number of unique scaffolds per cluster; ``Cut" and ``Cut (R)" are edges crossing the bipartite scaffold--cluster cut for spectral co-clustering and random assignment, respectively. Full distributions are in Appendix~\ref{Appx: cluster analysis}.}
\begin{tabular}{lccccc}
\hline
 & Var $\%$ $\uparrow$ & Cluster-Specific Scaf $\%$ $\uparrow$ & Scaf/Cluster & Cut $\downarrow$ & Cut (R) \\
\hline
chEMBL  & 42.06 & 94.5 & 53 & \textbf{1777}  & 14791 \\
moses   & 65.26 & 87.6 & 65 & \textbf{4556}  & 14972 \\
qm9     & 44.04 & 69.0 & 32 & \textbf{8817}  & 13365 \\
ZINC    & 43.30 & 91.7 & 55 & \textbf{3258}  & 14916 \\
\hline
\end{tabular}
\label{tab:cluster-stats}
\end{table}

\subsection{Local Steering Directions Vary With Chemical Structure}
\label{sec:piecewise-test}
 
Section~\ref{sec:curvature} predicts that local steering directions should diverge systematically as their molecular neighborhoods become chemically dissimilar. We test this directly, and detail our experimental setup in Appendix \ref{Appdx: steering direction experiment}.
For each dataset and property we compute the pairwise angle between every pair of cluster-local CAA directions (computed in the full dense space, without coordinate restriction) and the cross-cluster average Tanimoto similarity over 20 sampled molecules per cluster.  Table~\ref{tab:piecewise-linearity} reports the results for piecewise linearity of steering directions. The correlation is negative in every dataset--property pair, meaning that chemically similar clusters steer in more similar directions. On QM9 the effect is strongest ($r = -0.31$ to $-0.39$); on MOSES it is weaker but consistent ($r = -0.08$ to $-0.17$). 
The magnitude is modest with $r^2 \approx 0.10$ on the strongest pairs, so chemical similarity accounts for roughly a tenth of the variance in angular divergence. This is expected since Tanimoto similarity is a rough proxy for position on the representation manifold, cluster directions are estimated from tens of molecules in $4096$ dimensions, and much of the residual variance is estimation noise. The important finding is the monotonic relationship since estimation noise perturbs directions in random directions and cannot produce this consistent dependence on chemical similarity.

\begin{figure}[t]
    \centering
    \includegraphics[width=0.7\linewidth]{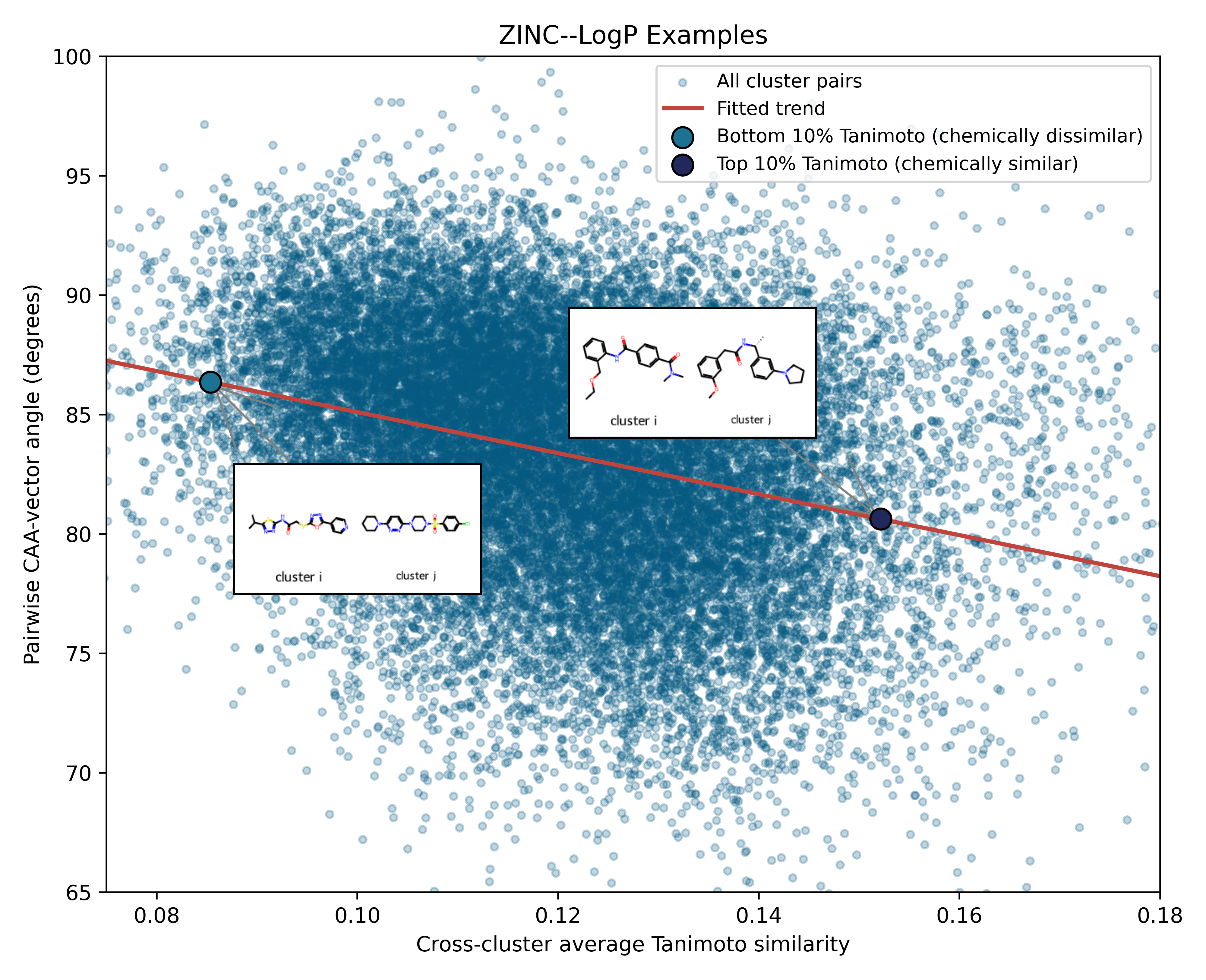}
    \caption{Local steering directions rotate with chemical position, shown for LogP on ZINC. Each point is one of the $23{,}436$ cluster pairs, plotted by the angle between the two clusters' local CAA directions against the average cross-cluster Tanimoto similarity of their molecules. Insets show a representative molecule from each cluster for one pair drawn from the top and bottom $10\%$ of chemical similarity. The fit falls from $88^\circ$ to $74^\circ$ across the observed range of chemical similarity.}
    \label{fig:angle-tanimoto}
\end{figure}

\begin{table}[t]
\centering
\caption{Local steering directions become more similar as chemical similarity increases. Mantel $p$-values use joint row/column permutations to account for pairwise dependence. Residualizing both measures against $\min(N_i,N_j)$ confirms the relationship is not from smaller-cluster estimation noise.}
\label{tab:piecewise-linearity}
\small
\setlength{\tabcolsep}{5pt}
\begin{tabular}{llrrrrr}
\toprule
Dataset & Prop. & Pairs & Mean $\theta$ ($^\circ$) &
Pearson $r$ & Mantel $p$ & Partial $r$ \\
\midrule
ChEMBL & LogP & 30381 & 80.87 & $-0.14$ & $<0.001$ & -0.28 \\
       & QED  & 28680 & 84.22 & $-0.05$ & $<0.001$ &  -0.15 \\
       & SA   & 17578 & 85.86 & $-0.02$ & 0.550 & -0.06 \\
\midrule
MOSES  & LogP & 16836 & 81.17 & $-0.141$ & $<0.001$  & $-0.16$ \\
       & QED  & 17578 & 85.77 & $-0.075$ & $0.020$  & $-0.07$ \\
       & SA   & 13530 & 82.36 & $-0.169$ & $<0.001$ & $-0.20$ \\
\midrule
QM9    & LogP & 31626 & 81.04 & $-0.390$ & $<0.001$ & $-0.43$ \\
       & QED  & 29161 & 86.72 & $-0.321$ & $<0.001$ & $-0.34$ \\
       & SA   & 16836 & 85.60 & $-0.311$ & $<0.001$ & $-0.32$ \\
\midrule
ZINC   & LogP & 23436 & 83.34 & $-0.30$ & $<0.001$ & -0.29 \\
       & QED  & 30381 & 87.03 & $-0.27$ & $<0.001$ & -0.27 \\
       & SA   & 6670 & 83.99 & $-0.05$ & 0.390 & 0.03 \\
\bottomrule
\end{tabular}
\end{table}

Figure~\ref{fig:angle-tanimoto} shows the result for LogP on ZINC. Each of the cluster pairs is plotted by the angle between its two local steering directions against the Tanimoto similarity of the molecules. The fit falls from $88^\circ$ for the least similar pairs to $74^\circ$ for the most similar. Clusters containing similar molecules steer in more nearly parallel directions. Table~\ref{tab:piecewise-linearity} reports the same analysis across all datasets and properties. 
We also see in this geometrically in Appendix~\ref{Appdx: dataset global versus composite sparse} where we compare the composite ChemSteer vector against  a single global CAA direction computed over the whole dataset. The cosine similarities fall between $0.44$ and $0.68$ across datasets and properties, which is what a piecewise-tangent approximation should look like relative to a single chord across the same curved surface.

The two null results are, explicably, both on SA. Across datasets, the SA partial correlation tracks scaffold purity (Table~\ref{tab:cluster-stats}) monotonically: QM9 ($69.0\%$ of scaffolds in a single cluster, $r_{\mathrm{partial}} = -0.32$), MOSES ($87.6\%$, $-0.20$), ZINC ($91.7\%$, $+0.03$) and ChEMBL ($94.5\%$, $-0.06$). No such ordering holds for LogP or QED. This is expected because SA is computed from scaffold-level features, so it is close to a function of the scaffold alone, whereas LogP varies with substituents within a fixed scaffold and QED is a composite of six descriptors. A scaffold-coherent cluster is therefore a more SA-homogeneous cluster. Steering remains effective because even small directions in embedding space have nuanced control. Even though here the directions do not vary because chemical similarity remains high, this does not impact the steering capacity of the directions.  

\section{ChemSteer}
\label{sec:chemsteer}

\begin{figure}[htbp]
    \centering
    \includegraphics[width=0.70\linewidth]{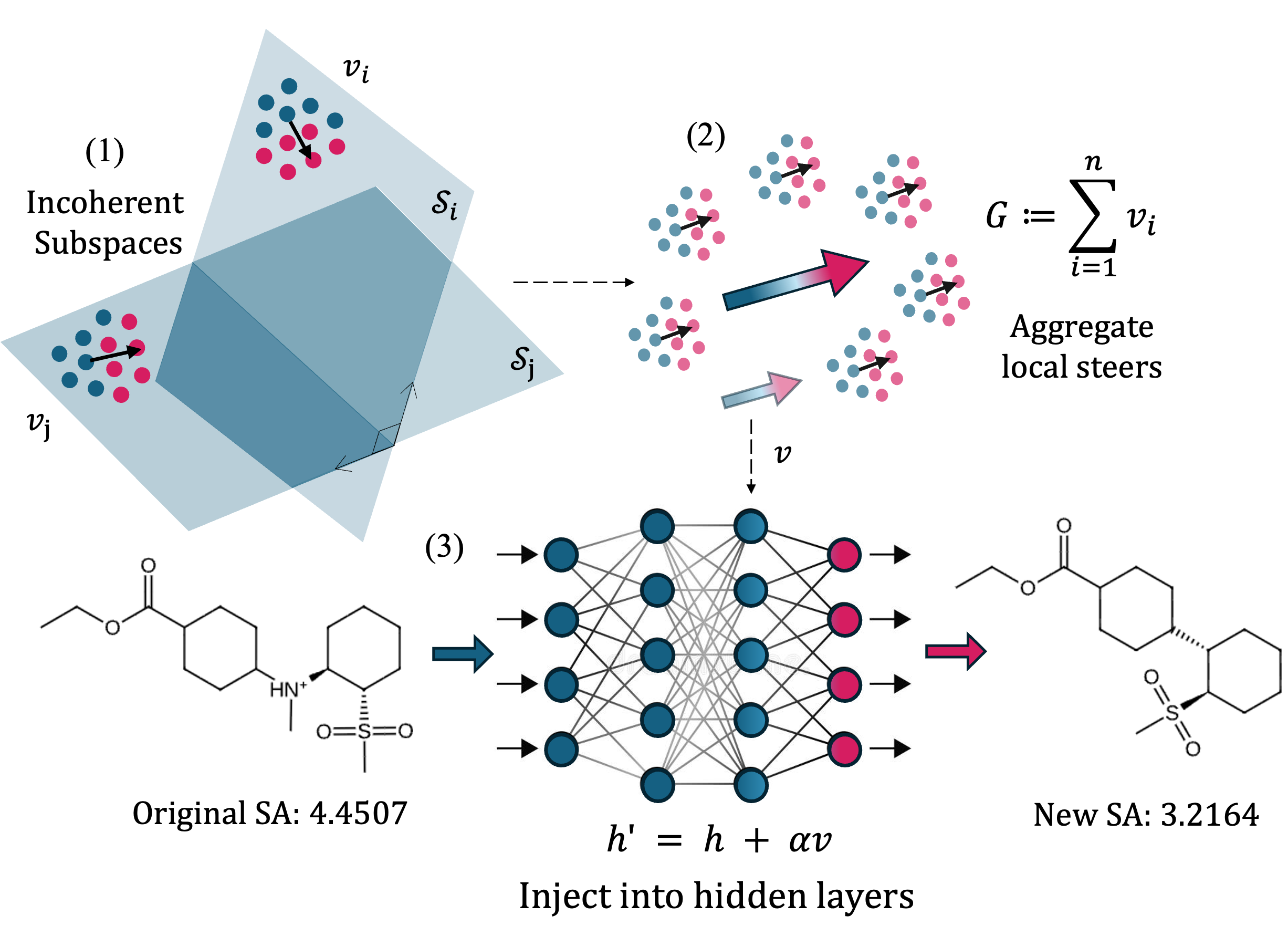}
    \caption{\textbf{ChemSteer pipeline.} (1) Local steering vector extraction for each incoherent subspace identified via spectral co-clustering. (2) Superposition of local steering vectors. (3) Steered molecular generation via injection into the hidden-state activations of SmileyLlama at layer 24.}
    \label{fig:methods}
\end{figure}

ChemSteer operates in a post-hoc manner on pretrained models without additional model training or fine-tuning. Figure \ref{fig:methods} illustrates our pipeline, and we detail each step in Section \ref{sec: method}.

\subsection{Model, Datasets, and Molecular Representations}
\label{sec:setup}
We evaluate ChemSteer on SmileyLlama, a LLaMA-3 variant pretrained on SMILES strings for molecular generation \citep{cavanagh2026smileyllamamodifyinglargelanguage}, and on GPT-2 as a secondary baseline.
We use standard chemical benchmarking datasets: ZINC250K \citep{zinc}, MOSES \citep{polykovskiy2020molecularsetsmosesbenchmarking}, QM9 \citep{Ramakrishnan2014QuantumCS}, and ChEMBL \citep{chembl}. ChEMBL and MOSES contain diverse, real small molecules with varying properties, designed to span broad chemical space. ZINC250K is large and structurally diverse, whereas QM9 has limited structural diversity and covers only a subset of chemical space. 
Each molecule is represented as a SMILES string and encoded by SmileyLlama into a $4096$-dimensional latent vector $z \in \mathbb{R}^{4096}$, obtained by averaging token-level hidden states from a designated layer.
We extract representations from layer 24 since steering is most effective in intermediate transformer layers, which encode rich feature representations, while earlier layers capture low-level information and later layers offer limited control~\citep{rogers2020primerbertologyknowbert, subramani-etal-2022-extracting}. We provide a layer ablation in Appendix \ref{Appx: layers}, and give a sensitivity analysis on the number of clusters in Appendix \ref{Appdx: k sensitivity}.
 
\subsection{ChemSteer Pipeline}
\label{sec: method}

\textbf{ChemSteer Step 1: Incoherent Subspace Formation.}
\label{sec: incoherent subspaces}
We apply spectral co-clustering \citep{spectralcocluster} to the molecular representations to identify incoherent subspaces $\{S_k\}_{k=1}^n \subset \mathbb{R}^d$. Co-clustering captures the bipartite structure between molecules and latent dimensions, yielding localized, chemically coherent regions of latent space. Dimensions irrelevant to each cluster are zeroed out, giving disjoint coordinate supports with exactly $\epsilon = 0$.

Let $\mathcal{S}_1,\dots,\mathcal{S}_n$ be subspaces of $\mathbb{R}^d$, and let $P_k\in\mathbb{R}^{d\times d}$ denote the orthogonal projector onto $\mathcal{S}_k$.
Assume the following \emph{operator-norm overlap} (subspace incoherence) condition: $\exists \epsilon\in[0,1)$ s.t.
\begin{equation}\label{eq:op-overlap}
\forall i\neq k,\qquad \|P_k P_i\|_{\mathrm{op}} \le \epsilon, \text{ where } \|A\|_{\mathrm{op}} = \sup_{\|x\|=1} \|Ax\|.
\end{equation}

Equation \ref{eq:op-overlap} bounds the maximum energy leakage of projection of a vector from one subspace to another. In high-dimensional spaces, incoherence allows distinct features to coexist in superposition while being recoverable via projection. Spectral co-clustering yields $\varepsilon = 0$ by construction (Section~\ref{sec:clustering}). 
At $\epsilon = 0$, the bound in Equation \ref{eq:final-bound} is tight: $P_k G = v_k$ exactly. For $\epsilon > 0$ it characterizes graceful degradation (Appendix \ref{Appdx: considerations}, Figure \ref{fig:epsilon_sweep}). Moreover, restricting each local vector to its own coordinate block preserves its direction. The cosine between $v_k$ and the component of the corresponding direction in $\mathcal{S}_k$ is $0.93$--$0.98$ across all datasets and both models (Appendix~\ref{Appdx: steering angles and model alignment}, Tables~\ref{tab: alignment} and~\ref{tab:gpt2_sparse_dense_align}), and drops under random cluster assignment (Appendix~\ref{Appx: random}).

\textbf{ChemSteer Step 2: Global steering vector from local directions.} 
\label{subsec:loc_to_glob}
For each subspace $S_k$ and target property, we extract a local steering vector via contrastive activation difference $v_k := \frac{\mu_k^+ - \mu_k^-}{\|\mu_k^+ - \mu_k^-\|},$ where $\mu_k^+, \mu_k^-$ are mean representations of the top and bottom quartile molecules (by property value) within $S_k$. 
For each $i\in\{1,\dots,n\}$, pick a unit vector $v_i\in \mathcal{S}_i$, and define $G := \sum_{i=1}^n v_i, \hat{G} := \frac{G}{\|G\|}.$
Fix index $k$. Consider projection of $\hat{G}$ onto $\mathcal{S}_k$:
$w_k := P_k \hat{G}.$
Define the \emph{normalized} projected vector
$
\tilde{w}_k := \frac{w_k}{\|w_k\|} 
= \frac{P_k \hat{G}}{\|P_k \hat{G}\|}
= \frac{P_k G}{\|P_k G\|},
$
with disjoint supports, $P_kG = v_k$ exactly. Appendix \ref{Appdx: leakage} bounds the degradation as $sim \geq 1- O(n-1)^2\epsilon^2$ when supports overlap.

\textbf{ChemSteer Step 3: Steered Generation.}
We inject the global steering vector into SmileyLlama's hidden states at layer 24 (and GPT2 layer 12): $h' = h + \alpha v$, where $\alpha > 0$ steers toward higher property values, and $\alpha < 0$ steer toward lower values. Property thresholds and $\alpha$ ablations are in Appendix \ref{Appx: thresholds}, \ref{Appx: alpha}. The coordinate blocks of $G$ correspond to the local vectors by construction in Step 2, so the $\alpha v_k$ correspond directly to the coordinates associated with property/cluster $k$, without requiring an additional projection or dictionary lookup step.  
Steering vectors are unit-normalized at construction and the composed $G$ is renormalized before applying $\alpha$ (a multiple of the model's activation-magnitude scale at the injection layer; Appendix~\ref{Appx: alpha}), so the perturbation is scaled relative to the residual stream's norm.
To encourage structural similarity between the original and steered molecules, we use a prompt-based conditional generation scheme. Given an original molecule's SMILES string, \texttt{orig\_SMILES}, we construct the prompt:
\texttt{Original SMILES: \{orig\_SMILES\} $\backslash$n Modified\ SMILES:}

Steering is applied only after this prompt, ensuring that the intervention affects molecular generation rather than prompt interpretation. This follows the design of SmileyLlama \citep{cavanagh2026smileyllamamodifyinglargelanguage}, which frames molecule generation as a prompt-completion task. 

\section{Experimental Results}
\label{sec: exp results}

We evaluate ChemSteer using SmileyLlama and GPT2 on each dataset. We compare against ChemSpacE from \citep{du2023ChemSpacE}, Gradient Flow from \citep{LIMOeckmann2022}, and ChemFlow \citep{wei2024navigatingchemicalspacelatent} (Random, Wave (supervised), Wave (unsupervised), Hamilton-Jacobi (HJ) (supervised), HJ (unsupervised), and  Fokker Planc (FP)).  Performance is measured in terms of the method's ability to increase LogP and QED, and to decrease SA. For each dataset-molecular property pair, we report the mean and standard deviation of the 100 best generated molecules. We report the overall averages for the entire generated set in Appendix \ref{Appdx: overall averages}. Table~\ref{tab:coefficients} contains the $\alpha$ coefficients for each steering vector and dataset, determined via a sweep on $\alpha$ across datasets and properties. We additionally elaborate on the performance of ChemSteer over the naive global vector and no steering baselines (Appendix \ref{Appdx: naive global} ), show that ChemSteer outperforms Gemini (Appendix \ref{Appx: gemini}).


\begin{table}[t]
\centering
\caption{Comparison of top-100 generated molecules across molecular generation methods on ChEMBL and MOSES. ChemSteer improves LogP, QED, and SA, outperforming all prior approaches. Thus, ChemSteer performs well on real-world pharmaceutically-relevant datasets.}
\label{tab:chembl_moses}
\resizebox{\textwidth}{!}{
\setlength{\tabcolsep}{3pt}
\begin{tabular}{l|ccc|ccc}
\toprule
& \multicolumn{3}{c|}{ChEMBL}
& \multicolumn{3}{c}{MOSES} \\
Model 
& logP $\uparrow$ & QED $\uparrow$ & SA $\downarrow$
& logP $\uparrow$ & QED $\uparrow$ & SA $\downarrow$ \\
\midrule
Random 
& $2.69 \pm 0.42$ & $0.85 \pm 0.02$ & $2.01 \pm 0.37$
& $1.29 \pm 0.44$ & $0.91 \pm 0.02$ & $2.33 \pm 0.35$ \\

Chemspace 
& $3.37 \pm 0.63$ & $0.85 \pm 0.02$ & $1.95 \pm 0.24$
& $2.50 \pm 0.29$ & $0.91 \pm 0.01$ & $1.80 \pm 0.22$ \\

Gradient Flow 
& $3.22 \pm 0.59$ & $0.85 \pm 0.02$ & $1.98 \pm 0.23$
& $2.72 \pm 0.39$ & $0.92 \pm 0.01$ & $1.84 \pm 0.16$ \\

Wave (spv) 
& $3.46 \pm 0.61$ & $0.84 \pm 0.02$ & $1.98 \pm 0.23$
& $2.54 \pm 0.34$ & $0.91 \pm 0.01$ & $1.83 \pm 0.21$ \\

Wave (unsup) 
& $3.40 \pm 0.61$ & $0.85 \pm 0.02$ & $1.98 \pm 0.23$
& $2.39 \pm 0.32$ & $0.91 \pm 0.01$ & $1.83 \pm 0.21$ \\

HJ (spv) 
& $3.55 \pm 0.70$ & $0.87 \pm 0.02$ & $1.92 \pm 0.20$
& $2.43 \pm 0.35$ & $0.91 \pm 0.01$ & $1.83 \pm 0.21$ \\

HJ (unsup) 
& $3.40 \pm 0.54$ & $0.80 \pm 0.03$ & $1.78 \pm 0.34$
& $2.42 \pm 0.37$ & $0.91 \pm 0.01$ & $1.82 \pm 0.16$ \\

FP 
& $3.28 \pm 0.63$ & $0.85 \pm 0.02$ & $1.94 \pm 0.29$
& $2.66 \pm 0.30$ & $0.92 \pm 0.01$ & $1.80 \pm 0.15$ \\

SmileyLlama (no steer) 
& $3.62 \pm 0.87$ & $0.87 \pm 0.03$ & $1.86 \pm 0.21$
& $3.82 \pm 0.58$ & $0.88 \pm 0.03$ & $1.93 \pm 0.13$ \\

SmileyLlama (naive steer) 
& $5.02 \pm 0.61$ & $0.86 \pm 0.03$ & $1.90 \pm 0.13$
& $3.95 \pm 0.56$ & $0.90 \pm 0.02$ & $1.92 \pm 0.12$ \\

\textbf{ChemSteer} 
& $\mathbf{5.24 \pm 1.19}$ & $\mathbf{0.94 \pm 0.10}$ & $\mathbf{1.55 \pm 0.18}$
& $\mathbf{6.68 \pm 0.64}$ & $\mathbf{0.95 \pm 0.00}$ & $\mathbf{1.50 \pm 0.08}$ \\
\bottomrule
\end{tabular}}
\end{table}


\begin{table}[t]
\centering
\caption{Comparison of top-100 generated molecules from all methods on ZINC250K and QM9. For ZINC250K, ChemSteer improves LogP, QED, and SA, outperforming prior approaches, showing the success of our method on diverse datasets with complex chemical spaces. Even in a low-complexity, non-diverse chemical space of QM9, ChemSteer achieves improvement and effective control.}
\label{tab:zinc_qm9}
\resizebox{\textwidth}{!}{
\setlength{\tabcolsep}{3pt}
\begin{tabular}{l|ccc|ccc}
\toprule
& \multicolumn{3}{c|}{ZINC250K}
& \multicolumn{3}{c}{QM9} \\
Model 
& logP $\uparrow$ & QED $\uparrow$ & SA $\downarrow$
& logP $\uparrow$ & QED $\uparrow$ & SA $\downarrow$ \\
\midrule
Random 
& $1.06 \pm 0.42$ & $0.85 \pm 0.02$ & $2.53 \pm 0.34$
& $1.17 \pm 0.34$ & $0.63 \pm 0.02$ & $1.63 \pm 0.20$ \\

Chemspace 
& $1.61 \pm 0.44$ & $0.86 \pm 0.02$ & $2.15 \pm 0.33$
& $2.05 \pm 0.40$ & $0.65 \pm 0.01$ & $1.61 \pm 0.14$ \\

Gradient Flow 
& $1.95 \pm 0.52$ & $0.86 \pm 0.02$ & $2.13 \pm 0.28$
& $2.47 \pm 0.47$ & $0.65 \pm 0.01$ & $1.52 \pm 0.15$ \\

Wave (spv) 
& $1.61 \pm 0.45$ & $0.86 \pm 0.02$ & $2.15 \pm 0.32$
& $1.88 \pm 0.36$ & $0.64 \pm 0.02$ & $1.62 \pm 0.17$ \\

Wave (unsup) 
& $1.55 \pm0.53$ & $0.87 \pm 0.02$ & $2.06 \pm 0.36$
& $2.02 \pm 0.47$ & $0.65 \pm 0.01$ & $1.89 \pm 0.29$ \\

HJ (spv) 
& $1.65 \pm 0.54$ & $0.86 \pm 0.02$ & $2.15 \pm 0.32$
& $1.88 \pm 0.36$ & $0.65 \pm 0.01$ & $1.58 \pm 0.16$ \\

HJ (unsup) 
& $1.65 \pm 0.44$ & $0.86 \pm 0.02$ & $2.19 \pm 0.33$
& $1.90 \pm 0.40$ & $0.64 \pm 0.02$ & $\mathbf{1.41 \pm 0.18}$ \\

FP 
& $1.92 \pm 0.51$ & $0.86 \pm 0.02$ & $2.09 \pm 0.33$
& $2.40 \pm 0.43$ & $0.66 \pm 0.01$ & $1.48 \pm 0.15$ \\

SmileyLlama (no steer) 
& $2.87 \pm 0.42$ & $0.88 \pm 0.04$ & $2.05 \pm 0.27$
& $1.50 \pm 0.45$ & $ 0.81 \pm 0.02$ & $2.63 \pm 0.31$ \\

SmileyLlama (naive steer) 
& $4.34 \pm 0.67$ & $0.89 \pm 0.03$ & $1.94 \pm 0.20$
& $0.54 \pm 0.66$ & $0.58 \pm 0.04$ & $2.95 \pm 0.50$ \\

\textbf{ChemSteer} 
& $\mathbf{6.82 \pm 0.71}$ & $\mathbf{0.94 \pm 0.00}$ & $\mathbf{1.54 \pm 0.10}$
& $\mathbf{2.70 \pm 0.16}$ & $\mathbf{0.92 \pm 0.01}$ & $1.61 \pm 0.17$ \\
\bottomrule
\end{tabular}}
\end{table}

\textbf{ChemSteer Outperforms on Real-World Drug-Like Molecules.}
Tables \ref{tab:chembl_moses} summarizes the results on ChEMBL and MOSES. These are two pharmaceutical datasets with diverse scaffolds and property distributions which attempt to span the vast chemical space, crafted for benchmarking generative models. ChemSteer consistently outperforms all baselines, achieving substantially improved LogP, QED and SA values. These results show that incoherent subspace steering via ChemSteer is the most effective, highest performing framework for real-world molecule generation.

\textbf{ChemSteer Outperforms on High- and Low-Complexity Datasets.}
Results on ZINC250K and QM9 are in Table \ref{tab:zinc_qm9}. The ZINC250K dataset is very structurally diverse. ChemSteer again achieves strong improvements across all metrics. It reduces SA by a large margin, and increases QED and LogP. On QM9, ChemSteer achieves the largest improvement in LogP, while maintaining competitive performance on SA and very effective QED control. The QM9 outcome also constitutes a cross-experiment consistency check on the local-LRH thesis: it exhibits both the largest angular-divergence signal \emph{and} the most catastrophic naive-global-steering failure. Under our framing, these are the same phenomenon: the dataset with the greatest local manifold curvature is the dataset where a single global chord approximation to the tangent field fails most severely. More broadly, ChemSteer's piecewise composition recovers meaningful steering across both structurally-diverse (ZINC250K, ChEMBL, MOSES) and constrained (QM9) chemical spaces, whereas naive global steering degrades most severely precisely where local
curvature is greatest.

\textbf{Validity, Uniqueness, and Novelty of Generated Molecules.}
\label{para:val metrics}
Table~\ref{tab:val_metrics} reports validity (RDKit-parsable), uniqueness, and novelty. ChemSteer achieves strong performance across all metrics, with high validity (100.0\% on ChEMBL, 96.4\% on QM9, 93.2\% on MOSES, 87.1\% on ZINC250K), while ChemSpace degrades notably (82.4\% on MOSES, 71.3\% on ZINC250K), indicating instability. ChemFlow variants report uniformly 100\% validity by construction via SELFIES decoding, which guarantees syntactically valid SMILES but not chemical plausibility, as invalid or implausible structures may still occur. ChemSteer maintains high uniqueness (97.8\% on ChEMBL, 99.5\% on ZINC250K), whereas ChemSpace exhibits severe collapse (56.6\%, 15.8\%), with similar trends on MOSES and QM9. ChemSteer's 100\% novelty across datasets matches or exceeds all baselines.
ChemSteer also has the highest source-to-generated SMILES Tanimoto similarity over non-steered and global-steering generation across all datasets and optimization objectives (Appendix~\ref{Appdx:source_generated_similarity}).

\begin{table}[t]
\centering
\small
\setlength{\tabcolsep}{4pt}
\renewcommand{\arraystretch}{1.1}

\caption{ChemSteer has high generation quality across datasets (\%). Full table in Appendix \ref{Appx: full metrics table}.}
\label{tab:val_metrics}

\begin{tabular}{lccccccccc}
\toprule

 & \multicolumn{3}{c}{ChemSteer} 
 & \multicolumn{3}{c}{ChemSpace} 
 & \multicolumn{3}{c}{LIMO/ ChemFlow} \\

Dataset & Valid. & Unique. & Novel. 
        & Valid. & Unique. & Novel. 
        & Valid. & Unique. & Novel. \\
\midrule

ChEMBL   & \textbf{100} & \textbf{97.8} & \textbf{100} & 100 & 56.6 & 94.2 & 100 & 97.8 & 100 \\
MOSES    & \textbf{93.2} & 93.9 & \textbf{100} & 82.4 & 34.8 & 79.7 & $100^*$ & \textbf{98.5} & 100 \\
QM9      & \textbf{96.4} & \textbf{96.3} & \textbf{100} & 91.6 & 24.2 & 88.7 & $100^*$ & 93.4 & 100 \\
ZINC250K & \textbf{87.1} & \textbf{99.5} & \textbf{100} & 71.3 & 15.8 & 71.3 & $100^*$ & 98.8 & 100 \\

\bottomrule
\end{tabular}
\end{table}

\paragraph{Joint Partition Ablation.}
To isolate the contribution of the joint molecule--coordinate partition, we compare ChemSteer against four randomized partitioning controls on the full 15,000-molecule evaluation set across all four datasets. ChemSteer achieves the best mean performance across all 12 dataset--property comparisons. Most importantly, shuffling the correspondence between the original molecule clusters and coordinate blocks also degrades performance, demonstrating that the specific joint assignment, rather than the marginal partitions alone, contributes to effective generation (Appendix~\ref{Appdx: joint partition}).

\section{Discussion, Limitations and Future Work}

\textbf{Discussion.} ChemSteer performs piecewise-linear molecular property steering by composing cluster-local directions, outperforming global steering and prior latent-space methods (Tables~\ref{tab:chembl_moses} and~\ref{tab:zinc_qm9}; Appendix~\ref{Appdx: naive global}). Our theory establishes conditions for exact recovery of the joint molecule–coordinate partition and, under aligned block LRH, its optimality for aggregate local contrastive separation. Empirically, local steering directions diverge across chemically dissimilar neighborhoods, consistent with limitations of a single global direction. The dataset-dependent optimal steering coefficient further reflects the limited range of the local linear approximation (Table~\ref{tab:coefficients}). Together, these results motivate ChemSteer's central contribution of identifying local regions and composing their steering directions into a single intervention, enabling molecular property control without retraining, fine-tuning, or auxiliary property predictors.

\textbf{Limitations.} 
ChemSteer does not explain their origin of the emergence of approximately incoherent subspaces in pretrained chemical language models. While empirically observed and consistent with the LRH, a principled understanding of data-driven or optimization factors that produce incoherent chemical subspaces remains an open problem. In addition, we do not fully characterize how incoherence varies across layers. For highly entangled or structurally constrained properties, the subspace decomposition assumption may break down, limiting the effectiveness of linear steering. 

\textbf{Future Work.} 
\label{sec: future work} Key directions for future work include multi-objective steering (see Appendix~\ref{Appx: multi-objective}), incorporating structure-aware or docking constraints,  developing a principled theory for the emergence of symmetry-induced structure and the aligned block LRH, and understanding how transformers learn such structure is an important direction for future research.

\subsection*{AI use statement}

We used generative AI tools minimally to help with basic tasks which do not involve intellectual contributions. We wrote all original text ourselves and occasionally used AI to edit prose for concision and clarity. We also used AI to help with the implementation of some supporting analysis and figure code. We did not use AI for any implementation of our main method. All experiments were designed and run by the authors, and their outputs were inspected by the authors, All numerical claims were checked against the saved outputs. The authors take full responsibility for the content, claims, code, figures, and artifacts of this work.

\subsection*{Ethics statement}

The goal of our work is to advance the field of machine learning, particularly in the area of controlling molecular generation. Our framework is intended to improve the performance and efficiency of molecular generation, a substantial positive contribution to applications such as drug discover, chemical research, and materials design. The ability to steer molecular properties has incredibly positive potential, especially for chemical development; however, this naturally means that such methods could be misused to accelerate the discovery of harmful compounds if used irresponsibly. We believe that the ethical and societal implications of this work are consistent with those commonly encountered in machine learning research for scientific discovery, and we do not identify any specific risks that warrant additional discussion beyond standard considerations (i.e. responsible use).

\subsection*{Reproducibility statement}

All datasets used are available for download from the original source. All code needed to reproduce experiments and generate all figures within the paper is available in the supplementary material, and experimental setup information is outlined in the README. Follow the guidelines
on the supplementary material README pages to reproduce the performance results, as well as the
plots presented throughout the paper.

\bibliographystyle{unsrtnat}
\bibliography{references}


\appendix

\section*{Table of Contents}
\label{Appx: toc}

\begin{itemize}
  \item[\ref{Appx: mol props}] Brief Description of Molecular Properties \dotfill \pageref{Appx: mol props}

  \item[\ref{Appdx: spectral co-cluster}] Spectral Co-clustering Overview \dotfill \pageref{Appdx: spectral co-cluster}

  \item[\ref{appdx: optimal solution}] Optimal Subspace Selection for Property-Linear Steering \dotfill \pageref{appdx: optimal solution}

  \item[\ref{Appdx: synthetic validation}] Synthetic Validation of Theorem~\ref{thm:recovery} \dotfill \pageref{Appdx: synthetic validation}
  
  \item[\ref{Appx: cluster analysis}] Spectral Co-clustering Subspace Analysis \dotfill \pageref{Appx: cluster analysis}

  \item[\ref{Appdx: steering direction experiment}] Section \ref{sec:piecewise-test} Experimental Setup \dotfill \pageref{Appdx: steering direction experiment}

  \item[\ref{Appdx: naive global}]  Comparison with Naive Global Steering \dotfill \pageref{Appdx: naive global}

  \item[\ref{Appdx: enamine and pubchem}] ChemSteer Performance on Enamine and PubChem \dotfill \pageref{Appdx: enamine and pubchem}

  \item[\ref{Appx: layers}] GPT2 and Layer Experiments \dotfill \pageref{Appx: layers}

  \item[\ref{Appx: thresholds}] Steering Vector Parameters \dotfill \pageref{Appx: thresholds}

  \item[\ref{Appdx: overall averages}] Overall Performance Averages \dotfill \pageref{Appdx: overall averages}

  \item[\ref{Appx: alpha}] Alpha Ablation \dotfill \pageref{Appx: alpha}

  \item[\ref{Appdx: considerations}] General Incoherent Subspace Considerations \dotfill \pageref{Appdx: considerations}

  \item[\ref{Appdx: leakage}] Bounded the leakage into $S_k$ \dotfill \pageref{Appdx: leakage}

  \item[\ref{Appx: CAA}] Contrastive Activation Difference Equation \dotfill \pageref{Appx: CAA}

  \item[\ref{Appdx: steering angles and model alignment}] Steering Angles and Model Alignment \dotfill \pageref{Appdx: steering angles and model alignment}

  \item[\ref{Appx: full metrics table}] Full Results on Validity, Uniqueness, and Novelty \dotfill \pageref{Appx: full metrics table}

  \item[\ref{Appx: gemini}] Gemini 3 Case Study \dotfill \pageref{Appx: gemini}

  \item[\ref{Appx: multi-objective}] Multi-Objective Steering \dotfill \pageref{Appx: multi-objective}

  \item[\ref{Appdx: dataset global versus composite sparse}] ChemSteer Captures Locally-Structured Geometry \dotfill \pageref{Appdx: dataset global versus composite sparse}

  \item[\ref{Appdx:tangent_variation}] Independent Analysis of Local Tangent-Space Variation \dotfill \pageref{Appdx:tangent_variation}

  \item[\ref{Appdx:source_generated_similarity}] Source-to-Generated Molecular Structural Similarity \dotfill \pageref{Appdx:source_generated_similarity}

  \item[\ref{Appdx:individual_composite}] Mapped Individual Versus Composite Steering Vectors \dotfill \pageref{Appdx:individual_composite}

  \item[\ref{Appdx: k sensitivity}] Sensitivity to Number of Clusters ($k$) \dotfill \pageref{Appdx: k sensitivity}

  \item[\ref{Appdx: joint partition}] Generation Ablation of the Joint Molecule-Coordinate Partition \dotfill \pageref{Appdx: joint partition}

  \item[\ref{Appdx: computer resources}] Computer Resources \dotfill \pageref{Appdx: computer resources}

\end{itemize}

\section{Brief Description of Molecular Properties}
\label{Appx: mol props}

We use several key molecular properties that are crucial metrics in drug discovery, and are commonly used to evaluate chemical datasets and guide generative models. These properties capture various aspects of molecular structure, drug-likeness, and synthetic feasibility. We use the RDKit to directly calculate these metrics from the SMILES string representation of the molecules Below we provide a brief description of each:

\begin{itemize}
    \item \textbf{LogP}: The octanol–water partition coefficient, which measures the hydrophobicity of a molecule. Higher values indicate greater lipophilicity, while lower values correspond to more hydrophilic molecules. LogP is widely used to estimate drug absorption and permeability.

    \item \textbf{Quantitative Estimate of Drug-likeness (QED)}: A composite score between 0 and 1 that quantifies the ``drug-likeness" of a molecule based on multiple physicochemical properties, including molecular weight, LogP, hydrogen bond donors/acceptors, and structural alerts. Higher QED values indicate molecules more likely to be pharmacologically viable.

    \item \textbf{Synthetic Accessibility (SA)}: A score estimating the ease of chemical synthesis, typically ranging from 0 (easy to synthesize) to 10 (difficult). It combines factors such as molecular complexity, ring systems, and fragment rarity. Lower SA scores are preferred for practical synthesis of novel molecules.
 
\end{itemize}

\section{Spectral Co-clustering Overview}
\label{Appdx: spectral co-cluster}

In our implementation, we directly use the SpectralCoclustering functionality in sci-kit learn. In order to understand the mathematics behind the clustering algorithm, and to fully understand the meaningfulness of the resultant clusters, we provide an overview of the algorithm in this section. 

Spectral co‑clustering is a graph‑based bi-clustering method that jointly clusters rows and columns of a data matrix by leveraging the spectral structure of an associated bipartite graph. In our setting, the rows correspond to individual molecules (samples) and the columns correspond to latent representation dimensions (features).

\subsection{Bipartite Graph Construction}

Let $A \in \mathbb{R}^{m\times d}$ denote the non‑negative data matrix whose $i$th row $A_{i,:}$ is the $d$‑dimensional steering vector for sample $i$. To diminish the influence of vector magnitude, we row‑normalize.

From $A$ we construct a weighted bipartite graph $B = (U, V, E)$ where
\begin{itemize}
    \item $U=\{u_1,\ldots,u_m\}$ represents the samples,
    \item $V=\{v_1,\ldots,v_d\}$ represents the features,
    \item $E$ contains an edge between sample node $u_i$ and feature node $v_j$ with weight $A_{ij}$.
\end{itemize}
This bipartite graph encodes co‑occurrence relationships where strong connections between a sample and a feature reflect high activation of that dimension for that sample.

\subsection{Spectral Decomposition and Embedding}

Spectral co‑clustering uses the spectral properties of the graph to reveal cluster structure. The normalized bipartite adjacency is typically represented as:

$$ \tilde{B} = D_u^{-1/2} B D_v^{-1/2},$$

where $D_u$ and $D_v$ are diagonal degree matrices for sample and feature nodes, respectively. A singular value decomposition (SVD) of $\tilde{B}$ yields:

$$ \tilde{B} = U \Sigma V^\top,$$
where the singular vectors in $U$ (rows) and $V$ (columns) capture global connection patterns between samples and features.

The leading singular vectors provide low‑dimensional spectral embeddings for both samples and features. These embeddings locate nodes in the ``co-cluster space" where proximity reflects association in the original bipartite graph. 

\subsection{Clustering in Spectral Space}

Once spectral embeddings are obtained, the k-means clustering algorithm is applied to the embeddings of both samples and features. The result is a set of cluster assignments for nodes in $U$ and $V$, which correspond to sample clusters and feature clusters, respectively. These assignments define subspaces $\{S_k\}_{k=1}^n$ with each subspace supported on a subset of latent dimensions.

A key theoretical property of spectral co‑clustering is that the basis vectors defining these subspaces are orthogonal by construction since the spectral embeddings are derived from an orthogonal decomposition (SVD) of the normalized bipartite graph. As a result, when subspace overlap is measured via the operator‑norm overlap metric $\epsilon = \|P_i P_j\|$ (see Equation~\ref{eq:op-overlap}), the worst‑case overlap can be near zero regardless of the dataset.

\section{Section \ref{sec:theory} Supplementary Information}
\label{appdx: optimal solution}

\subsection{The local objective.} 
\label{Appdx: local obj}
Within cluster $j$, let $C_j^+, C_j^- \subseteq C_j$ be the top- and bottom-quartile molecules by property value, with class means
$\mu_j^+ = \frac{1}{|C_j^+|}\sum_{i \in C_j^+} h_i|_{D_j}$ and $\mu_j^- = \frac{1}{|C_j^-|}\sum_{i \in C_j^-} h_i|_{D_j}$. For a unit vector $v \in S_j$, the projected class-mean gap is $v^\top(\mu_j^+ - \mu_j^-)$. By Cauchy--Schwarz this is maximized by
\begin{equation}
\label{eq:caa-optimal}
    v_j^\star \;=\; \frac{\mu_j^+ - \mu_j^-}{\|\mu_j^+ - \mu_j^-\|},
    \qquad\text{attaining}\qquad
    {v_j^\star}^\top(\mu_j^+ - \mu_j^-) \;=\; \bigl\|\mu_j^+ - \mu_j^-\bigr\|_2 ,
\end{equation}
which is exactly the CAA direction of \citep{panickssery2024steeringllama2contrastive}.

\subsection{Spectral Co-Clustering as an Optimal Unsupervised Solver}
\label{sec:solver}

\paragraph{The procedure.} Given $A \in \mathbb{R}^{N \times d}_{\geq 0}$ and $k$,
$k$-dimensional bipartite spectral co-clustering performs:
 
\begin{itemize}
    \item[(S1)] Form the degree matrices $D_r = \mathrm{diag}(A \mathbf{1}_d)$ and
    $D_c = \mathrm{diag}(A^\top \mathbf{1}_N)$ and the normalized matrix $B = D_r^{-1/2} A D_c^{-1/2}$.
    \item[(S2)] Compute a top-$k$ paired singular basis $(U, V)$ of $B$, with $U \in \mathbb{R}^{N \times k}$ and $V \in \mathbb{R}^{d \times k}$ having orthonormal columns spanning the leading $k$ left and right singular subspaces.
    \item[(S3)] Form the joint degree-scaled embedding $Z = \begin{pmatrix} D_r^{-1/2} U \\ D_c^{-1/2} V \end{pmatrix} \in \mathbb{R}^{(N+d) \times k}$, whose rows index the $N$ molecules followed by the $d$ latent coordinates.
    \item[(S4)] Run $k$-means on the $N + d$ rows of $Z$. The cluster containing molecule $i$ defines $\hat\pi_C(i)$; the cluster containing coordinate $l$ defines $\hat\pi_D(l)$.
\end{itemize}

\subsection{Theorem \ref{thm:recovery} Assumptions}
\label{Appdx: assumptions}
\begin{assumption}[Block structure of the affinity]
\label{Assump: block structure}
    There exist partitions $(C_1^\star, \dots, C_k^\star)$ of $[N]$ and $(D_1^\star, \dots, D_k^\star)$ of $[d]$ under which $A$ is exactly block-diagonal after the corresponding row and column permutations. 
\end{assumption}

\begin{assumption}[Connected blocks, positive degree]
\label{Assump: pos deg}
    For every $j$, the bipartite graph induced by block $A_j$ is connected, and every row and column of $A_j$ has strictly positive degree.
\end{assumption}

\begin{assumption}[Non-degenerate partition]
\label{Assump: non-degenerate}
    $|C_j^\star| \geq c_{\min}$ and $|D_j^\star| \geq d_{\min}$ for all $j$.
\end{assumption}

\subsection{Corollary \ref{cor:caa-opt} Discussion}
\label{Appdx: cor-opt discussion}

Aligned block LRH is a property of the joint object $(A, H, y)$, not of the algorithm, and the corollary follows from Theorem~\ref{thm:recovery} by substitution. Recovery is unconditional, while Sep-optimality holds only when the representation's clustering structure and the property's linear-response structure agree on the same partition.

The proof establishes that any global $k$-means minimizer recovers the true components by invoking the Perron--Frobenius theorem on each connected block, leveraging the exact multiplicity-$k$ singular structure of the block-diagonal normalized matrix, and demonstrating that the joint degree-scaled embedding collapses each true component to a single point. The joint embedding of rows and columns is essential for the required $(C_j, D_j)$ pairing.

Disjointness, orthogonality, and $\varepsilon = 0$ are guaranteed directly from spectral co-clustering. The recovery result (Theorem~\ref{thm:recovery}) is unconditional in the sense that it holds under Assumptions 1--3 regardless of what the property $y$ looks like. The optimality result (Corollary~\ref{cor:caa-opt}) is conditional on aligned block LRH holding for the specific tuple $(A, H, y)$ under study. This alignment is a claim about the joint object being clustered and the property being predicted; it is not a claim about spectral co-clustering.

Alignment can fail in two identifiable ways. First, $A$'s block structure may not correspond to any partition under which $y$ is well-approximated linearly, making it such that the representation's clustering geometry is unrelated to the property's response geometry. Second, $A$'s block partition may support local linearity but some other partition supports it better. In this case $\pi^\star$ is only a local Sep-optimum, not a global one. In both cases, spectral co-clustering still recovers $A$'s block partition, but the guarantee that recovery equals Sep-maximization is what may be lost.

Whether the deployed ChemSteer pipeline exhibits aligned block LRH is therefore an empirical question about chemical language models specifically. We examine two operational signatures of alignment: (i) systematic angular divergence between local CAA directions with chemical position (Section \ref{sec:piecewise-test}), which is the observable signature of the property responding smoothly to representation position within blocks; and (ii) the deployed partition's held-out separation exceeding alternatives (Appendix \ref{sec: sep gen}). Together they are consistent evidence that alignment holds approximately for the domains and datasets studied. Additionally, we also validate the chemical meaningfulness of the resultant clusters in Appendix \ref{Appdx: spectral co-cluster}.

\subsection{Proof of Theorem \ref{thm:recovery}}
\label{Appdx:proof}

\begin{proof}[Proof of Theorem \ref{thm:recovery}]
Permuting rows and columns relabels the vertices of the bipartite graph and commutes with every step of (S1)--(S4), so by Assumption~\ref{Assump: block structure} we may assume without loss of generality that $A$ is already block diagonal, $A = \mathrm{blkdiag}(A_1, \dots, A_k)$ with $A_j \in \mathbb{R}^{|C_j^\star| \times |D_j^\star|}_{\geq 0}$.
 
Because off-block entries vanish, the degree of a row $i \in C_j^\star$ depends only on $A_j$, and likewise for columns; write $D_{r,j}, D_{c,j}$ for the corresponding diagonal blocks. By Assumption~\ref{Assump: pos deg} every diagonal entry is strictly positive, so $D_r^{-1/2}$ and $D_c^{-1/2}$ exist and $B = D_r^{-1/2} A D_c^{-1/2} = \mathrm{blkdiag}(B_1, \dots, B_k)$ with $B_j = D_{r,j}^{-1/2} A_j D_{c,j}^{-1/2}$.
 
\emph{Step 1: each $B_j$ has largest singular value exactly $1$, with multiplicity one.}
 
Using $A_j \mathbf{1} = D_{r,j} \mathbf{1}$ and $A_j^\top \mathbf{1} = D_{c,j} \mathbf{1}$,
\[
    B_j \bigl( D_{c,j}^{1/2} \mathbf{1} \bigr)
      = D_{r,j}^{-1/2} A_j \mathbf{1} = D_{r,j}^{1/2} \mathbf{1},
    \qquad
    B_j^\top \bigl( D_{r,j}^{1/2} \mathbf{1} \bigr)
      = D_{c,j}^{-1/2} A_j^\top \mathbf{1} = D_{c,j}^{1/2} \mathbf{1},
\]
so $\bigl( D_{r,j}^{1/2}\mathbf{1},\, D_{c,j}^{1/2}\mathbf{1} \bigr)$ is a paired singular vector pair of $B_j$ with singular value $1$, and both vectors are strictly positive by Assumption~\ref{Assump: pos deg}.
 
To see that $1$ is the \emph{largest} singular value, form the symmetrized matrix
\[
    \mathcal{B}_j = \begin{pmatrix} 0 & B_j \\ B_j^\top & 0 \end{pmatrix}
    = \mathcal{D}_j^{-1/2} \mathcal{M}_j \mathcal{D}_j^{-1/2},
    \qquad
    \mathcal{M}_j = \begin{pmatrix} 0 & A_j \\ A_j^\top & 0 \end{pmatrix},
    \quad
    \mathcal{D}_j = \mathrm{diag}(D_{r,j}, D_{c,j}),
\]
which is the normalized adjacency matrix of the bipartite graph induced by $A_j$. Its eigenvalues are $\pm \sigma_i(B_j)$. Since $\mathcal{B}_j$ is similar to
$\mathcal{D}_j^{-1} \mathcal{M}_j$, a row-stochastic nonnegative matrix, its spectral radius is exactly $1$; hence $\sigma_i(B_j) \leq 1$ for all $i$.
 
By Assumption~\ref{Assump: pos deg} the graph is connected, so $\mathcal{M}_j$ is irreducible and the Perron--Frobenius theorem gives that the eigenvalue $1$ of $\mathcal{B}_j$ is simple. Consequently $\sigma_1(B_j) = 1$ with multiplicity one and $\sigma_l(B_j) < 1$ for all $l \geq 2$.
 
\emph{Step 2: the top-$k$ singular subspaces of $B$ are spanned by the block indicators.}
 
Block diagonality means the singular values of $B$ are the union of those of the blocks. By Step 1, the value $1$ occurs exactly $k$ times, once per block, and every remaining singular value is strictly less than $1$. The leading $k$-dimensional left and right singular subspaces $\mathcal{U}, \mathcal{V}$ are therefore uniquely determined.
 
Let $\iota_j$ denote zero-padding of a block-$j$ vector into $\mathbb{R}^N$ (for rows) or $\mathbb{R}^d$ (for columns), and set
\[
    \hat u_j = \frac{\iota_j\bigl(D_{r,j}^{1/2}\mathbf{1}\bigr)}{\bigl\| D_{r,j}^{1/2}\mathbf{1} \bigr\|},
    \qquad
    \hat v_j = \frac{\iota_j\bigl(D_{c,j}^{1/2}\mathbf{1}\bigr)}{\bigl\| D_{c,j}^{1/2}\mathbf{1} \bigr\|}.
\]
The $\hat u_j$ have disjoint supports and are therefore orthonormal, as are the $\hat v_j$, and Step 1 gives $B \hat v_j = \hat u_j$ once the two normalizations agree. They do: writing $\mathrm{vol}(A_j) = \sum_{i \in C_j^\star} \sum_{l \in D_j^\star} A_{il}$ for the total edge weight of block $j$,
\[
    \bigl\| D_{r,j}^{1/2}\mathbf{1} \bigr\|^2 = \sum_{i \in C_j^\star} (D_{r})_{ii}
    = \mathrm{vol}(A_j)
    = \sum_{l \in D_j^\star} (D_{c})_{ll} = \bigl\| D_{c,j}^{1/2}\mathbf{1} \bigr\|^2 ,
\]
since both sums count every edge of block $j$ exactly once. Hence $U^\star = [\hat u_1, \dots, \hat u_k]$ and $V^\star = [\hat v_1, \dots, \hat v_k]$ form an admissible paired basis with $B V^\star = U^\star$. Any other orthonormal basis of $\mathcal{V}$ has the form $V = V^\star R$ for some orthogonal $R \in O(k)$, and then $U = B V = B V^\star R = U^\star R$: admissible paired bases differ only by a common orthogonal rotation.

\emph{Step 3: the joint embedding collapses each component to a single point.}
 
Under the canonical basis, a row $i \in C_j^\star$ maps to
\[
    Z_{i,:} = (D_r)_{ii}^{-1/2} \cdot \hat u_j(i) \, e_j^\top
    = (D_r)_{ii}^{-1/2} \cdot \frac{(D_r)_{ii}^{1/2}}{\sqrt{\mathrm{vol}(A_j)}} \, e_j^\top
    = \frac{e_j^\top}{\sqrt{\mathrm{vol}(A_j)}},
\]
and the identical computation for a column $l \in D_j^\star$ gives $Z_{l,:} = e_j^\top / \sqrt{\mathrm{vol}(A_j)}$, using the equality of normalizations established in Step 2. So all $|C_j^\star| + |D_j^\star|$ vertices of component $j$, rows and columns alike, map to the single point
$p_j := e_j / \sqrt{\mathrm{vol}(A_j)} \in \mathbb{R}^k$. For $j \neq m$ the points $p_j$ and $p_m$ are supported on distinct coordinates and are both nonzero, hence distinct. Under any other admissible basis the embedding becomes $ZR$, a rigid rotation, which leaves all pairwise distances and therefore the $k$-means objective unchanged.
 
\emph{Step 4: $k$-means recovers the components uniquely.}
 
The $N + d$ embedded vertices occupy exactly $k$ distinct locations $p_1, \dots, p_k$. Assigning each location its own cluster achieves zero within-cluster sum of squares. Conversely, suppose some assignment achieves zero cost. Then no cluster contains two distinct locations, since a cluster spanning two distinct points has positive within-cluster sum of squares. If the vertices at some location $p_j$ were split across two or more clusters, then at most $k - 2$ clusters would remain for the $k - 1$ other locations, so by the pigeonhole principle some cluster would contain two distinct locations, a contradiction. Hence every zero-cost assignment is a bijection between clusters and locations, and the component assignment is the unique global $k$-means minimizer up to relabeling. Step (S4) selects it.
 
Because rows and columns are embedded and clustered \emph{jointly} on $[N] \sqcup [d]$, the row cluster and the column cluster carrying a given label are exactly those belonging to the same component, so the pairing $(\hat C_j, \hat D_j)$ is consistent by construction. Thus $\hat\pi^{\mathrm{SCC}\text{-}k} = \pi^\star$ up to a global relabeling, and by Assumption~\ref{Assump: non-degenerate} the recovered partition satisfies $|\hat C_j| \geq c_{\min}$ and $|\hat D_j| \geq d_{\min}$ for every $j$, so it is feasible for Problem~\eqref{eq:subspace-opt-caa}.
\end{proof}

\begin{proof}[Proof of Corollary~\ref{cor:caa-opt}]
Theorem~\ref{thm:recovery} yields $\hat{\pi}^{\text{SCC-}k} = \pi^\star$ up to relabeling, and Definition~\ref{def:aligned} states $\pi^\star \in \arg\max \mathrm{Sep}$. Combining, $\mathrm{Sep}(\hat{\pi}^{\text{SCC-}k}) = \max_{\pi_C,\pi_D} \mathrm{Sep}(\pi_C,\pi_D)$.
\end{proof}

\subsection{Theorem \ref{thm:recovery} Discussion}
\label{Appdx: thm 1 discussion}
The theorem is stated for a nonnegative affinity matrix $A$ supplied to spectral co-clustering, distinct from the possibly-signed representation matrix $H$. In deployed ChemSteer, $A$ may be derived from $H$ by a nonnegative transformation $A = g(H)$ (e.g.\ element-wise absolute value or a co-activation similarity kernel). The theorem does not require $H$ itself to be block diagonal, only $A$. Alignment between $A$'s block partition and the Sep-maximizing partition is required by Corollary~\ref{cor:caa-opt}, not by Theorem~\ref{thm:recovery}.

The joint degree-scaled embedding $Z$ is essential. If rows and columns were clustered separately ($k$-means on $D_r^{-1/2} U$ for rows and independently on $D_c^{-1/2} V$ for columns), the two clusterings could assign the same true component to different cluster labels (e.g.\ true component $j$ receives row-label $2$ but column-label $5$). Because the downstream property-steering and CAA objectives require the paired $(C_j, D_j)$ association to be consistent, independent labelings can produce arbitrary degradation even when the underlying partitions are structurally correct. Joint clustering on $[N] \sqcup [d]$ enforces label consistency by construction.

\subsection{Approximation} 
\label{Appdx: thm 1 approximation}

Denote by $\bar{A}$ the exact block-diagonal reference affinity satisfying Assumptions \ref{Assump: block structure}--\ref{Assump: non-degenerate} (so $\bar{A} = \mathrm{blkdiag}(\bar{A}_1, \ldots, \bar{A}_k)$ with each $\bar{A}_j$ inducing a connected bipartite graph with positive degrees), and let
\[
    \bar{B} = \bar{D}_r^{-1/2} \bar{A} \bar{D}_c^{-1/2}
\]
be its normalization. By the exact theorem, $\sigma_1(\bar{B}) = \cdots = \sigma_k(\bar{B}) = 1$. Define the reference spectral separation
\[
    \delta_0 \;:=\; 1 - \sigma_{k+1}(\bar{B}) \;>\; 0
\]
(with the convention $\sigma_{k+1}(\bar{B}) = 0$ when $k = \min(N, d)$). The exact theorem admits an approximate analog under perturbed versions of the assumptions:
\begin{itemize}
    \item off-diagonal blocks of the observed $A$ small in Frobenius norm rather than exactly zero: $\| A - \bar{A} \|_F$ small,
    \item row and column degrees of $A$ bounded uniformly away from zero,
    \item approximate rather than maximal alignment between the affinity block structure and the separation objective,
    \item bounded feature magnitudes and representations (needed to control perturbation bounds under approximate assignments),
    \item the reference separation $\delta_0 = 1 - \sigma_{k+1}(\bar{B})$ bounded below and larger than the induced perturbation of the normalized matrix.
\end{itemize}
Under such conditions, Davis--Kahan / Wedin perturbation bounds \citep{Wedin1972PerturbationBI} yield an estimate of the form
\[
    \bigl\| \sin\Theta(\hat{\mathcal{U}}, \mathcal{U}_\star) \bigr\| \;\lesssim\; \frac{\| B - \bar{B} \|}{\delta_0},
\]
where $\hat{\mathcal{U}}$ is the top-$k$ singular subspace of the perturbed normalized matrix $B$ and $\mathcal{U}_\star$ is the reference singular subspace of $\bar{B}$, valid when the numerator is smaller than the denominator. Positive-degree lower bounds control the sensitivity of the degree-scaling step $A \mapsto B$; cluster-volume separation conditions convert spectral-subspace error into $k$-means clustering error via a Kumar--Kannan-style analysis \citep{KumarKannan2010}. 

\subsection{Supervised Case}
\label{Appdx: supervised case}

Theorem~\ref{thm:recovery} concerns the \emph{unsupervised} case: spectral co-clustering operates on the affinity matrix $A$ alone and does not optimize $\mathrm{Sep}$ directly. Under aligned separation, this unsupervised procedure recovers the optimal partition $\pi^\star$ because the block structure of $A$ and the maximum separation structure agree. When alignment fails, SCC recovers $A$'s block structure but not necessarily the partition that maximizes separation.

Better algorithms are possible in principle: any procedure that incorporates the target property or separation objective directly can achieve a separation score no lower than the unsupervised optimum. Candidate approaches include:

\begin{itemize}
    \item Two-stage supervised refinement. Initialize with $\hat{\pi}^{\text{SCC-}k}$, then run a small number of alternating-optimization steps on the separation objective.
    \item Continuous relaxation. Relax $Z_C, Z_D$ to $[0,1]$ row-stochastic matrices under Gumbel-softmax parameterizations and solve as a differentiable program.
\end{itemize}

\subsection{Empirical Test of Aligned Block LRH}
\label{sec: sep gen}

Theorem \ref{thm:recovery} is exact under (\ref{Assump: block structure})--(\ref{Assump: non-degenerate}). For synthetic validation, please refer to Appendix \ref{Appdx: synthetic validation}. We assess how aligned the representations that ChemSteer operates on are with all evaluations on held-out test set molecules. For a partition and its extracted CAA steering directions, define per cluster the held-out separation gap $v_j^\top(\bar\mu_j^{+,\mathrm{test}} - \bar\mu_j^{-,\mathrm{test}})$ (test-set class means, same fixed train-derived quartile thresholds), the held-out AUC of classifying test top- vs. bottom-quartile molecules by $v_j^\top h$, and the held-out Pearson correlation of $v_j^\top h_i$ with $y_i$ over all test molecules routed to cluster $j$. We report 
(1) $\mathrm{Sep}^\star(1)$, a single global CAA direction (no partitioning); 
(2) $\widetilde{\mathrm{Sep}}^\star(k)$, row-piecewise CAA, full dimensionality per cluster (isolates the value of row-wise local specialization alone); 
(3) $\mathrm{Sep}^\star(k)$, the coordinate-restricted optimum of \eqref{eq:subspace-opt-caa}, approximated via alternating optimization initialized from the deployed SCC partition; 
(4) $\mathrm{Sep}(\pi^{\mathrm{ChemSteer}})$, the actual CAA vectors, evaluated for held-out generalization; 
and (5) $\mathrm{Sep}(\pi^{\mathrm{rand}})$, a random-partition null.

\begin{table}[t]
\centering
\caption{Separation AUCs across datasets and molecular properties.}
\label{tab:separation generalization}
\begin{tabular}{llccccc}
\toprule
Dataset & Property & $\mathrm{Sep}^\star(1)$ & $\widetilde{\mathrm{Sep}}^\star(k)$ & $\mathrm{Sep}^\star(k)$ & $\mathrm{Sep}(\pi^{\mathrm{ChemSteer}})$ & $\mathrm{Sep}(\pi^{\mathrm{rand}})$ \\
\midrule
ChEMBL & LogP & 0.9181 & 0.5815 & 0.7188 & 0.7390 & 0.6503 \\
ChEMBL & QED  & 0.9106 & 0.5644 & 0.7668 & 0.7982 & 0.7312 \\
ChEMBL & SA   & 0.9616 & 0.6069 & 0.8153 & 0.8996 & 0.6002 \\
\midrule
ZINC & LogP & 0.9418 & 0.6364 & 0.6695 & 0.7544 & 0.6194 \\
ZINC & QED  & 0.7680 & 0.5269 & 0.6358 & 0.6846 & 0.5379 \\
ZINC & SA   & 0.9934 & 0.7610 & 0.9264 & 0.9269 & 0.7127 \\
\midrule
QM9 & LogP & 0.9431 & 0.5900 & 0.7792 & 0.8867 & 0.6318 \\
QM9 & QED  & 0.8409 & 0.6482 & 0.6903 & 0.8229 & 0.5833 \\
QM9 & SA   & 0.9635 & 0.7605 & 0.7575 & 0.8766 & 0.6942 \\
\midrule
MOSES & LogP & 0.8762 & 0.6301 & 0.6599 & 0.7406 & 0.5672 \\
MOSES & QED  & 0.8181 & 0.5666 & 0.5978 & 0.7551 & 0.5318 \\
MOSES & SA   & 0.9051 & 0.6131 & 0.8909 & 0.8426 & 0.5842 \\
\bottomrule
\end{tabular}
\end{table}

Table \ref{tab:separation generalization} shows that the ChemSteer partitioning performs the best, with the exception of $\text{Sep}^\star(1)$. However, as previously discussed and empirically validated (Tables \ref{tab:zinc_qm9} and \ref{tab:chembl_moses}), the naive global direction which is tested by $\text{Sep}^\star(1)$ is not effective for steering. $\text{Sep}^\star(1)$ achieves the highest values in Table \ref{tab:separation generalization} merely due to the fact that the positive and negative sets are defined across the entire dataset, making this more separable by construction, however, we have clearly shown that this separating direction is not effective for steering. Moreover, $\text{Sep}^\star(1)$ is not a feasible partition. Equation \ref{eq:subspace-opt-caa} optimizes over partitions into exactly $k$ blocks subject to $\vert C_j\vert \geq c_{min}$, and $\vert D_j\vert \geq d_{min}$. $\text{Sep}^\star(1)$ is a single unpartitioned cluster, hence, violates this condition.  

Therefore, we can disregard this column of the table. As compared with the other partitioning strategies and the random null, ChemSteer's partitioning ($\mathrm{Sep}(\pi^{\mathrm{ChemSteer}})$) proves to have the highest AUC among all datasets and molecular properties, the only exception being MOSES SA. This empirically confirms that the conditions of Corollary \ref{cor:caa-opt} (aligned block LRH) hold approximately in the chemical setting. The results show that the deployed spectral co-clustering partition achieves higher held-out separation than alternatives. Under the aligned block LRH, Corollary \ref{cor:caa-opt} predicts this ordering, so the empirical result is consistent with the operational claim of the corollary in this domain.
 Intuitive reasoning behind this follows from the idea that the local subspaces need to be chemically similar enough to have meaningful steering directions, but the spaces cannot be too similar as to not provide a useful direction of contrast in positive and negative sets.

\section{Synthetic Validation of Theorem~\ref{thm:recovery}}
\label{Appdx: synthetic validation}

Section~\ref{sec: sep gen} tests whether real molecular representations approximately satisfy Theorem~\ref{thm:recovery}'s  assumptions. It validates that these assumptions actually hold up in the chemical domain. Here, we confirm that when we operate in the strictly synthetic setting where all assumptions are satisfied by construction, we see the exact behavior as outlined in \ref{thm:recovery}. In this synthetic validation, we generate the synthetic data, so the true optimal partition and its exact $\mathrm{Sep}(\pi^\star)$ value are known quantities, making this an exact check.

\paragraph{Construction.} We generate $N = k \cdot n_r$ molecules and $d = k \cdot n_c$ latent dimensions with a planted $k$-block structure. Each molecule $i$, assigned to true row-block $j$, draws a latent score $z_i \sim \mathrm{Uniform}(-1,1)$; the target property is $y_i = z_i$. For columns in $i$'s own true block ($m = j$), $H_{i,l} = \beta z_i + \eta_{i,l}$ with $\eta_{i,l} \sim \mathcal{N}(0,\sigma^2)$ (a real, planted class-mean
gap along a per-coordinate signal, scaled by $\beta$); for columns in any other block ($m \neq j$), $H_{i,l} = 0$ exactly (in the base construction) or $\eta_{i,l} \sim \mathcal{N}(0, \gamma^2)$ for a controlled leakage level $\gamma$ (Check 4 below). Rows and columns are then randomly permuted so the true blocks are not trivially contiguous. The affinity $A$ passed to spectral co-clustering is computed by the identical transform used in the
deployed pipeline: $A = |H|$, row-normalized.

We have $\gamma = 0$, so the off-block entries of $H$ are exactly zero for every molecule regardless of its true cluster, so (A1)--(A2) hold exactly by construction (block-diagonal $A$; within-block entries are all strictly positive continuous random variables, giving trivial connectivity). Any partition reassigning a dimension away from its true home block strictly decreases that block's contribution to $\mathrm{Sep}$ while contributing exactly zero to the receiving cluster (since the receiving cluster's own rows are exactly zero there).

\paragraph{Check 1+2: exact recovery and random-partition margin.} With $k=5$, $n_r=60$, $n_c=15$, $\beta=3$, $\sigma=1$, the spectral co-clustering recovers the true row and column
partitions exactly (Adjusted Rand Index $= 1.000000$ for both), and the recovered partition's $\mathrm{Sep}$ value equals the true partition's to machine precision ($87.0819$ in both cases). Against 500 uniformly random partitions at the same $k$, the true partition's $\mathrm{Sep}$ value exceeds every single draw (mean random $\mathrm{Sep} = 18.58$, max $= 21.86$, true $= 87.08$, which is roughly $4\times$ the largest random draw, $100$th percentile).

\paragraph{Check 3: exhaustive verification over column-block permutations.} Holding the row partition at ground truth, we enumerate all $k! = 24$ ways of assigning the $k=4$ pre-existing dimension blocks to the $4$ clusters ($n_r = 80$ which is large enough that each cluster's own quartile groups reliably clear the minimum-class-size floor) and compute $\mathrm{Sep}$ for every assignment. The true (identity) assignment achieves the strict, unique maximum ($40.73$ vs.\ $20.38$ for the next highest). 

\paragraph{Check 4: graceful degradation under controlled violation of (A1).} Sweeping the leakage level $\gamma$ (relative to $\sigma$) at $k=5$, $n_r=60$, $n_c=15$:
\begin{center}
\begin{tabular}{lccccccc}
\toprule
$\gamma/\sigma$ & 0.0 & 0.1 & 0.3 & 0.6 & 1.0 & 1.5 & 2.0 \\
\midrule
Row ARI & 1.000 & 1.000 & 0.932 & 0.561 & 0.334 & 0.186 & 0.037 \\
Col ARI & 1.000 & 1.000 & 1.000 & 1.000 & 1.000 & 1.000 & 0.466 \\
\bottomrule
\end{tabular}
\end{center}
Recovery degrades smoothly rather than catastrophically as the block structure is progressively violated. Column recovery is substantially more stable despite this leakage than row recovery in this construction. The algorithm's dimension partitioning appears to tolerate representation noise better than its molecule partitioning at comparable leakage levels, at least under this synthetic planted-signal validation.

\paragraph{Relation to the real-data experiments.} This appendix establishes that the recovery mechanism works exactly as proven, when its assumptions hold. Validation that our real molecular representations satisfy the assumptions is given in Appendix \ref{appdx: optimal solution}.

\section{Spectral Co-clustering Subspace Analysis}
\label{Appx: cluster analysis}

\begin{figure}[t]
    \centering
    \begin{subfigure}[t]{0.45\textwidth}
        \centering
        \includegraphics[width=\linewidth]{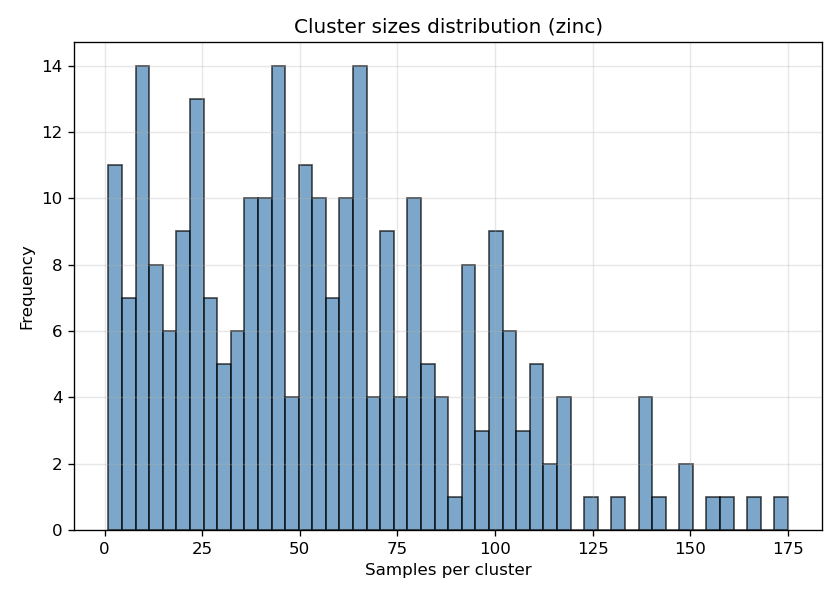}
        \caption{Distribution of cluster sizes for spectral co-clustering on ZINC with 300 clusters; the average cluster size is 56 samples per cluster, with an average rank of 10.}
        \label{fig:zinc_cluster_sizes}
    \end{subfigure}
    \hfill
    \begin{subfigure}[t]{0.45\textwidth}
        \centering
        \includegraphics[width=\linewidth]{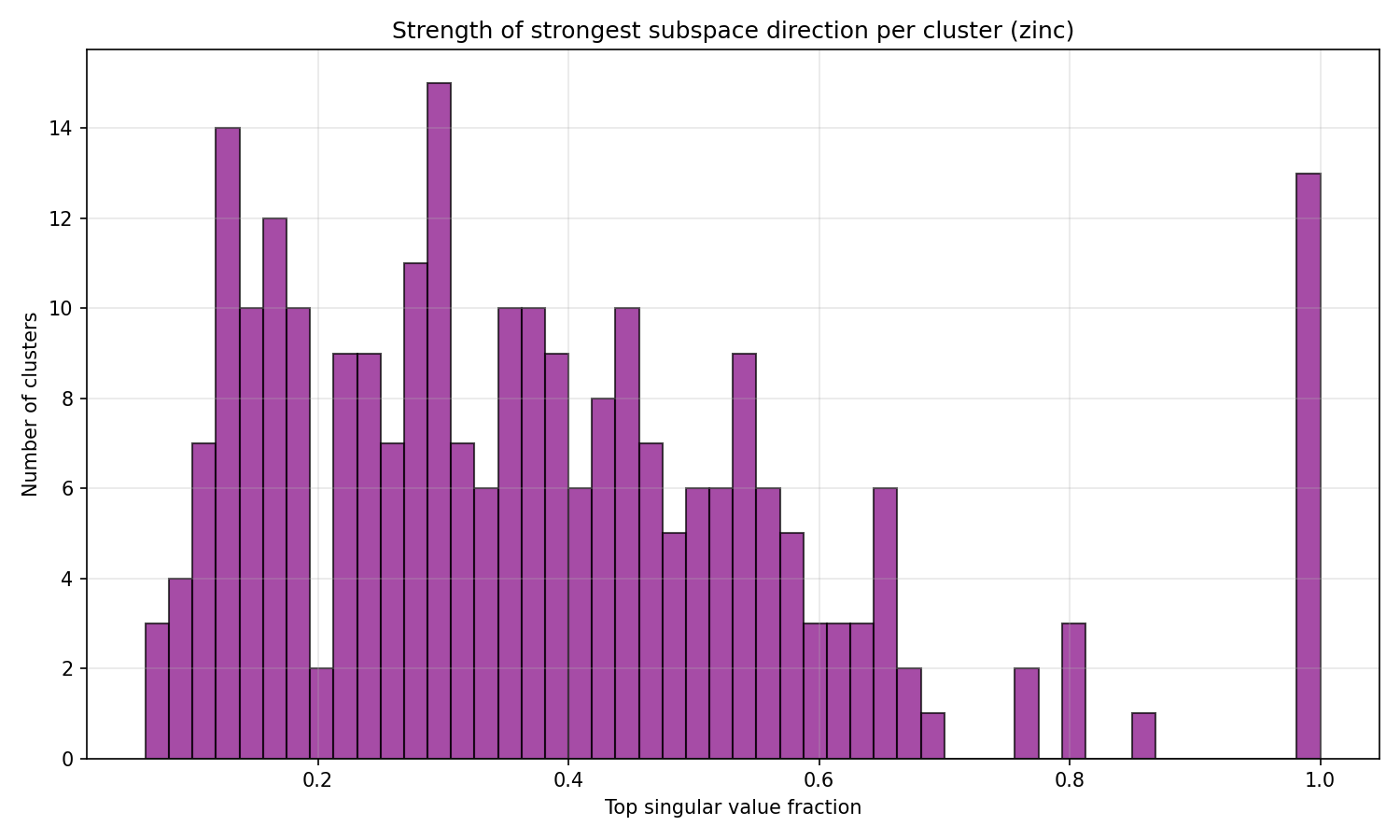}
        \caption{Distribution of the strength of the strongest subspace direction per cluster for spectral co-clustering on ZINC with 300 clusters; shows that the top singular value captures a significant amount of the energy for most clusters, averaging 43.30\%.}
        \label{fig:zinc_cluster_variance}
    \end{subfigure}

    \vspace{0.5em}

    \begin{subfigure}[t]{0.45\textwidth}
        \centering
        \includegraphics[width=\linewidth]{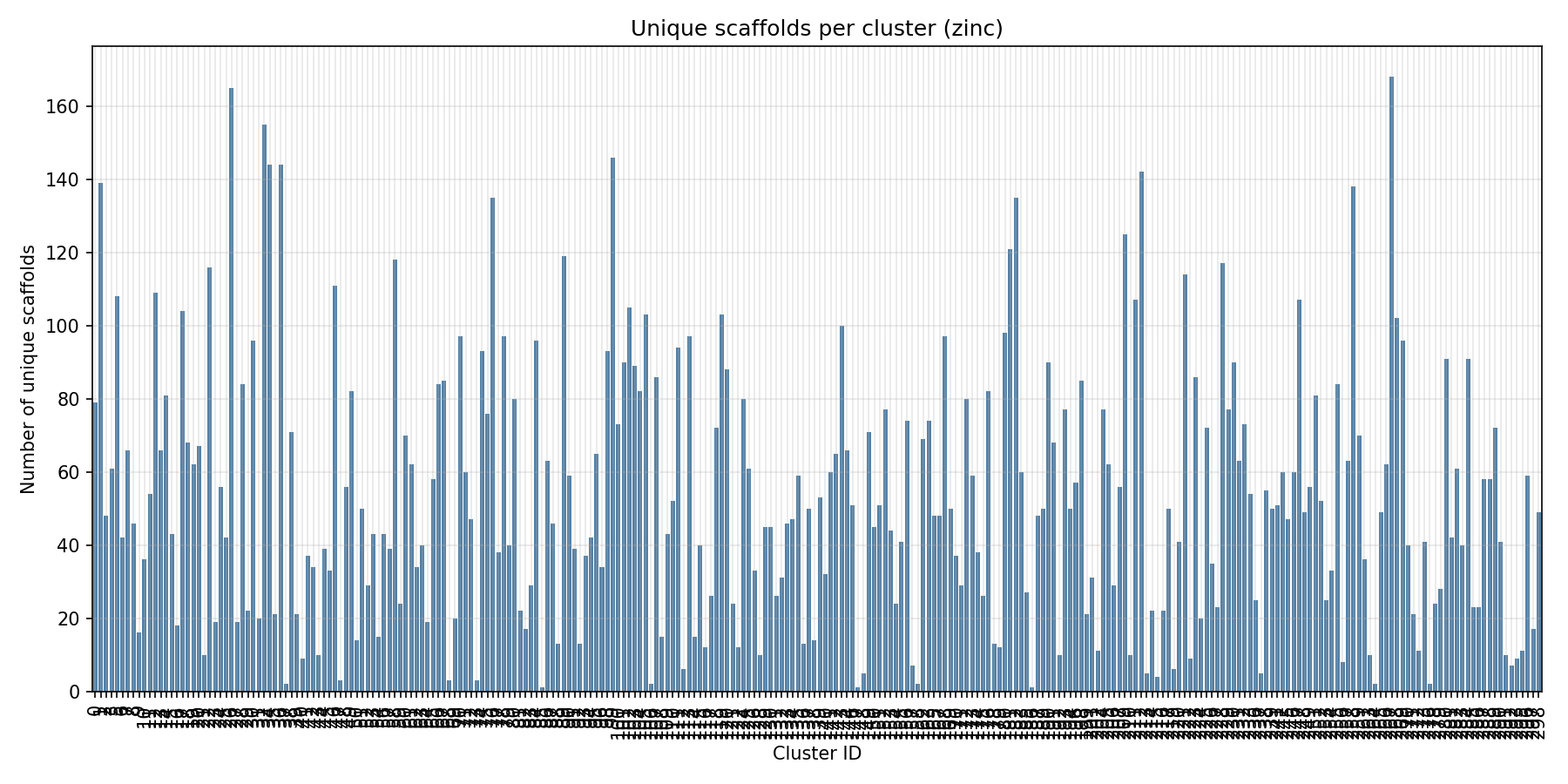}
        \caption{Barplot of the number of unique scaffold within each of the 300 clusters from spectral co-clustering on ZINC. Each bar (x-axis) represents a specific cluster. The average number of unique scaffolds per cluster is 55.}
        \label{fig:zinc_unique_scaffolds}
    \end{subfigure}
    \hfill
    \begin{subfigure}[t]{0.45\textwidth}
        \centering
        \includegraphics[width=\linewidth]{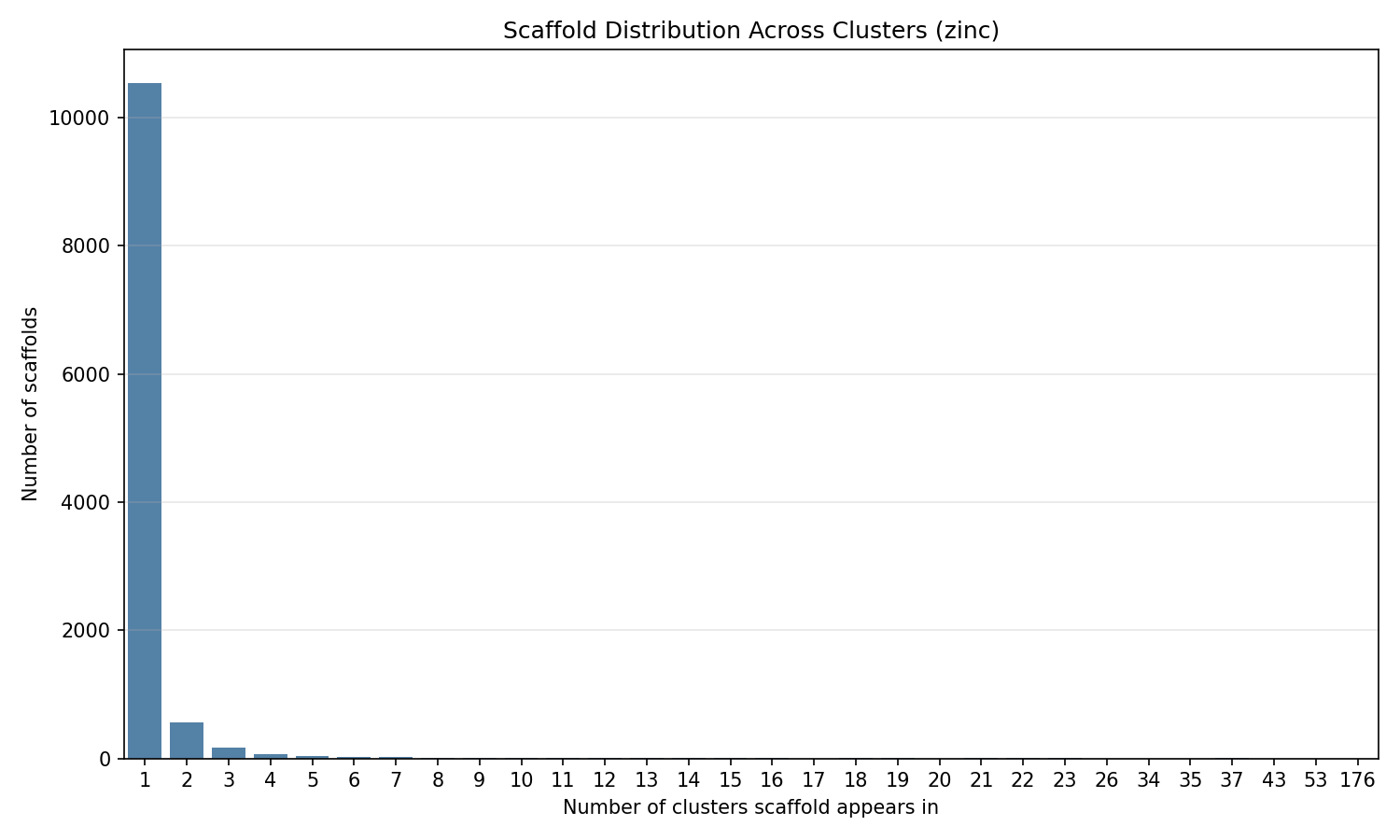}
        \caption{Barplot showing the scaffold distribution across clusters for spectral co-clustering on ZINC with 300 clusters; 91.7\% of scaffolds only occur in a singular cluster. The relationship between scaffolds and clusters is many-to-one.}
        \label{fig:zinc_cluster_scaffolds}
    \end{subfigure}

    \caption{Analysis of spectral co-clustering with 300 clusters on the ZINC dataset. The resultant clusters are semantically meaningful for ZINC.}
    \label{fig:zinc_cluster_analysis}
\end{figure}

\begin{figure}[t]
    \centering
    \begin{subfigure}[t]{0.45\textwidth}
        \centering
        \includegraphics[width=\linewidth]{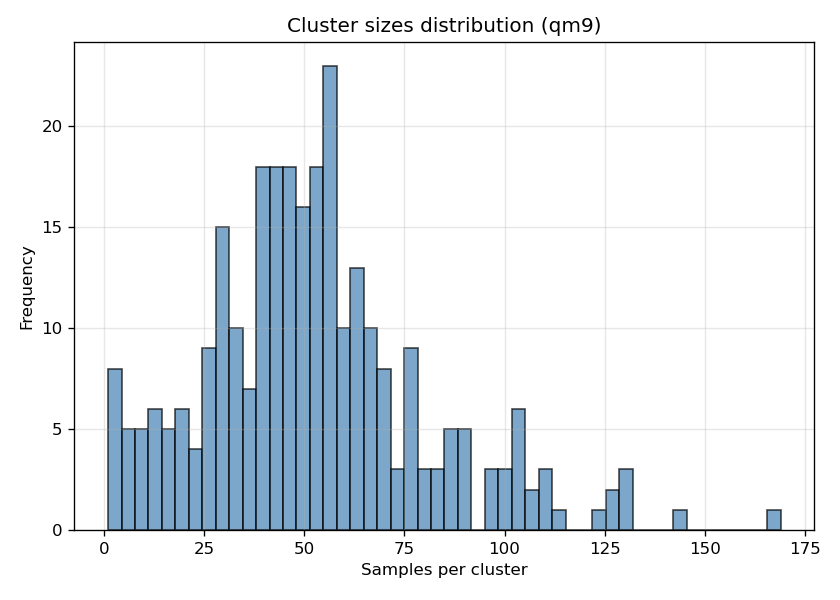}
        \caption{Distribution of cluster sizes for spectral co-clustering on QM9 with 300 clusters; the average cluster size is 52 samples per cluster, with an average rank of 10.}
        \label{fig:qm9_cluster_sizes}
    \end{subfigure}
    \hfill
    \begin{subfigure}[t]{0.45\textwidth}
        \centering
        \includegraphics[width=\linewidth]{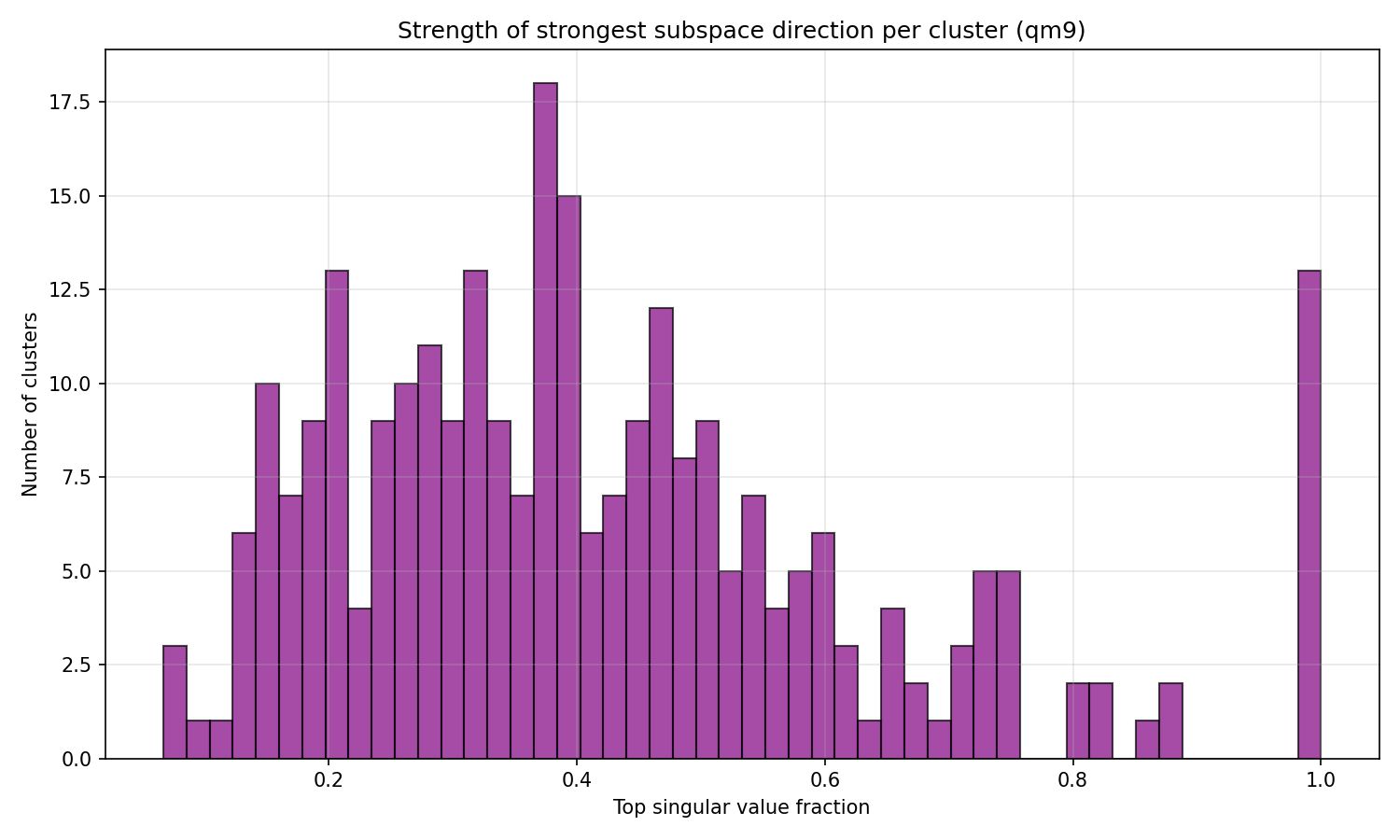}
        \caption{Distribution of the strength of the strongest subspace direction per cluster for spectral co-clustering on QM9 with 300 clusters; shows that the top singular value captures a significant amount of the energy for most clusters, averaging 44.04\%.}
        \label{fig:qm9_cluster variance}
    \end{subfigure}

    \vspace{0.5em}

    \begin{subfigure}[t]{0.45\textwidth}
        \centering
        \includegraphics[width=\linewidth]{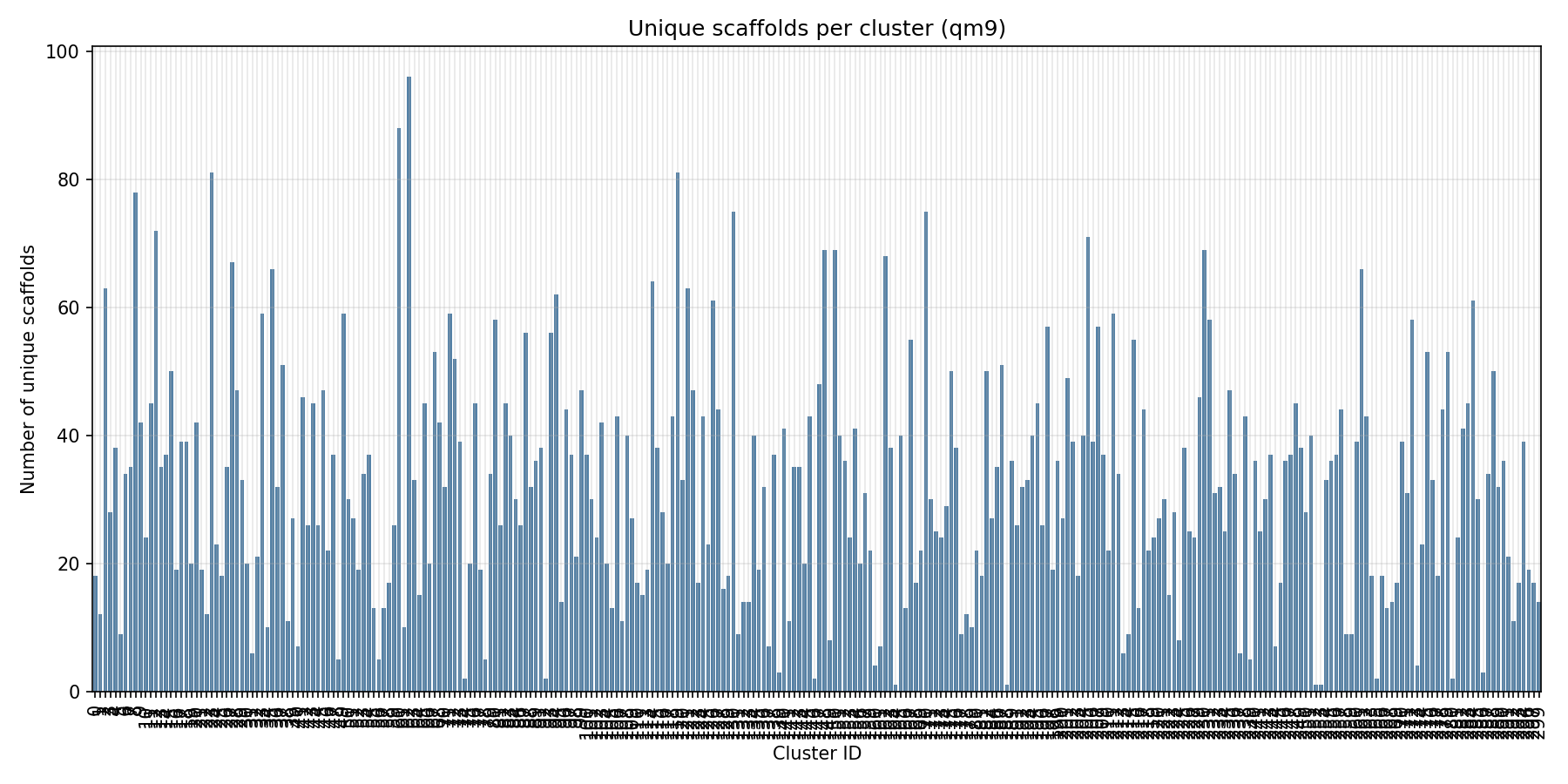}
        \caption{Barplot of the number of unique scaffold within each of the 300 clusters from spectral co-clustering on QM9. Each bar (x-axis) represents a specific cluster. The average number of unique scaffolds per cluster is 32.}
        \label{fig:qm9_unique_scaffolds}
    \end{subfigure}
    \hfill
    \begin{subfigure}[t]{0.45\textwidth}
        \centering
        \includegraphics[width=\linewidth]{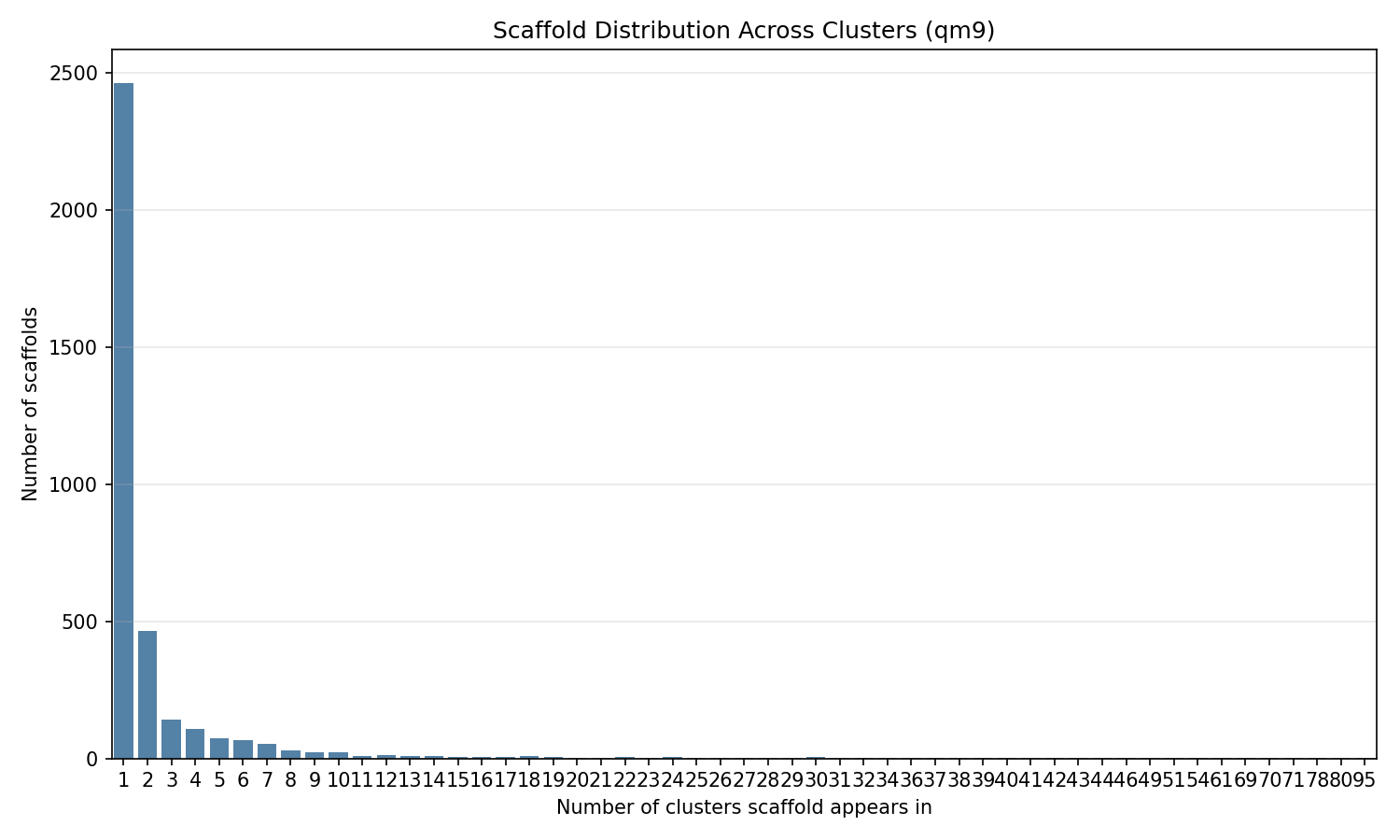}
        \caption{Barplot showing the scaffold distribution across clusters for spectral co-clustering on QM9 with 300 clusters; 69\% of scaffolds only occur in a singular cluster. The relationship between scaffolds and clusters is many-to-one.}
        \label{fig:qm9_cluster_scaffolds}
    \end{subfigure}

    \caption{Analysis of spectral co-clustering with 300 clusters on the QM9 dataset. The resultant clusters are semantically meaningful for QM9.}
    \label{fig:qm9_cluster_analysis}
\end{figure}

\begin{figure}[t]
    \centering
    \begin{subfigure}[t]{0.45\textwidth}
        \centering
        \includegraphics[width=\linewidth]{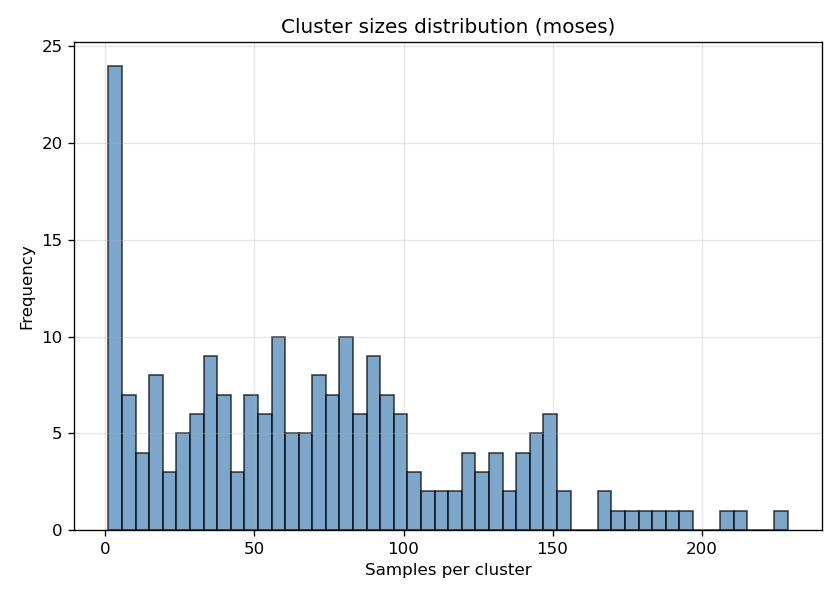}
        \caption{Distribution of cluster sizes for spectral co-clustering on MOSES with 300 clusters; the average cluster size is 71 samples per cluster, with an average rank of 7.}
        \label{fig:moses_cluster_sizes}
    \end{subfigure}
    \hfill
    \begin{subfigure}[t]{0.45\textwidth}
        \centering
        \includegraphics[width=\linewidth]{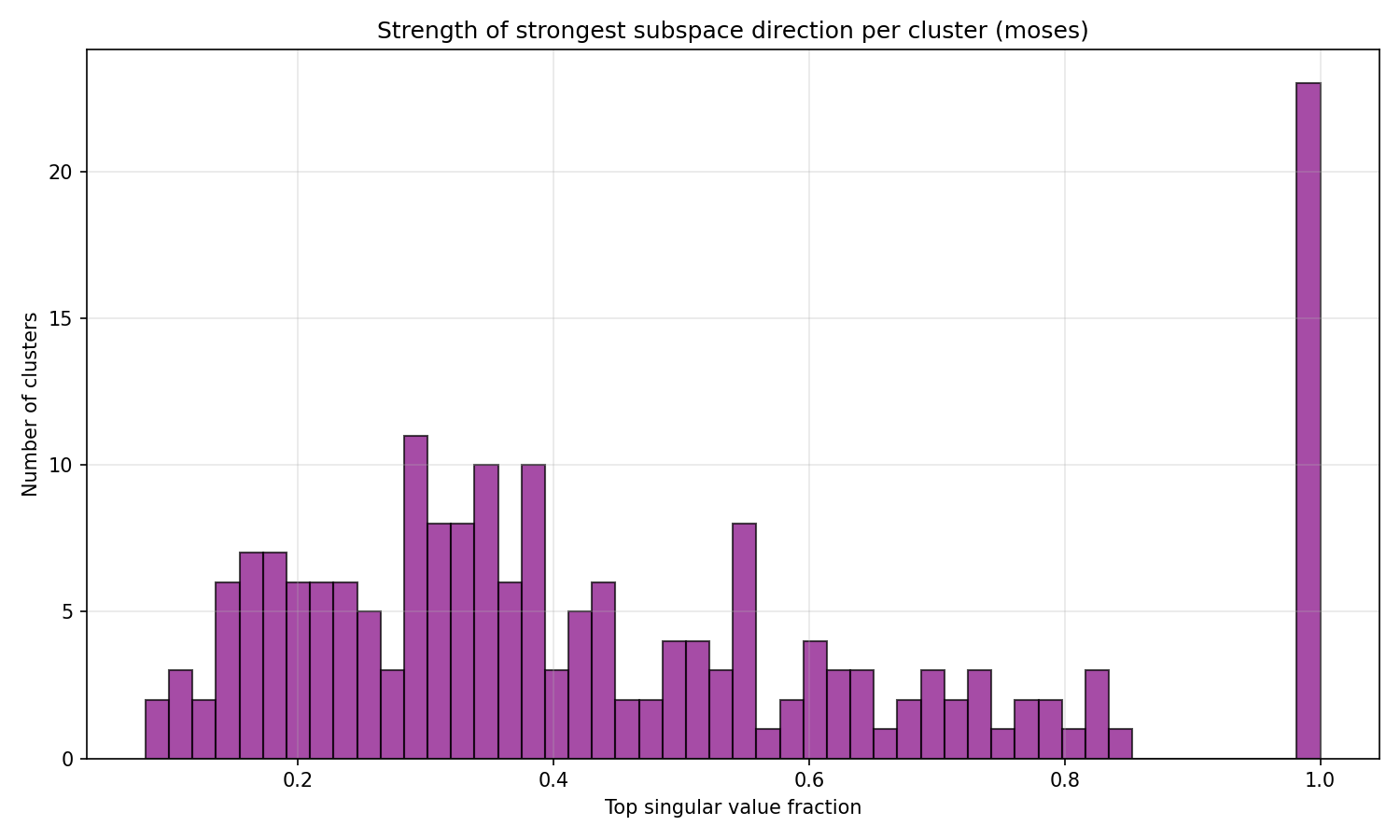}
        \caption{Distribution of the strength of the strongest subspace direction per cluster for spectral co-clustering on MOSES with 300 clusters; shows that the top singular value captures a significant amount of the energy for most clusters, averaging 65.26\%.}
        \label{fig:moses_cluster variance}
    \end{subfigure}

    \vspace{0.5em}

    \begin{subfigure}[t]{0.45\textwidth}
        \centering
        \includegraphics[width=\linewidth]{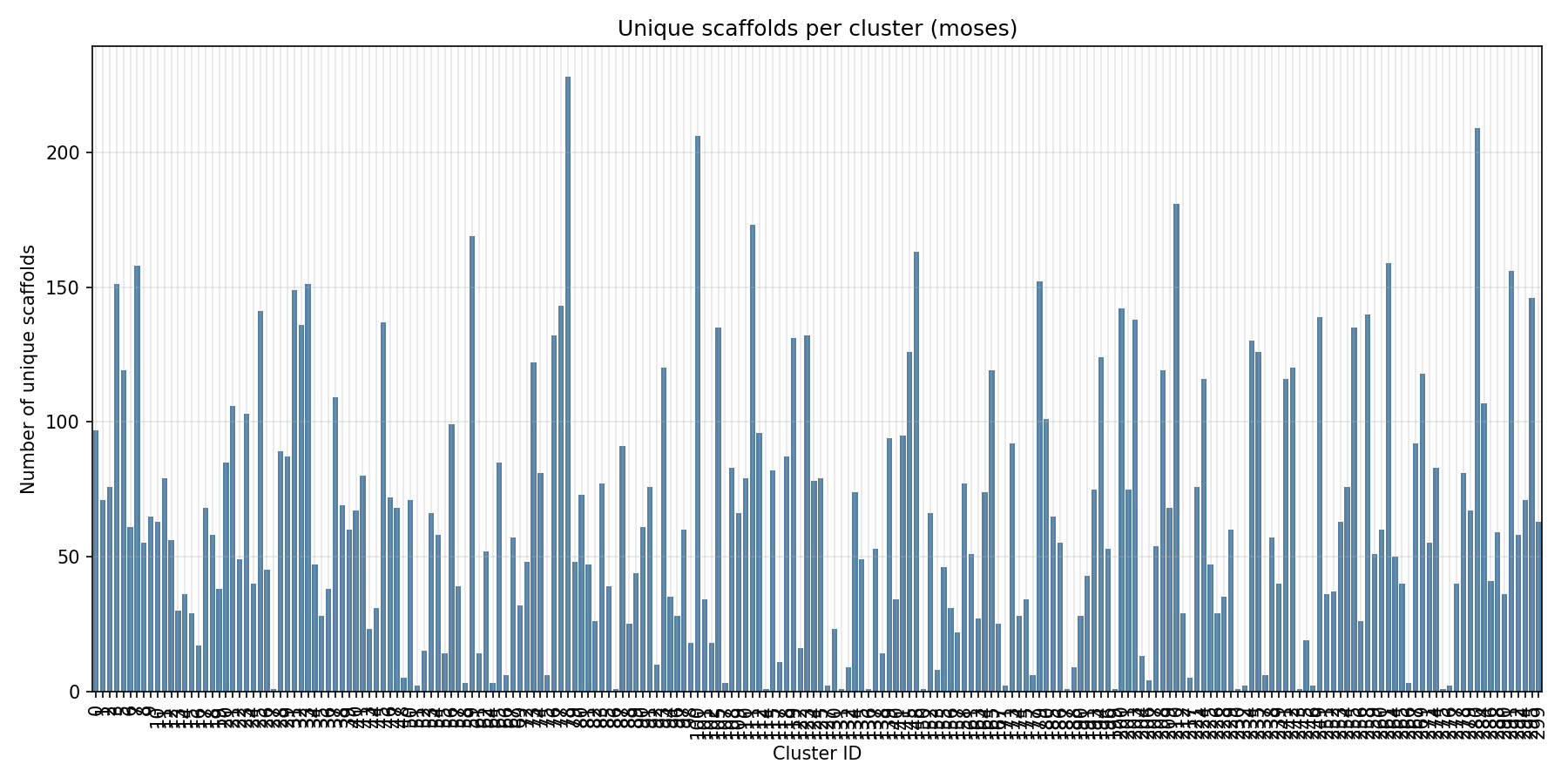}
        \caption{Barplot of the number of unique scaffold within each of the 300 clusters from spectral co-clustering on MOSES. Each bar (x-axis) represents a specific cluster. The average number of unique scaffolds per cluster is 65.}
        \label{fig:moses_unique_scaffolds}
    \end{subfigure}
    \hfill
    \begin{subfigure}[t]{0.45\textwidth}
        \centering
        \includegraphics[width=\linewidth]{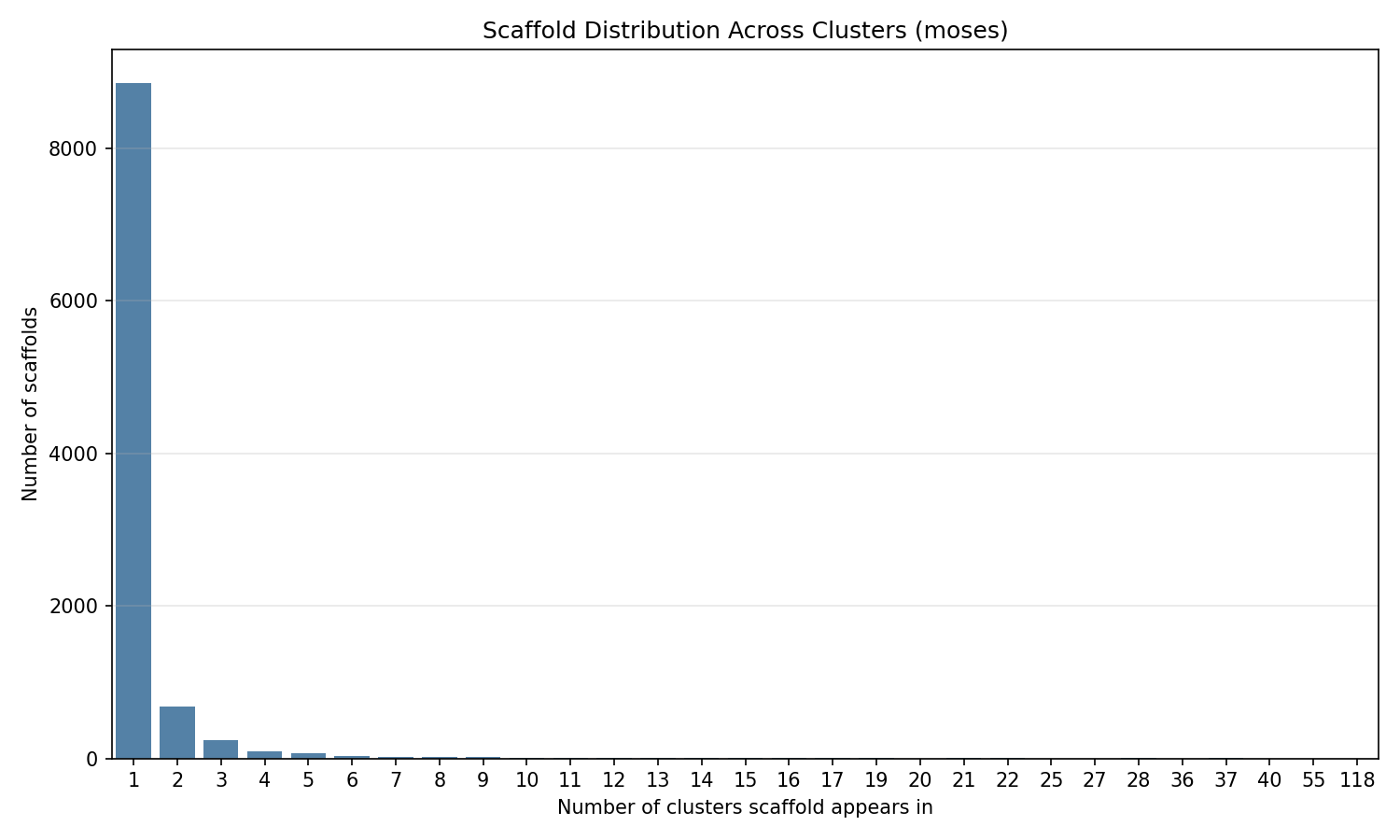}
        \caption{Barplot showing the scaffold distribution across clusters for spectral co-clustering on MOSES with 300 clusters; 87.6\% of scaffolds only occur in a singular cluster. The relationship between scaffolds and clusters is many-to-one.}
        \label{fig:moses_cluster_scaffolds}
    \end{subfigure}

    \caption{Analysis of spectral co-clustering with 300 clusters on the MOSES dataset. The resultant clusters are semantically meaningful for MOSES.}
    \label{fig:moses_cluster_analysis}
\end{figure}

\begin{figure}[t]
    \centering
    \begin{subfigure}[t]{0.45\textwidth}
        \centering
        \includegraphics[width=\linewidth]{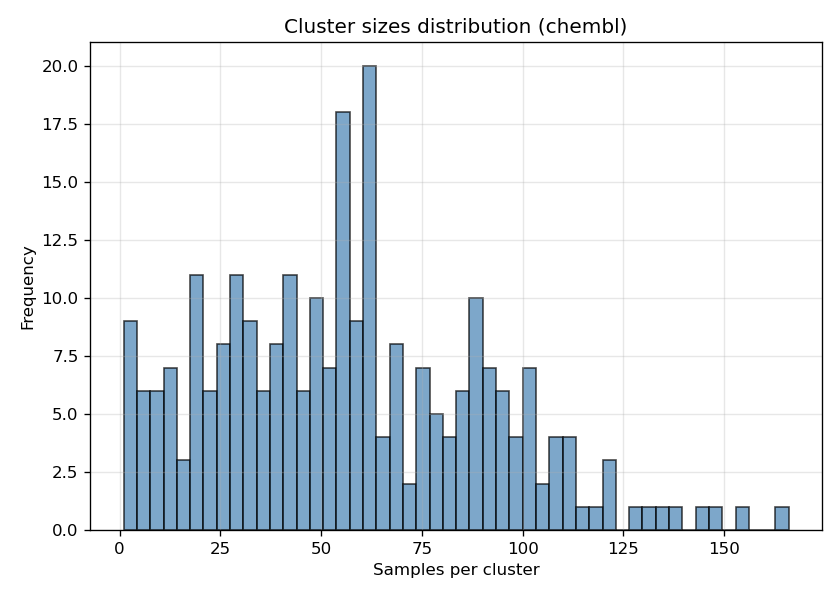}
        \caption{Distribution of cluster sizes for spectral co-clustering on ChEMBL with 300 clusters; the average cluster size is 57 samples per cluster, with an average rank of 10.}
        \label{fig:chembl_cluster_sizes}
    \end{subfigure}
    \hfill
    \begin{subfigure}[t]{0.45\textwidth}
        \centering
        \includegraphics[width=\linewidth]{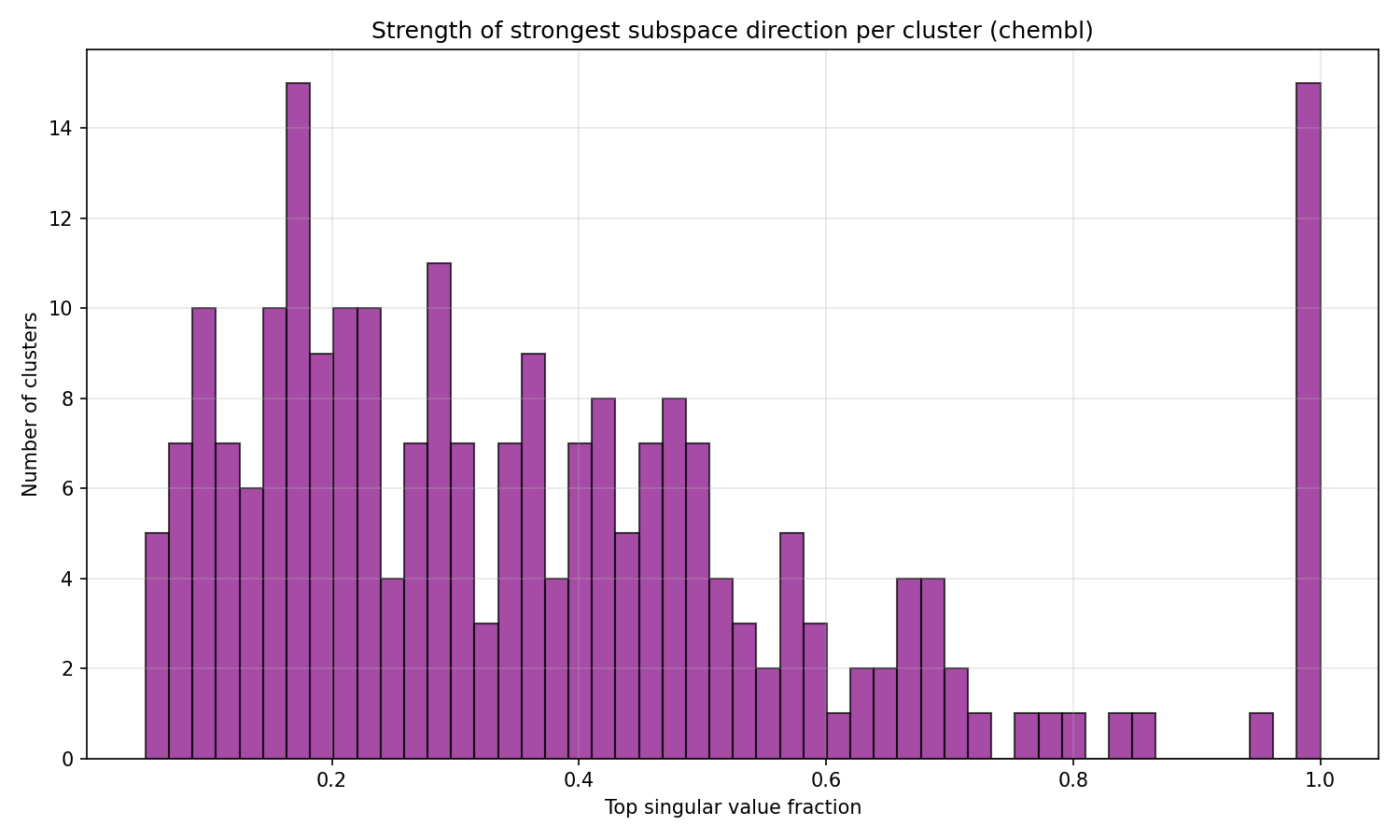}
        \caption{Distribution of the strength of the strongest subspace direction per cluster for spectral co-clustering on ChEMBL with 300 clusters; shows that the top singular value captures a significant amount of the energy for most clusters, averaging 42.06\%.}
        \label{fig:chembl_cluster variance}
    \end{subfigure}

    \vspace{0.5em}

    \begin{subfigure}[t]{0.45\textwidth}
        \centering
        \includegraphics[width=\linewidth]{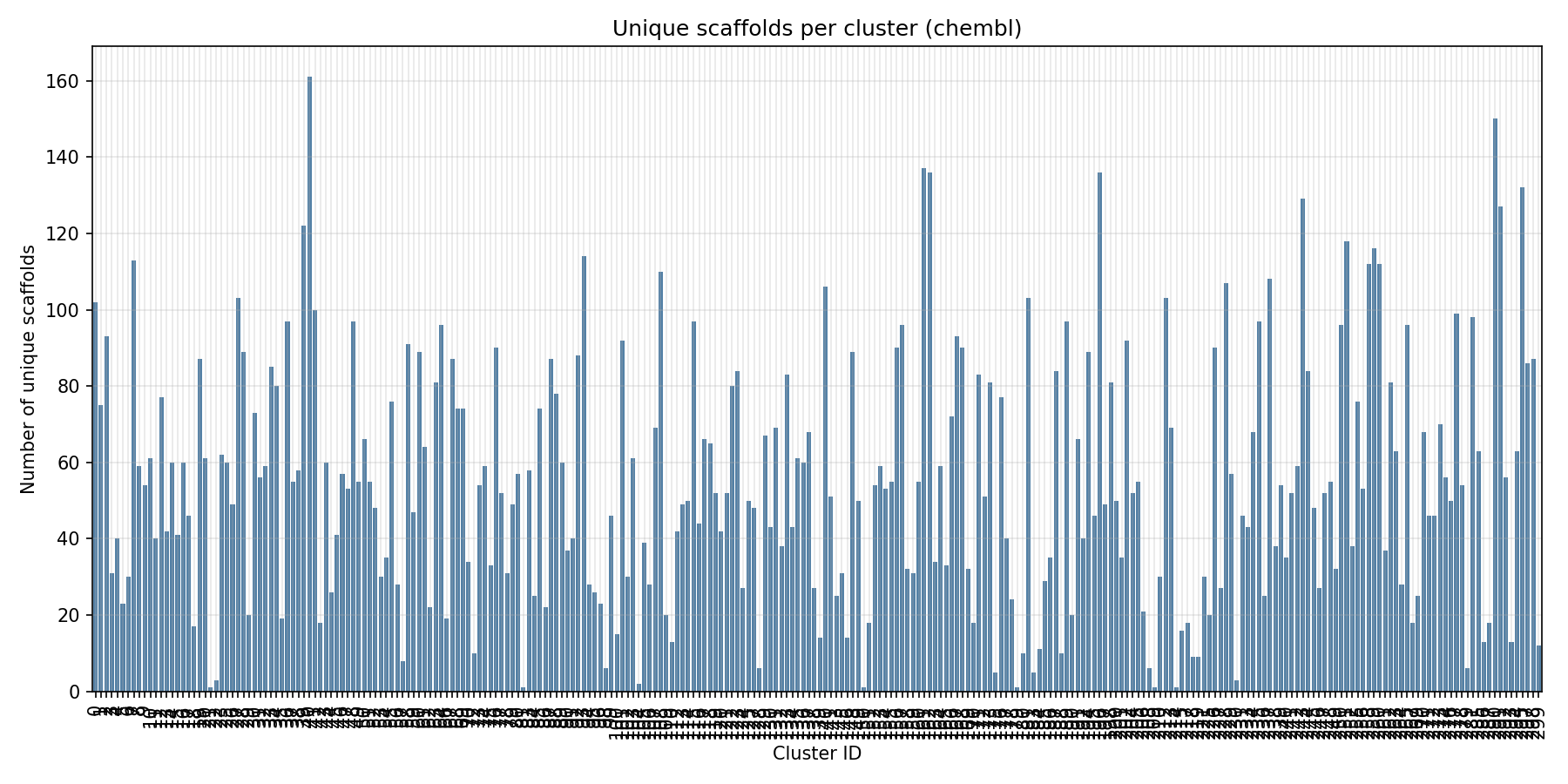}
        \caption{Barplot of the number of unique scaffold within each of the 300 clusters from spectral co-clustering on ChEMBL. Each bar (x-axis) represents a specific cluster. The average number of unique scaffolds per cluster is 53.}
        \label{fig:chembl_unique_scaffolds}
    \end{subfigure}
    \hfill
    \begin{subfigure}[t]{0.45\textwidth}
        \centering
        \includegraphics[width=\linewidth]{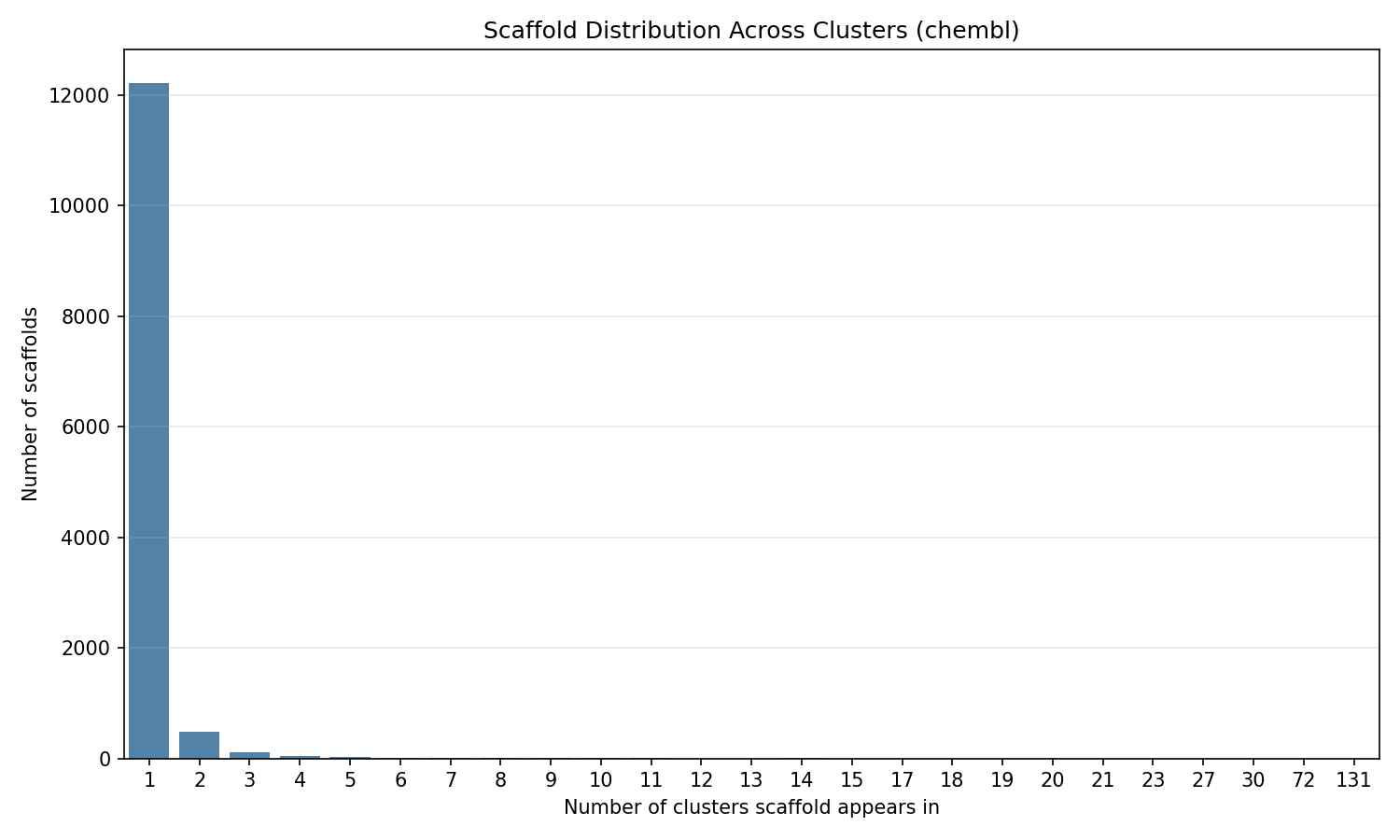}
        \caption{Barplot showing the scaffold distribution across clusters for spectral co-clustering on ChEMBL with 300 clusters; 94.5\% scaffolds only occur in a singular cluster. The relationship between scaffolds and clusters is many-to-one.}
        \label{fig:chembl_cluster_scaffolds}
    \end{subfigure}

    \caption{Analysis of spectral co-clustering with 300 clusters on the ChEMBL dataset. The resultant clusters are semantically meaningful for ChEMBL.}
    \label{fig:chembl_cluster_analysis}
\end{figure}

We provide a full analysis of the resultant clusters from spectral co-clustering on each dataset. We confirm for each dataset that spectral co-clustering yields semantically meaningful clusters (Figure \ref{fig:zinc_cluster_analysis} for ZINC, Figure \ref{fig:qm9_cluster_analysis} for QM9, Figure \ref{fig:moses_cluster_analysis} for MOSES, and Figure \ref{fig:chembl_cluster_analysis} for ChEMBL).

\subsection{Interpreting Co‑Clustering Results}

The orthogonality and low overlap provided by spectral co‑clustering do not by themselves guarantee that the resulting clusters are interpretable or meaningful with respect to the underlying chemistry. In other words, low overlap $\epsilon$ is a necessary but not a sufficient condition for meaningful structure. Whether clusters correspond to chemically coherent or scaffold‑enriched groups depends on the data distribution and the latent structure learned by the model.

We validate the meaningfulness of the spectral co‑clustering output through several empirical diagnostics reported in Section \ref{sec: co-cluster analysis}.

\paragraph{Cluster scaffold uniqueness:} We measure the fraction of scaffolds that are unique to each cluster and the distribution of scaffolds per cluster. Higher scaffold specificity suggests that clusters capture chemically distinct families rather than arbitrary partitions.

\paragraph{Subspace strength:} Within each cluster, we compute the singular value decomposition and quantify the fraction of variance captured by the dominant direction. Clusters with a strong dominant mode indicate coherent representation structure within the subspace.

\paragraph{Chemical similarity:} We compute average within‑cluster Tanimoto similarity and SMILES edit distance to assess whether molecules grouped by clustering are chemically and structurally similar beyond merely sharing latent activation patterns.

\paragraph{Bipartite cut statistics:} By interpreting the scaffold–cluster assignment as a cut on the bipartite graph between scaffolds and clusters, we quantify the number of edges crossing the cut relative to randomized assignments. Fewer cut edges than a random baseline indicate alignment between chemical motifs and cluster structure.

Together, these diagnostics demonstrate that spectral co‑clustering not only yields mathematically orthogonal subspaces, but also uncovers clusters that reflect meaningful chemical and structural patterns in the data. Additional cluster analysis visualizations for each dataset are presented below.

\subsection{Cluster Statistics}


We assess chemical similarity within clusters. We compute the average pairwise Tanimoto similarity and SMILES Levenshtein edit distance among molecules assigned to the same cluster and report the results in Table \ref{tab:cluster-tanimoto}. Spectral co-clustering yields substantially higher within-cluster Tanimoto similarity and lower edit distance compared to random assignments (R), indicating that clusters group chemically and structurally related molecules rather than arbitrary collections. These data confirm that the spectral co-clustering method produces semantically meaningful clusters for molecular data.

\subsection{Within Cluster Molecular Similarity}
\begin{table}[htbp]
\centering
\caption{Within-cluster chemical and structural similarity metrics for spectral co-clustering. We report the average pairwise Tanimoto similarity (TS) (fingerprint-based) and average Levenshtein edit distance among SMILES in each cluster. Higher Tanimoto similarity and lower edit distance indicate that clusters contain chemically and structurally related molecules. Randomly assigned clusters (designated with (R)) are included for comparison.}
\vspace{6pt}

\label{tab:cluster-tanimoto}
\begin{tabular}{lcccc}
\hline
 & TS $\uparrow$ & Edit $\downarrow$ & TS (R) & Edit (R) \\
\hline

chEMBL  & \textbf{0.144} & \textbf{46.61} & 0.111 & 54.28 \\
moses   & \textbf{0.180} & \textbf{21.49} & 0.133 & 25.03 \\
qm9     & \textbf{0.162} & \textbf{7.10} & 0.078 & 9.78 \\
ZINC    & \textbf{0.156} & \textbf{30.28} & 0.119 & 34.35 \\

\hline
\end{tabular}
\end{table}

The improvement in Tanimoto similarity is highly statistically significant (paired $t$-test, $p = 2.6 \times 10^{-20}$; Wilcoxon signed-rank test, $p = 3.9 \times 10^{-18}$), with a large effect size (Cohen's $d = 0.93$). The bootstrap confidence interval $[0.040,\, 0.057]$ excludes zero, indicating a consistent and practically meaningful improvement.

It is important to note, however, that these metrics have limitations. Tanimoto similarity captures fingerprint-level similarity, which may miss slight scaffold variations, stereochemistry, or functional group rearrangements. Similarly, Levenshtein edit distance on SMILES strings is sensitive to the particular linearization of the molecule and does not necessarily reflect true topological or scaffold similarity. There also may be substrings or molecular substructures (such as carbon rings) which repeat within a scaffold, causing the edit distance to be arbitrarily large even for structurally similar molecules. Overall, these results do indeed suggest that spectral co-clustering can group molecules with shared chemical features more effectively than random assignment.

\begin{figure}[t]
    \centering
    \begin{subfigure}[t]{0.425\textwidth}
        \centering
        \includegraphics[width=\linewidth]{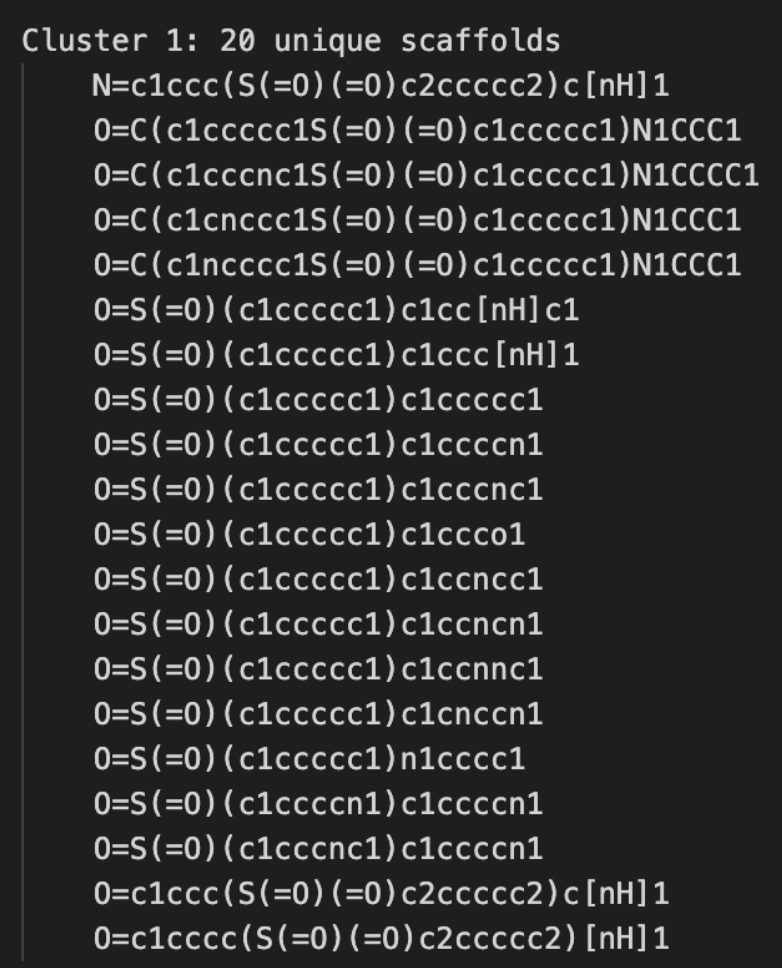}
        \caption{Unique scaffolds from cluster 1 (arbitrary) of the normal spectral co-clustering cluster assignment.}
        \label{fig:ex_scc}
    \end{subfigure}
    \hfill
    \begin{subfigure}[t]{0.45\textwidth}
        \centering
        \includegraphics[width=\linewidth]{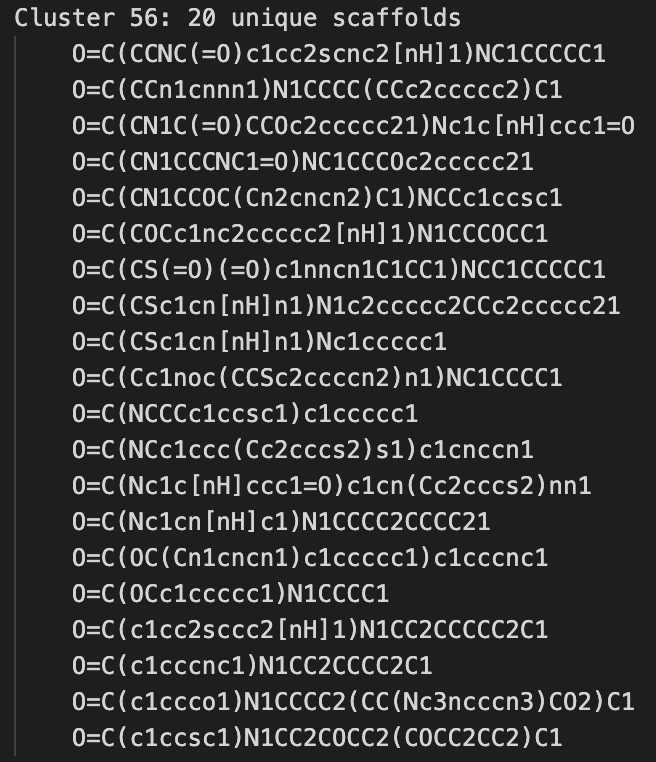}
        \caption{Unique scaffolds from cluster 56 (arbitrary) of the randomized spectral co-clustering cluster assignment.}
        \label{fig:ex_rand}
    \end{subfigure}

    \caption{Comparison of unique scaffolds in a single cluster under (a) spectral co-clustering (b) versus random cluster assignment. Subtle differences in SMILES strings illustrate that simple similarity metrics may not fully capture scaffold-level relationships.}
    \label{fig:example_cluster_molecules}
\end{figure}

We illustrate the aforementioned shortcoming of similarity measures in Figure \ref{fig:example_cluster_molecules}. Figure \ref{fig:ex_scc} shows an example of the scaffolds that occur in a cluster resulting from spectral co-clustering, and \ref{fig:ex_rand} shows an example of the scaffolds in an example cluster from random assignment. We selected two random clusters with the same number of scaffolds from each cluster assignment method for comparison. All scaffolds within a are unique; they may only differ by the placement or value of a single character. Slight differences in SMILES highlight that standard similarity measures can underestimate scaffold-level relationships.

\section{Section \ref{sec:piecewise-test} Experimental Setup} 
\label{Appdx: steering direction experiment}

\paragraph{Setup.} For each dataset and property we compute a contrastive activation direction within every cluster, using the full $4096$ dimensions rather than the coordinate-restricted subspace, so that the measured angles reflect direction rather than support. We then form two matrices over cluster pairs: the pairwise angle $\theta_{ij}$ between local directions, and the cross-cluster average Tanimoto similarity $T_{ij}$ over Morgan fingerprints of 20 molecules sampled per cluster. Under the curvature account, $\theta_{ij}$ should decrease with $T_{ij}$.
 
\paragraph{Statistics.} Cluster pairs are not independent: pairs sharing a cluster are coupled. We therefore assess significance with a Mantel permutation test, which permutes the joint row/column indices of one matrix ($n_{\mathrm{perm}} = 10,000$) rather than treating pairs as exchangeable. Smaller clusters yield noisier direction estimates and are also more chemically homogeneous, which could manufacture the correlation; we control for this by residualizing both $\theta_{ij}$ and $T_{ij}$ against $\min(N_i, N_j)$ before correlating.

\section{Comparison with Naive Global Steering}
\label{Appdx: naive global}

In this section we provide baselines against no steering and naive global steering.
Our claim is not only that the clustered vector from ChemSteer outperforms the naive one, but that the incoherent-subspace decomposition is a better model of how the LLM itself represents molecular structure. That is, the representation space is not organized as a single coherent latent manifold but as disjoint feature subspaces in superposition, consistent with the superposition hypothesis we build on in the Introduction. A single global CAA vector computed over the whole dataset is then an average that mixes signals from every subspace. A locally-computed vector, by contrast, is extracted only from the coordinates relevant to its own subspace and contains less noise. This is also consistent with what we already observe geometrically in Appendix \ref{Appdx: steering angles and model alignment} and with our discussion of Table \ref{tab: alignment} therein. 

We ran the following ablation experiment using the naive single global vector and a no steering setting. In both cases, ChemSteer remains the most effective method, beating both of these ablations. This is evidence that the steering is effective over unsteered generation, and that the ChemSteer composite vector outperforms the naive global one.

\begin{table}[t]
\centering
\caption{Top-100 molecular property scores (mean $\pm$ standard deviation) for no steering, naive global steering, and the original ChemSteer method.}
\label{tab:steering_comparison}
\begin{tabular}{llccc}
\toprule
Method & Dataset & LogP & QED & SA \\
\midrule
\multirow{4}{*}{No steer}
& ChEMBL & $3.62 \pm 0.87$ & $0.87 \pm 0.03$ & $1.86 \pm 0.21$ \\
& MOSES  & $3.82 \pm 0.58$ & $0.88 \pm 0.03$ & $1.93 \pm 0.13$ \\
& QM9    & $1.50 \pm 0.45$ & $0.81 \pm 0.02$ & $2.63 \pm 0.31$ \\
& ZINC   & $2.87 \pm 0.42$ & $0.88 \pm 0.04$ & $2.05 \pm 0.27$ \\
\midrule
\multirow{4}{*}{Naive global steer}
& ChEMBL & $5.02 \pm 0.61$ & $0.86 \pm 0.03$ & $1.90 \pm 0.13$ \\
& MOSES  & $3.95 \pm 0.56$ & $0.90 \pm 0.02$ & $1.92 \pm 0.12$ \\
& QM9    & $0.54 \pm 0.66$ & $0.58 \pm 0.04$ & $2.95 \pm 0.50$ \\
& ZINC   & $4.34 \pm 0.67$ & $0.89 \pm 0.03$ & $1.94 \pm 0.20$ \\
\midrule
\multirow{4}{*}{Original ChemSteer}
& ChEMBL & $5.24 \pm 1.19$ & $0.94 \pm 0.10$ & $1.55 \pm 0.18$ \\
& MOSES  & $6.68 \pm 0.64$ & $0.95 \pm 0.00$ & $1.50 \pm 0.08$ \\
& QM9    & $2.70 \pm 0.16$ & $0.92 \pm 0.01$ & $1.61 \pm 0.17$ \\
& ZINC   & $6.82 \pm 0.71$ & $0.94 \pm 0.00$ & $1.54 \pm 0.10$ \\
\bottomrule
\end{tabular}
\end{table}

\begin{table}[t]
\centering
\caption{Overall averages for molecular property scores (mean $\pm$ standard deviation) for no steering, naive global steering, and the original ChemSteer method.}
\label{tab:steering_comparison_overall_averages}
\begin{tabular}{llccc}
\toprule
Method & Dataset & LogP & QED & SA \\
\midrule
No Steer & ChEMBL & 3.62$\pm$1.55 & 0.68$\pm$0.17 & 2.53$\pm$0.62 \\
& MOSES & 2.38$\pm$1.19 & 0.78$\pm$0.09 & 2.48$\pm$0.51 \\
& QM9 & 0.91$\pm$1.30 & 0.57$\pm$0.16 & 4.04$\pm$0.92 \\
& ZINC & 2.85$\pm$1.41 & 0.74$\pm$0.13 & 2.84$\pm$0.92 \\
\midrule
Global & ChEMBL & 3.52$\pm$1.12 & 0.69$\pm$0.16 & 2.59$\pm$0.57 \\
& MOSES & 2.54$\pm$1.09 & 0.79$\pm$0.11 & 2.41$\pm$0.43 \\
& QM9 & 3.42$\pm$5.49 & 0.42$\pm$0.18 & 4.08$\pm$0.96 \\
& ZINC & 2.67$\pm$1.35 & 0.74$\pm$0.14 & 2.67$\pm$0.58 \\
\midrule
ChemSteer & ChEMBL & 2.46$\pm$2.63 & 0.73$\pm$0.15 & 3.01$\pm$0.82 \\
& MOSES & 0.30$\pm$0.74 & 0.47$\pm$0.13 & 4.26$\pm$0.40 \\
& QM9 & 0.24$\pm$0.93 & 0.53$\pm$0.15 & 3.88$\pm$0.95 \\
& ZINC & 2.45$\pm$1.59 & 0.81$\pm$0.16 & 2.45$\pm$0.69 \\
\bottomrule
\end{tabular}
\end{table}

We distinguish between two complementary measures of steering performance: (i) the mean property values of the top 100 generated molecules, which measure the ability to produce high-performing candidates for a specified optimization objective, and (ii) the mean property values across the full generated set, which characterize the broader output distribution. These measures capture different aspects of generation and need not exhibit the same trends.

The top-100 results demonstrate that ChemSteer can produce molecules with strongly optimized target properties across datasets. However, improvements among the highest-performing candidates do not necessarily translate into improvements across the entire generated distribution. In our same-backbone comparisons, the full-distribution results are mixed. In particular, overall LogP is lower under ChemSteer than under both non-steered and naive global steering on all four datasets. The largest differences in QED and SA occur on MOSES, where ChemSteer obtains an overall QED of 0.47 and SA of 4.26, compared with 0.78 and 2.48 under non-steered generation and 0.79 and 2.41 under naive global steering, respectively.

We also highlight that SA exhibits a different relationship to local chemical structure than LogP and QED. SA exhibits a different relationship to local chemical structure than LogP and QED. It is computed from structural features that are strongly associated with molecular scaffolds, and this makes its variation more closely tied to scaffold identity. Therefore, the extent to which cluster-local directions capture SA variation depends on how scaffold identity is distributed across clusters. This provides context for the dataset-dependent behavior of SA steering, although it does not imply uniformly improved SA across the full generated distribution. The full-distribution results, particularly on MOSES, demonstrate that candidate-level SA optimization and average SA behavior can differ substantially. This may reflect the comparatively weak or heterogeneous alignment of SA property variation within local clusters which would potentially limit the effectiveness of a single local steering direction (which does not span a region of much change, hence making the steering direction uninformative in this direction, i.e. the CAA direction within this cluster was computed from top and bottom quartile sets which have very similar values) across chemically diverse scaffolds.

\section{ChemSteer Performance on Enamine and PubChem} 
\label{Appdx: enamine and pubchem}

To further evaluate the generalizability of ChemSteer across diverse molecular populations and varying regions of chemical space, we conducted additional experiments using the Enamine and PubChem datasets. We followed the same experimental and evaluation protocol described in the main paper, applying ChemSteer independently to each dataset and evaluating the resulting molecules with respect to LogP, quantitative estimate of drug-likeness (QED), and synthetic accessibility (SA).

We compare ChemSteer against unsteered generation on both datasets. For each property, we report the mean and standard deviation across the top-100 molecules, the complete evaluated molecular population, and the bottom-100 molecules. 
Table~\ref{tab: enaime and pubchem} summarizes the results. ChemSteer consistently improves the reported averages across both datasets and all three evaluation groups. In particular, ChemSteer increases the overall mean LogP from $2.25$ to $2.96$ on Enamine and from $3.53$ to $6.97$ on PubChem. The increase of the bottom-100 average LogP molecules is important because it shows that the overall increase does not come merely from the high-end values pulling the mean. The piecewise linear, local steering of ChemSteer handles this, and effectively increases LogP values across the entire range. ChemSteer also improves QED and decreases SA across both, as desired.

The PubChem results are particularly notable given the broad range of molecular property values in this dataset. ChemSteer achieves improvements in both the overall and bottom-100 LogP averages, demonstrating that its locally adaptive steering mechanism can operate across a heterogeneous molecular population. These results provide additional evidence that ChemSteer generalizes beyond the molecular distributions evaluated in the main experiments.

\begin{table}[t]
\centering
\caption{Comparison of molecular property distributions for ChemSteer and unsteered generation on Enamine and PubChem datasets. Values are reported as mean $\pm$ standard deviation.}
\label{tab: enaime and pubchem}
\resizebox{\textwidth}{!}{%
\begin{tabular}{lcccc}
\toprule
\textbf{Metric} & \textbf{Enamine + ChemSteer} & \textbf{Enamine Unsteered} & \textbf{PubChem + ChemSteer} & \textbf{PubChem Unsteered} \\
\midrule
LogP Top-100 Avg.    & $5.73 \pm 0.88$ & $4.95 \pm 0.02$ & $24.99 \pm 10.93$ & $23.86 \pm 9.78$ \\
LogP Total Avg.      & $2.96 \pm 1.31$ & $2.25 \pm 1.40$ & $6.97 \pm 2.08$ & $3.53 \pm 3.27$ \\
LogP Bottom-100 Avg. & $1.21 \pm 1.31$ & $-1.66 \pm 0.36$ & $1.11 \pm 0.83$ & $-5.89 \pm 10.45$ \\
\midrule
QED Top-100 Avg.     & $0.93 \pm 0.01$ & $0.78 \pm 0.07$ & $0.94 \pm 0.05$ & $0.84 \pm 0.00$ \\
QED Total Avg.       & $0.70 \pm 0.15$ & $0.68 \pm 0.13$ & $0.67 \pm 0.19$ & $0.59 \pm 0.24$ \\
QED Bottom-100 Avg.  & $0.62 \pm 0.13$ & $0.28 \pm 0.04$ & $0.46 \pm 0.16$ & $0.02 \pm 0.00$ \\
\midrule
SA Top-100 Avg.      & $2.03 \pm 0.10$ & $3.05 \pm 0.45$ & $1.66 \pm 0.83$ & $2.17 \pm 0.27$ \\
SA Total Avg.        & $3.20 \pm 0.61$ & $3.53 \pm 0.77$ & $2.84 \pm 0.72$ & $3.06 \pm 0.91$ \\
SA Bottom-100 Avg.   & $4.00 \pm 0.57$ & $5.40 \pm 0.21$ & $3.58 \pm 0.55$ & $7.52 \pm 0.84$ \\
\bottomrule
\end{tabular}}
\end{table}

\section{GPT2 and Layer Experiments}
\label{Appx: layers}

\subsection{GPT2}

We also show performance using GPT2 as the backbone for ChemSteer in place of SmileyLlama in Table \ref{tab:gpt2_smileyllama_comparison}.

\begin{table}[t]
    \centering
    \caption{Top-100 steering performance comparison between ChemSteer models using SmileyLlama and GPT-2 backbones across datasets and molecular properties.}
    \label{tab:gpt2_smileyllama_comparison}
    \small
    \setlength{\tabcolsep}{5pt}
    \begin{tabular}{lccc|ccc}
    \toprule

    & \multicolumn{3}{c|}{ChemSteer (SmileyLlama)} 
    & \multicolumn{3}{c}{ChemSteer (GPT-2)} \\

    Dataset & LogP & QED & SA & LogP & QED & SA \\
    
    \midrule

    ChEMBL   & $5.24 \pm 1.19$ & $0.94 \pm 0.10$ & $1.55 \pm 0.18$
             & $2.25 \pm 0.35$ & $0.94 \pm 0.00$ & $1.92 \pm 0.10$ \\

    MOSES    & $6.68 \pm 0.64$ & $0.95 \pm 0.00$ & $1.50 \pm 0.08$
             & $4.34 \pm 0.46$ & $0.94 \pm 0.00$ & $1.91 \pm 0.09$ \\

    QM9      & $2.70 \pm 0.16$ & $0.92 \pm 0.01$ & $1.61 \pm 0.17$
             & $2.19 \pm 0.50$ & $0.94 \pm 0.01$ & $1.92 \pm 0.16$ \\

    ZINC250K & $6.82 \pm 0.71$ & $0.94 \pm 0.00$ & $1.54 \pm 0.10$
             & $3.22 \pm 0.39$ & $0.94 \pm 0.00$ & $1.91 \pm 0.09$ \\

    \bottomrule
    \end{tabular}
\end{table}

\subsection{Layer Ablation}
\label{Appx: 24}
To further explore the effect of the layer from which we extract our representations, we perform a study using a 5000 molecule subset of the ZINC dataset used in our other experiments. We extract latent representations from layers 1, 12, 20, 24, 28 and 31 of SmileyLlama, and calculate the cosine similarities between the sparse and dense local vectors, using 100 clusters due to the smaller dataset size. We see similar values between layers (Table \ref{tab:layer_steering_alignment}) and pick layer 24 for the rest of our analysis, aligned with insights from \citep{rogers2020primerbertologyknowbert, subramani-etal-2022-extracting}. 

\begin{table}[h]
\centering
\caption{Cosine similarity between sparse and dense local steering vectors using GPT2 (computed over non-zero sparse features). Higher is better.}
\label{tab:gpt2_sparse_dense_align}
\begin{tabular}{lccc}
\toprule
Dataset & LogP & QED & SA \\
\midrule
ChEMBL & 0.981 & 0.981 & 0.980 \\
MOSES  & 0.979 & 0.981 & 0.979 \\
QM9    & 0.982 & 0.980 & 0.983 \\
ZINC   & 0.979 & 0.978 & 0.979 \\
\bottomrule
\end{tabular}
\end{table}

\begin{table}[t]
\centering
\caption{Cosine similarity between sparse and dense local steering vectors extracted from different layers of the model using a 5000-molecule subset of ZINC.}
\label{tab:layer_steering_alignment}
\small
\setlength{\tabcolsep}{4pt}
\begin{tabular}{c|ccc}
\toprule
Layer & LogP & QED & SA \\
\midrule
0  & 0.924 & 0.925 & 0.915 \\
1  & 0.913 & 0.917 & 0.916 \\
2  & 0.920 & 0.917 & 0.917 \\
3  & 0.912 & 0.908 & 0.909 \\
4  & 0.905 & 0.912 & 0.916 \\
5  & 0.920 & 0.919 & 0.916 \\
6  & 0.920 & 0.920 & 0.916 \\
7  & 0.921 & 0.919 & 0.913 \\
8  & 0.920 & 0.917 & 0.916 \\
9  & 0.916 & 0.915 & 0.923 \\
10 & 0.925 & 0.917 & 0.923 \\
11 & 0.918 & 0.922 & 0.922 \\
12 & 0.924 & 0.916 & 0.920 \\
13 & 0.915 & 0.923 & 0.911 \\
14 & 0.915 & 0.907 & 0.928 \\
15 & 0.915 & 0.916 & 0.918 \\
16 & 0.917 & 0.915 & 0.916 \\
17 & 0.915 & 0.909 & 0.916 \\
18 & 0.912 & 0.905 & 0.919 \\
19 & 0.916 & 0.905 & 0.925 \\
20 & 0.908 & 0.902 & 0.910 \\
21 & 0.915 & 0.907 & 0.909 \\
22 & 0.913 & 0.911 & 0.905 \\
23 & 0.915 & 0.904 & 0.914 \\
24 & 0.909 & 0.900 & 0.913 \\
25 & 0.925 & 0.916 & 0.924 \\
26 & 0.906 & 0.905 & 0.912 \\
27 & 0.918 & 0.906 & 0.910 \\
28 & 0.908 & 0.896 & 0.908 \\
29 & 0.896 & 0.900 & 0.904 \\
30 & 0.883 & 0.883 & 0.898 \\
31 & 0.859 & 0.853 & 0.857 \\
\bottomrule
\end{tabular}
\end{table}

\subsection{ChemSteer with Random Clustering}
\label{Appx: random}

In order to evaluate the effectiveness of spectral co-clustering in capturing property signals, we compare the results in Table \ref{tab: alignment} to the alignment between sparse and dense steering vectors calculated from random clusters. We construct these random clusters by first randomly assigning 15,000 samples to 300 clusters. For each cluster, we then identify and retain the top 20 dimensions when sparsifying, based on feature importance within the cluster. This mirrors the role of spectral co-clustering, which similarly identifies a small set of important dimensions for each cluster. We present the results in Table \ref{tab:random_steering_alignment}. Although we see the similarities drop under random clustering, we still see some alignment. Prior work on steering vector evaluation \citep{tan2025analyzing} shows that steering effectiveness depends on the dataset and the presence of properties that align with linear control directions. Our results are consistent with this view: the dataset exhibits structure that naturally supports steering, and spectral co-clustering further isolates property-specific subspaces.

\begin{table}[htbp]
\centering
\caption{Random}
\label{tab:random_steering_alignment}
\begin{tabular}{l c c c}
\hline
Dataset & LogP & QED & SA \\
\hline
ChEMBL & 0.78 & 0.83 & 0.85\\
MOSES  & 0.77 & 0.78 & 0.78 \\
QM9    & 0.83 & 0.83 & 0.84 \\
ZINC   & 0.83 & 0.78 & 0.85 \\
\hline
\end{tabular}
\end{table}

\section{Steering Vector Parameters}
\label{Appx: thresholds}

\paragraph{Quartile Thresholds} To define steering directions, we compute quartile thresholds over the distributions of property-specific steering vectors. For each dataset, we compute the top and bottom 25\% values for each property. This allows us to calculate a distinct direction high and low values for each property.  
Table~\ref{tab:steering_bottom_top} summarizes the property quartile thresholding values across datasets. 

\begin{table}[t]
\centering
\caption{Property statistics for bottom and top 25\% steering vectors across datasets.}
\label{tab:steering_bottom_top}
\begin{tabular}{llcc}
\toprule
Dataset & Metric & Bottom 25\% & Top 25\% \\
\midrule
ZINC & SA   & 2.414 & 3.518 \\
     & QED  & 0.651 & 0.839 \\
     & LogP & 1.797 & 3.53 \\
\midrule
QM9 & SA   & 3.595 & 4.929 \\
    & QED  & 0.429 & 0.516 \\
    & LogP & 0.367 & 1.325 \\
\midrule
ChEMBL & SA   & 2.425 & 3.509 \\
       & QED  & 0.360 & 0.721 \\
       & LogP & 2.517 & 4.676 \\
\midrule
MOSES & SA   & 2.121 & 2.717 \\
      & QED  & 0.757 & 0.876 \\
      & LogP & 1.740 & 3.251 \\
\bottomrule
\end{tabular}
\end{table}

\paragraph{Coefficients} Table~\ref{tab:coefficients} contains the coefficients, or $\alpha$ values for each steering vector, and for each dataset, determined via a sweep on $\alpha$ values. This value is applied as described in Section \ref{sec: method}, as a multiplicative factor on the steering vector during generation. We steer LogP and QED up, while steering SA down (indicated by the negative coefficient values). 

\begin{table}[htbp]
\centering
\caption{Coefficients for Global Steering vectors}
\label{tab:coefficients}
\begin{tabular}{lccc}
\hline

\textbf{Dataset} & \textbf{LogP} & \textbf{QED} & \textbf{SA} \\
\hline
chEMBL & 2 & 2 & -2 \\
moses   & 5 & 3 & -1 \\
qm9 & 3 & 3 & -2 \\
ZINC & 2 & 2 & -2 \\

\hline
\end{tabular}
\end{table}

\section{Overall Performance Averages}
\label{Appdx: overall averages}

Tables \ref{tab: overall_averages_chembl_moses} and \ref{tab: overall_averages_qm9_zinc} report the overall dataset averages for improves property values using ChemSteer and baseline methods. ChemSteer has the best performance across the board (with the exception of QED on MOSES, where it is on par with the other methods). 

\begin{table*}[t]
\centering
\caption{Overall averages across datasets and properties for the entire 15,000 molecule set on ChEMBL and MOSES. Values are reported as mean $\pm$ standard deviation.}
\label{tab: overall_averages_chembl_moses}
\resizebox{\textwidth}{!}{%
\begin{tabular}{lcccccccccccc}
\toprule
& \multicolumn{3}{c}{CHEMBL} 
& \multicolumn{3}{c}{MOSES}  \\
\cmidrule(lr){2-4}
\cmidrule(lr){5-7}
Method
& LogP & QED & SA
& LogP & QED & SA \\
\midrule
ChemSteer
& $\mathbf{2.46\pm2.63}$ & $\mathbf{0.73\pm0.15}$ & $\mathbf{3.01\pm0.82}$
& $\mathbf{2.30\pm0.74}$ & $0.47\pm0.13$ & $\mathbf{4.26\pm0.40}$ \\

ChemSpace
& $-10.23\pm13.23$ & $0.40\pm0.19$ & $4.85\pm1.03$
& $-9.42\pm10.48$ & $0.53\pm0.19$ & $4.36\pm0.96$ \\

Random
& $-14.78\pm16.01$ & $0.40\pm0.19$ & $5.19\pm1.17$
& $-9.55\pm10.13$ & $0.47\pm0.20$ & $5.07\pm0.92$ \\

Gradient Flow
& $-10.17\pm13.18$ & $0.41\pm0.19$ & $4.82\pm1.04$
& $-6.83\pm9.70$ & $\mathbf{0.54\pm0.19}$ & $4.29\pm0.96$ \\

Wave (spv)
& $-11.32\pm12.95$ & $0.34\pm0.01$ & $5.28\pm1.27$
& $-6.65\pm9.27$ & $0.53\pm0.19$ & $4.36\pm0.97$ \\

Wave (unsup)
& $-10.27\pm13.33$ & $0.40\pm0.19$ & $4.84\pm1.03$
& $-6.96\pm9.65$ & $\mathbf{0.54\pm0.19}$ & $4.40\pm0.98$ \\

HJ (spv)
& $-11.74\pm13.02$ & $0.34\pm0.01$ & $5.15\pm1.06$
& $-6.73\pm9.41$ & $0.53\pm0.19$ & $4.36\pm0.97$ \\

HJ (unsup)
& $-12.55\pm14.82$ & $0.28\pm0.18$ & $5.00\pm1.08$
& $-6.40\pm8.97$ & $0.53\pm0.20$ & $4.23\pm0.98$ \\

FP
& $-10.08\pm13.04$ & $0.41\pm0.19$ & $4.83\pm1.04$
& $-6.75\pm9.54$ & $0.53\pm0.20$ & $4.31\pm0.96$ \\
\bottomrule
\end{tabular}%
}
\end{table*}

\begin{table*}[t]
\centering
\caption{Overall averages across datasets and properties for the entire 15,000 molecule set on QM9 and ZINC250K. Values are reported as mean $\pm$ standard deviation.}
\label{tab: overall_averages_qm9_zinc}
\resizebox{\textwidth}{!}{%
\begin{tabular}{lcccccccccccc}
\toprule
& \multicolumn{3}{c}{QM9} 
& \multicolumn{3}{c}{ZINC250K} \\
\cmidrule(lr){2-4}
\cmidrule(lr){5-7}
Method
& LogP & QED & SA
& LogP & QED & SA \\
\midrule
ChemSteer
& $\mathbf{0.24\pm0.93}$ & $\mathbf{0.53\pm0.15}$ & $\mathbf{3.88\pm0.95}$
& $\mathbf{2.45\pm1.59}$ & $\mathbf{0.81\pm0.16}$ & $\mathbf{2.45\pm0.69}$ \\

ChemSpace
& $-2.71\pm1.96$ & $0.46\pm0.08$ & $4.15\pm0.96$
& $-9.29\pm11.25$ & $0.43\pm0.19$ & $5.12\pm0.98$ \\

Random
& $-3.39\pm1.94$ & $0.44\pm0.08$ & $4.43\pm0.99$
& $-5.78\pm7.40$ & $0.42\pm0.18$ & $5.10\pm0.81$ \\

Gradient Flow
& $-2.52\pm2.06$ & $0.46\pm0.08$ & $4.00\pm1.02$
& $-9.27\pm11.44$ & $0.43\pm0.19$ & $5.06\pm0.99$ \\

Wave (spv)
& $-2.71\pm1.94$ & $0.46\pm0.08$ & $4.15\pm0.96$
& $-9.35\pm11.28$ & $0.42\pm0.19$ & $5.13\pm0.98$ \\

Wave (unsup)
& $-2.68\pm1.96$ & $0.45\pm0.08$ & $4.18\pm0.95$
& $-10.17\pm11.70$ & $0.43\pm0.19$ & $5.17\pm1.00$ \\

HJ (spv)
& $-2.71\pm1.94$ & $0.46\pm0.08$ & $4.15\pm0.96$
& $-9.37\pm11.29$ & $0.42\pm0.19$ & $5.13\pm0.98$ \\

HJ (unsup)
& $-2.61\pm1.88$ & $0.45\pm0.09$ & $4.13\pm0.98$
& $-9.32\pm11.24$ & $0.42\pm0.19$ & $5.12\pm0.98$ \\

FP
& $-2.55\pm2.06$ & $0.46\pm0.09$ & $4.03\pm1.01$
& $-9.30\pm11.39$ & $0.43\pm0.19$ & $5.07\pm0.99$ \\
\bottomrule
\end{tabular}%
}
\end{table*}

\section{Alpha Ablation}
\label{Appx: alpha}

We run an ablation on a 500 molecule subset of ZINC250K. Table \ref{tab:alpha_sweep} reports the percentage of valid generated molecules under each $\alpha$. Table \ref{tab:alpha_all} reports top-100 average of each property (LogP/ QED/ SA) under steering with the varying $\alpha$ levels. $\alpha$ is scaled to be a relative multiple of the model’s activation magnitude, meaning that multiplying by $\alpha$ corresponds to multiplying the vector by $\alpha$ units in activation space.

The results reveal a clear sweet spot at moderate positive $\alpha$ ($\alpha \in \{2, 3, 5\}$). Large magnitudes degrade property quality, consistent with over-steering destabilizing the model's generative distribution. This indicates that excessive intervention pushes activations out of the region where the model generates chemically coherent molecules. This confirms that $\alpha$ must be tuned within a moderate range to balance property optimization against generative fidelity, and motivates the use of $\alpha$ values reported in Table \ref{tab:coefficients} in our main experiments. 

Another important aspect is that even at extreme values of $\alpha$, the validity of generated  molecules remains relatively high (Table \ref{tab:alpha_sweep}), suggesting that the CLM's underlying generative distribution  is robust to large activation perturbations and that steering primarily shifts the property  distribution of generated molecules rather than disrupting their chemical validity.

\begin{table}[t]
\centering
\caption{Effect of $\alpha$ on SA, QED, and LogP. Each entry reports (valid / unique / novel).}
\label{tab:alpha_sweep}
\small
\setlength{\tabcolsep}{5pt}
\begin{tabular}{c|ccc}
\toprule
$\alpha$ & SA & QED & LogP \\
\midrule
-100 & 0.76 / 0.80 / 0.60 & 0.80 / 0.79 / 0.60 & 0.78 / 0.79 / 0.60 \\
-50  & 0.79 / 0.80 / 0.57 & 0.79 / 0.77 / 0.59 & 0.81 / 0.83 / 0.60 \\
-10  & 0.91 / 0.87 / 0.68 & 0.86 / 0.87 / 0.68 & 0.87 / 0.87 / 0.67 \\
-5   & 0.89 / 0.88 / 0.70 & 0.88 / 0.88 / 0.69 & 0.88 / 0.88 / 0.70 \\
-1   & 0.90 / 0.88 / 0.69 & 0.90 / 0.87 / 0.67 & 0.87 / 0.88 / 0.68 \\
0    & 0.88 / 0.89 / 0.70 & 0.89 / 0.88 / 0.67 & 0.89 / 0.90 / 0.68 \\
1    & 0.88 / 0.87 / 0.69 & 0.91 / 0.88 / 0.69 & 0.89 / 0.88 / 0.68 \\
5    & 0.86 / 0.87 / 0.68 & 0.82 / 0.87 / 0.67 & 0.88 / 0.88 / 0.70 \\
10   & 0.88 / 0.87 / 0.68 & 0.91 / 0.88 / 0.69 & 0.87 / 0.87 / 0.68 \\
50   & 0.79 / 0.79 / 0.57 & 0.78 / 0.81 / 0.61 & 0.78 / 0.79 / 0.57 \\
100  & 0.76 / 0.80 / 0.61 & 0.79 / 0.79 / 0.59 & 0.82 / 0.80 / 0.60 \\
\bottomrule
\end{tabular}
\end{table}

\begin{table}[t]
\centering
\caption{Alpha sweep results across ZINC, ChEMBL, QM9, and MOSES, reporting the average of the top-100 generated molecules. For LogP and QED, we steer in the positive direction to increase property values. For SA, we steer in the negative direction to generate lower-SA values molecules.}
\label{tab:alpha_all}
\begin{tabular}{c|ccc|ccc|ccc|ccc}
\toprule
$\alpha$ & \multicolumn{3}{c|}{ZINC} & \multicolumn{3}{c|}{ChEMBL} & \multicolumn{3}{c|}{QM9} & \multicolumn{3}{c}{MOSES} \\
& LogP & QED & SA & LogP & QED & SA & LogP & QED & SA & LogP & QED & SA \\
\midrule
$0$   & 2.87  & 0.88 & 2.05 & 3.62  & 0.87 & 1.86 & 1.50  & 0.81 & 2.63 & 3.82  & 0.88 & 1.93 \\
$1$  & 4.40  & 0.69 & 2.34 & 5.11  & 0.86 & 1.76 & 2.11  & 0.86 & 1.76 & 4.49  & 0.91 & \textbf{1.50} \\
$2$  & \textbf{6.82}  & \textbf{0.94} & \textbf{1.54} & \textbf{5.24}  & \textbf{0.94} & \textbf{1.55} & 2.24  & 0.87 & \textbf{1.61} & 4.47  & 0.91 & 1.52 \\
$3$  & 1.80  & 0.42 & 1.72 & 4.30  & 0.92 & 4.84 & \textbf{2.70}  & \textbf{0.92} & 4.58 & 4.70  & \textbf{0.95} & 2.47 \\
$5$  & 3.78  & 0.35 & 1.87 & 1.36  & 0.55 & 4.69 & 1.36  & 0.70 & 3.93 & \textbf{6.68}  & 0.92 & 2.39 \\
$10$ & 0.31 & 0.35 & 5.74 & 0.31 & 0.36 & 4.56 & 0.48  & 0.58 & 3.93 & 0.28 & 0.35 & 5.87 \\
$20$ & 0.27 & 0.35 & 4.30 & 0.26 & 0.36 & 4.86 & 0.97 & 0.44 & 3.92 & 0.21 & 0.35 & 4.60 \\
\bottomrule
\end{tabular}
\end{table}

\section{General Incoherent Subspace Considerations}
\label{Appdx: considerations}

\begin{figure}[htbp]
    \centering
    \includegraphics[width=\linewidth]{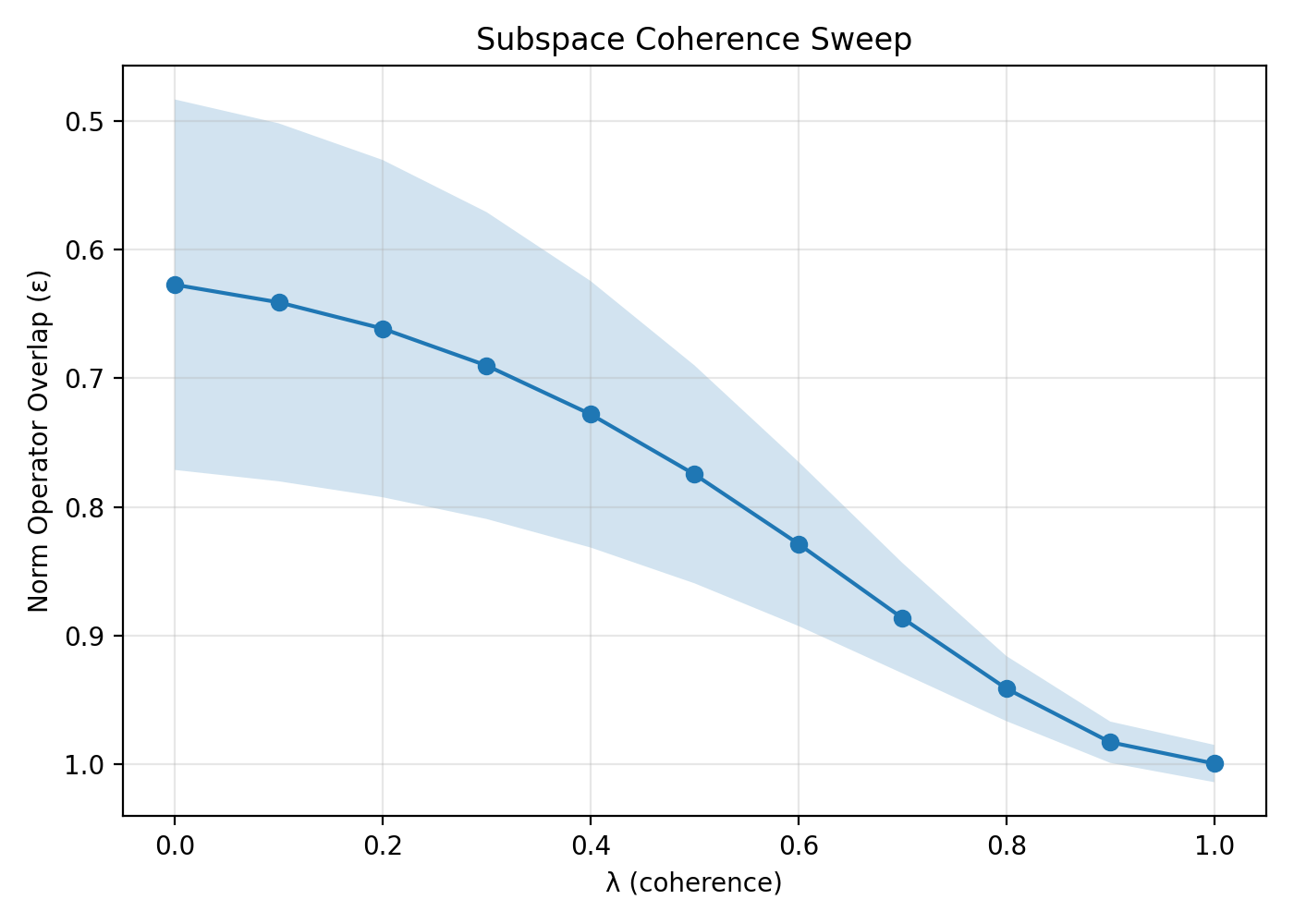}
    \caption{Overlap $\epsilon$ as a function of Coherence $\lambda$.}
    \label{fig:epsilon_sweep}
\end{figure}

When subspaces are completely incoherent, $\epsilon$, the measure of worst-case subspace overlap, is zero. Not all clustering methods guarantee this strict incoherence. In this case, $\epsilon$ increases according to the trend in Figure~\ref{fig:epsilon_sweep}, and the alignment between local and global steering directions is no longer guaranteed. For meaningful alignment, and for effective global steering, $\epsilon$ should be near-zero.

\section{Bounding the leakage into \texorpdfstring{$S_k$}{Sk}}
\label{Appdx: leakage}

\textbf{Bound the leakage into $\mathcal{S}_k$.}
Write the unnormalized sum as $G = v_k + \sum_{i\neq k} v_i$; apply $P_k$:
\begin{equation}\label{eq:PkG-decomp}
P_k G \;=\; P_k v_k + \sum_{i\neq k} P_k v_i \;=\; v_k + \eta_k, \text{ where } \eta_k := \sum_{i\neq k} P_k v_i \in \mathcal{S}_k.
\end{equation}

For $i\neq k$, since $v_i\in \mathcal{S}_i$, we have $P_i v_i=v_i$ and thus
$P_k v_i = P_k(P_i v_i) = (P_kP_i)v_i.$
Using \eqref{eq:op-overlap} and $\|v_i\|=1$,
$\|P_k v_i\| \le \|P_kP_i\|_{\mathrm{op}}\|v_i\| \le \epsilon.$
Therefore, 
\begin{equation}\label{eq:eta-bound}
\|\eta_k\| \le \sum_{i\neq k}\|P_k v_i\| \le (n-1)\epsilon.
\end{equation}

\textbf{Cosine similarity after projection.}
Because $\tilde{w}_k = (v_k+\eta_k)/\|v_k+\eta_k\|$ by \eqref{eq:PkG-decomp}, the cosine similarity satisfies
\[
\operatorname{sim}(\tilde{w}_k,v_k)
= \tilde{w}_k^\top v_k
= \frac{(v_k+\eta_k)^\top v_k}{\|v_k+\eta_k\|\,\|v_k\|}
= \frac{1 + a_k}{\sqrt{1 + 2a_k + b_k}},
\]
where $a_k := \eta_k^\top v_k$ and $b_k := \|\eta_k\|^2$. 
Using $|a_k|\le \|\eta_k\|$ and $b_k=\|\eta_k\|^2$, for $\|\eta_k\|\le \tfrac12$ (in particular if $(n-1)\epsilon\le \tfrac12$), a Taylor expansion of $(1+x)^{-1/2}$ around $x=0$ yields
\begin{align*}
\operatorname{sim}(\tilde{w}_k,v_k)
&= (1+a_k)\,(1+2a_k+b_k)^{-1/2} \\
&= 1 - \tfrac12(b_k-a_k^2) + \mathcal{O}(\|\eta_k\|^3) \\
&\ge 1 - \tfrac12\|\eta_k\|^2 + \mathcal{O}(\|\eta_k\|^3).
\end{align*}
Combining with \eqref{eq:eta-bound} gives the quantitative estimate
\begin{equation}\label{eq:final-bound}
\operatorname{sim}(\tilde{w}_k,v_k)
\;\ge\;
1 - \mathcal{O}\big((n-1)^2\epsilon^2\big), \text{ whenever } (n-1)\epsilon \ll 1.
\end{equation}

Although the global direction $\hat{G}$ may have only $\Theta(1/\sqrt{n})$ cosine similarity with each individual $v_k$ in general, projecting $\hat{G}$ into $\mathcal{S}_k$ and renormalizing filters out components from other subspaces. Under the operator-norm overlap condition \eqref{eq:op-overlap}, the resulting vector $\tilde{w}_k$ is nearly perfectly aligned with $v_k$, with misalignment on the order of $(n\epsilon)^2$ as in \eqref{eq:final-bound}.

\section{Contrastive Activation Difference}
\label{Appx: CAA}

For each subspace $S_k$ and target property (QED, SA, LogP), we compute a local steering vector $v_k$ via contrastive activation difference from \citep{subramani-etal-2022-extracting}:
\begin{equation}
    v_k := \frac{\mu_k^{+} - \mu_k^{-}}{\|\mu_k^{+} - \mu_k^{-}\|},
\end{equation}
where $\mu_k^{+}$ and $\mu_k^{-}$ are mean representations of the top and bottom quartile molecules within $S_k$.

\section{Steering Angles and Model Alignment}
\label{Appdx: steering angles and model alignment}

We first provide the full table (Table \ref{tab: alignment}) of cosine similarity values for ChemSteer sparse and dense steering vectors (computed over non-zero sparse features). The high similarity demonstrates the desired alignment.

\begin{table}[t]
\centering
\caption{Average cosine similarity between sparse and dense steering vectors (computed over non-zero sparse features). Higher is better.}
\label{tab: alignment}
\small
\begin{tabular}{l ccc}
\toprule
Dataset & LogP & QED & SA  \\
\midrule
ChEMBL & 0.939 & 0.944 & 0.944 \\
MOSES  & 0.951 & 0.949 & 0.957 \\
QM9    & 0.931 & 0.935 & 0.930 \\
ZINC   & 0.939 & 0.936 & 0.936 \\
\bottomrule
\end{tabular}
\end{table}

\begin{table}[t]
\centering
\caption{Pairwise angles (in degrees) between steering vectors for logP, QED, and SA across models and datasets.}
\label{tab:steering_angles}
\small
\setlength{\tabcolsep}{4pt}
\begin{tabular}{llccc}
\toprule
Model & Dataset & logP--QED & logP--SA & QED--SA \\
\midrule
SmileyLlama & ChEMBL & 67.99 & 84.42 & 83.76 \\
SmileyLlama & ZINC   & 85.61 & 87.10 & 88.20 \\
SmileyLlama & MOSES  & 86.80 & 85.17 & 87.17 \\
SmileyLlama & QM9    & 81.85 & 83.38 & 65.46 \\
\midrule
GPT2 & ChEMBL & 77.33 & 88.38 & 83.40 \\
GPT2 & ZINC   & 81.29 & 81.42 & 89.59 \\
GPT2 & MOSES  & 89.36 & 87.06 & 85.18 \\
GPT2 & QM9    & 79.57 & 86.81 & 75.51 \\
\bottomrule
\end{tabular}
\end{table}

Table \ref{tab:steering_angles} shows that the pairwise angles between logP, QED, and SA steering vectors are consistently large ($\approx 64^{\circ} - 90^{\circ}$) across datasets and both models, indicating that these properties are encoded along nearly orthogonal directions. This implies that the corresponding controls are largely disentangled, enabling stable and independent linear steering without destructive interference. The close agreement between SmileyLlama and GPT2 further suggests that these directions reflect intrinsic structure of the molecular representation space rather than model-specific artifacts.

These results align with the incoherent subspace view that each property corresponds to a distinct, approximately orthogonal subspace, allowing multiple features to coexist in superposition within a shared representation. The large angles empirically validate that the model organizes information into near-incoherent components, while steering acts as a projection along one subspace with minimal leakage into others. This provides a geometric justification for linear controllability. Since the subspaces are incoherent, their superposed contributions can be selectively amplified or suppressed with simple linear operations.

\section{Full Results on Validity, Uniqueness, and Novelty}
\label{Appx: full metrics table}

Table \ref{tab:val_metrics_full} shows the entire results Table for the abbreviated version, Table \ref{tab:val_metrics}, as discussed in Section \ref{para:val metrics}. 

\begin{table*}[t]
\caption{Molecular generation quality across datasets. All values are percentages. ChemSteer has optimal performance.}
\label{tab:val_metrics_full}
\centering
\resizebox{\textwidth}{!}{
\setlength{\tabcolsep}{4pt}
\renewcommand{\arraystretch}{1.1}
\begin{tabular}{llccccccccc}
\toprule
Dataset & Metric & ChemSteer & ChemSpace & fp & hj\_sup & hj\_unsup & limo & random & wave\_sup & wave\_unsup \\
\midrule

\multirow{4}{*}{ChEMBL}
& Validity   & 100.0 & 100.0 & 100.0 & 100.0 & 100.0 & 100.0 & 100.0 & 100.0 & 100.0 \\
& Uniqueness & 97.8  & 56.6  & 97.7  & 94.6  & 97.7  & 97.8  & 95.3  & 94.7  & 97.9 \\
& Novelty    & 100.0 & 94.2  & 100.0 & 100.0 & 100.0 & 100.0 & 100.0 & 100.0 & 100.0 \\
\midrule

\multirow{4}{*}{MOSES}
& Validity   & 93.2  & 82.4  & 100.0 & 100.0 & 100.0 & 100.0 & 100.0 & 100.0 & 100.0 \\
& Uniqueness & 93.9  & 34.8  & 98.5  & 98.1  & 98.5  & 98.5  & 98.6  & 98.0  & 98.2 \\
& Novelty    & 100.0 & 79.7  & 100.0 & 100.0 & 100.0 & 100.0 & 100.0 & 100.0 & 100.0 \\
\midrule

\multirow{4}{*}{QM9}
& Validity   & 96.4  & 91.6  & 100.0 & 100.0 & 100.0 & 100.0 & 100.0 & 100.0 & 100.0 \\
& Uniqueness & 96.3  & 24.2  & 93.9  & 95.0  & 93.4  & 93.4  & 85.6  & 95.0  & 94.7 \\
& Novelty    & 100.0 & 88.7  & 100.0 & 100.0 & 100.0 & 100.0 & 100.0 & 100.0 & 100.0 \\
\midrule

\multirow{4}{*}{ZINC250K}
& Validity   & 87.1  & 71.3  & 100.0 & 100.0 & 100.0 & 100.0 & 100.0 & 100.0 & 100.0 \\
& Uniqueness & 99.5  & 15.8  & 98.8  & 98.7  & 98.7  & 98.8  & 97.9  & 98.7  & 98.8 \\
& Novelty    & 100.0 & 71.3  & 100.0 & 100.0 & 100.0 & 100.0 & 100.0 & 100.0 & 100.0 \\
\bottomrule
\end{tabular}}
\end{table*}

\section{Gemini 3 Case Study}
\label{Appx: gemini}

We compared ChemSteer to non-steering optimization using Gemini-3-flash-preview (Table \ref{tab:gemini_vs_chemsteer}) with the prompt detailed as follows:

f“Objective: {[PROP]}.$\backslash$n”
f"Input SMILES: {[SMILES]}$\backslash$n$\backslash$n" "CRITICAL INSTRUCTIONS:$\backslash$n" "1. You MUST modify the chemical structure to improve the objective.$\backslash$n" "2. Do NOT return the same SMILES string as the input.$\backslash$n" "3. Add or remove functional groups and/or change atoms to achieve the goal.$\backslash$n" "4. Ensure the output is a single, valid, different SMILES string.$\backslash$n" "5. Return ONLY the new SMILES. No commentary."

[PROP] is one of {maximize LogP, maximized QED, minimize Synthetic Accessibility (SA)}. [SMILES] is the SMILES string from the original dataset, exactly the same as in all other experiments.

Gemini has extremely low validity (as low as 0.93$\%$), whereas ChemSteer consistently maintains high validity (86–100$\%$) while achieving superior property optimization. Entries marked with $^*$ denote degenerate cases where molecules collapse to trivial fragments rather than meaningful optimizations. This behavior appears in Gemini for SA and LogP, whereas ChemSteer preserves core scaffolds and applies targeted edits. We highlight case studies below as well.

\begin{table*}[t]
\caption{ChemSteer outperforms Gemini in terms of validity and property optimization. Values are averages over the entire 15,000 molecule set.}
\label{tab:gemini_vs_chemsteer}
\centering
\resizebox{\textwidth}{!}{
\setlength{\tabcolsep}{5pt}
\renewcommand{\arraystretch}{1.1}
\begin{tabular}{llcccc}
\toprule
Dataset & Property & \% Valid (Gemini) & Avg Value (Gemini) & \% Valid (ChemSteer) & Avg Value (ChemSteer) \\
\midrule

ChEMBL & LogP & 17.61 & 1.95 & \textbf{100.00} & \textbf{2.46} \\
ChEMBL & QED  & 5.66  & 0.39 & \textbf{100.00} & \textbf{0.73} \\
ChEMBL & SA   & 1.34  & 3.03 & \textbf{100.00} & \textbf{3.01} \\

\midrule

MOSES & LogP & 17.47 & \textbf{2.31} & \textbf{93.55} & 0.30 \\
MOSES & QED  & 14.74 & 0.41 & \textbf{93.15} & \textbf{0.47} \\
MOSES & SA   & 20.25 & \textbf{2.72} & \textbf{92.90} & 4.26 \\

\midrule

QM9 & LogP & 19.59 & 2.94 & \textbf{96.15} & \textbf{3.37} \\
QM9 & QED  & 16.05 & 0.39 & \textbf{97.10} & \textbf{0.53} \\
QM9 & SA   & 43.58 & \textbf{2.27} & \textbf{95.95} & 3.12 \\

\midrule

ZINC250K & LogP & 0.93 & 1.85 & \textbf{87.84} & \textbf{2.45} \\
ZINC250K & QED  & 4.11 & 0.40 & \textbf{87.04} & \textbf{0.81} \\
ZINC250K & SA   & 1.19 & 2.99 & \textbf{86.52} & \textbf{2.45} \\

\bottomrule
\end{tabular}}
\end{table*}

\subsection{An Example Case}
For SA optimization, Gemini collapses COc1ccccc1Oc1ccc(S(=O)(=O)N2CCN(C)CC2)cc1C(F)(F)F (SA = 2.67) to a minimal fragment (COc1ccccc1, SA = 1.00), while ChemSteer preserves structure (COc1ccccc1Oc1ccc(S(=O)(=O)N2CCN(C)CC2)cc1, SA = 1.83) and improves SA. For LogP, Gemini produces an implausible long-chain molecule, (CCCCCCCCN(CCCCCCCC)C) (LogP = 5.64), from the original CN(C)C(=O)CCN1CCOCC1 (LogP = -0.20) whereas ChemSteer yields a structured aromatic extension (CN(C)C(=O)CCN1CCOCC1c1ccccc1C(F)(F)F, LogP = 2.56). These results demonstrate that the success of ChemSteer in generating stable, valid, and meaningfully optimized molecules is significantly better than prompting-based methods with Gemini 3.

ChemSteer produces valid and meaningful optimized molecules because it operates within a latent space shaped by the LRH, where property-relevant directions are approximately linear and aligned with the manifold of chemically valid structures. Unlike prompt-based generation, which can exploit degenerate solutions that collapse molecular complexity, ChemSteer performs controlled updates along learned directions that preserve structural validity while optimizing objectives. This behavior is consistent with the view that molecular representations encode approximate symmetries (such as functional group permutations, scaffold transformations, and stereochemical variations), so that steering corresponds to movement along directions compatible with these underlying invariances.

\subsection{Full Representative Case Study}
This appendix provides detailed case studies used to qualitatively compare Gemini and ChemSteer on molecular optimization tasks. We include both (i) a mapping from molecule identifiers to their original SMILES representations (Table~\ref{tab:smiles_index}) and (ii) full per-example optimization trajectories under SA and LogP objectives (Table~\ref{tab:case_studies_gemini_chemsteer}).

Table~\ref{tab:smiles_index} defines the correspondence between molecule IDs (SA$_i$, LogP$_i$) and their original structures used in the main case studies. Table~\ref{tab:case_studies_gemini_chemsteer} then reports, for each molecule, the original property value, the edited molecules produced by Gemini and ChemSteer, and their corresponding property values after optimization.

These examples illustrate the superior performance of ChemSteer in terms of making meaningful molecular edits. Even though the metrics may look better on surface level of Gemini, the generated molecules are not meaningful.

\begin{table}[t]
\centering
\small
\caption{Mapping from molecule indices to original SMILES.}
\label{tab:smiles_index}
\begin{tabular}{c l}
\toprule
ID & Original SMILES \\
\midrule
SA$_1$ & COc1ccccc1Oc1ccc(S(=O)(=O)N2CCN(C)CC2)cc1C(F)(F)F \\
SA$_2$ & O=C(/C=C/c1cccnc1)NCCCCC1CCN(C(=O)C2CCC(=O)O2)CC1=O \\
SA$_3$ & COc1cc(F)cc(NC2CCN(c3ccc(-c4cn[nH]c4)c(C(F)(F)F)c3)C2=O)c1OC(F)F \\
LogP$_4$ & CN(C)C(=O)CCN1CCOCC1 \\
LogP$_5$ & CC(=O)N1CCN(C(=S)NC(=O)c2ccc(F)cc2)CC1 \\
LogP$_6$ & CNC(=O)CCS(=O)(=O)Cc1nnnn1-c1ccccc1 \\
\bottomrule
\end{tabular}
\end{table}

\begin{table*}[t]
\centering

\caption{Representative case studies comparing Gemini and ChemSteer edits under SA and LogP optimization.}
\label{tab:case_studies_gemini_chemsteer}

\setlength{\tabcolsep}{4pt}
\renewcommand{\arraystretch}{1.15}
\begin{tabularx}{\textwidth}{c X X}
\toprule
Orig. (ID / Val.) & Gemini (SMILES / Val.) & ChemSteer (SMILES / Val.) \\
\midrule

SA$_1$/ 2.67 &
COc1ccccc1 / 1.00 &
\seqsplit{COc1ccccc1Oc1ccc(S(=O)(=O)N2CCN(C)CC2)cc1} / 1.83 \\

SA$_2$/ 3.57 &
O=C / 3.04 &
\seqsplit{O=C(/C=C/c1cccnc1)NCCCCC1CCN(C(=O)C2CCC(=O)O2)CC1} / 3.05 \\

SA$_3$/ 3.47 &
COc1ccccc1 / 3.01 &
\seqsplit{COc1cc(F)cc(NC2CCN(c3ccc(-c4cn[nH]c4)c(C(F)(F)F)c3)C2=O)c1} / 3.21 \\

\midrule

LogP$_4$/ -0.20 &
CCCCCCCCN(CCCCCCCC)C / 5.64 &
\seqsplit{CN(C)C(=O)CCN1CCOCC1c1ccccc1C(F)(F)F} / 2.56 \\

LogP$_5$/ 1.00 &
CCCCCCCCCCCC / 4.93 &
\seqsplit{CC(=O)N1CCN(C(=S)NC(=O)c2ccc(F)cc2)CC1c1ccccc1Cl} / 3.40 \\

LogP$_6$/ -0.29 &
CCCCCCCCCCCC(=O) / 4.11 &
\seqsplit{CNC(=O)CCS(=O)(=O)Cc1nnnn1-c1ccccc1C(F)(F)F} / 0.73 \\

\bottomrule
\end{tabularx}
\end{table*}

\section{Multi-Objective Steering}
\label{Appx: multi-objective}

Some property pairs, like QED and SA, have directly competing goals, making simultaneous optimization with a single vector infeasible. As such, explicit multi-objective composition of steering vectors, including handling conflicts via constrained optimization in incoherent subspaces, is left to future work.

We observe that spectral co-clustering empirically discovers incoherent subspaces from the data rather than assuming independence. While properties like LogP and QED are globally correlated, their local directions within each subspace can be approximately independent. 

One avenue we have taken to surmount this challenge is sequential steering of properties. For example, we steer original molecules for SA decrease, then we take this generated set of molecules and steer for QED in a new round of generation. In this approach, we are not combining directions (a naive linear combination of steering vectors with high degree of separation would most likely point in a chemically meaningless direction with respect to the two competing properties), but rather we navigate towards one space, and then once we have generated these molecules with e.g. lower SA, we navigate this space to find molecules with higher QED (keeping low SA). 

We do this sequential steering on the ZINC dataset and report the results in Table \ref{tab:multi-objective}, demonstrating success of ChemSteer in the multi-objective optimization setting.

\begin{table}[th!]
\centering
\small
\caption{ChemSteer multi-objective results across different property optimization orderings.}
\label{tab:multi-objective}

\setlength{\tabcolsep}{5pt}
\renewcommand{\arraystretch}{1.1}

\begin{tabular}{lccc}
\toprule
\textbf{Optimization Path} & \textbf{logP $\uparrow$} & \textbf{QED $\uparrow$} & \textbf{SA $\downarrow$} \\
\midrule

QED $\rightarrow$ SA $\rightarrow$ logP & $2.11 \pm 1.26$ & $0.89 \pm 0.14$ & $1.79 \pm 0.50$ \\
QED $\rightarrow$ logP $\rightarrow$ SA & $1.95 \pm 1.15$ & $0.89 \pm 0.14$ & $1.77 \pm 0.51$ \\
SA $\rightarrow$ QED $\rightarrow$ logP & $2.10 \pm 1.25$ & $0.95 \pm 0.17$ & $1.51 \pm 0.49$ \\
SA $\rightarrow$ logP $\rightarrow$ QED & $1.94 \pm 1.15$ & $0.92 \pm 0.18$ & $1.52 \pm 0.49$ \\
logP $\rightarrow$ QED $\rightarrow$ SA & $1.75 \pm 0.99$ & $0.95 \pm 0.17$ & $1.78 \pm 0.52$ \\
logP $\rightarrow$ SA $\rightarrow$ QED & $1.74 \pm 0.98$ & $0.92 \pm 0.18$ & $1.79 \pm 0.50$ \\
\midrule
\textbf{Average (ChemSteer)} & \textbf{$1.93 \pm 1.13$} & \textbf{$0.92 \pm 0.16$} & \textbf{$1.69 \pm 0.50$} \\
\bottomrule
\end{tabular}
\end{table}

The three property directions are also close to mutually orthogonal. Pairwise angles between the LogP, QED and SA steering vectors range from $64^\circ$ to $90^\circ$ across datasets and both backbones (Table~\ref{tab:steering_angles}), with most above $80^\circ$, so the
corresponding controls interfere little with one another. This is consistent across SmileyLlama and GPT-2, suggesting it reflects structure in the representation rather than a model-specific artifact.

\section{ChemSteer Captures Locally-Structured Geometry}
\label{Appdx: dataset global versus composite sparse}

To assess whether the local subspace structure exploited by ChemSteer contributes meaningful directional information beyond what a single global steering vector encodes, we compute the cosine similarity between the composite sparse vector (obtained via our ChemSteer method) and the single global steering vector for each property and dataset. For the single global vector, we use the dataset-wide low and high property value sets for the contrastive activation addition (CAA) steering vector calculation. This compares to ChemSteer where we capture local distribution variation by composing local steering vectors that respect subspace-specific low and high CAA set partitions.

Table \ref{tab: sparse versus global cosine sim} reports cosine similarities across all datasets and properties. Similarities suggests moderate alignment, ranging from $0.44--0.68$ (depending on dataset and property considerations), while remaining consistently below perfect alignment (1.0) across all conditions. The gap in alignment demonstrates that ChemSteer's composite sparse vector does not merely recover a global steering direction, rather, the local subspaces each organize to reflect molecular symmetries (dataset- and property-specific structures) within the data which introduce non-trivial geometric deviations in the representation space.  

Several important patterns emerge across alignment for datasets and properties. First, QED has the most divergence from the single global baseline (0.45--0.56 cosine similarity). This is consistent with QED being a composite, non-linear measure, making its steering direction more sensitive to the distributional geometry of the local subspaces as compares to `simpler' chemical properties. Second, SA has the widest variance of alignment across datasets (0.44 on MOSES, 0.68 on QM9). This suggests that the degree to which local structure matters in steering is modulated by the heterogeneity of the chemical space spanned by the dataset. QM9 has a constrained chemical space and therefore admits a more globally coherent steering direction, whereas MOSES has a diverse set of drug-like compounds which spans more of chemical space and benefits from local vector computation in the subspaces, each reflecting and steering different symmetries within the data. The increased diversity in datasets requires a more expressive vector to capture how properties vary across different symmetries in molecular structures. These results provide geometric evidence that local subspace structure is not an artifact of the sparse decomposition procedure, but that it encodes properties of the data manifold that a single global vector cannot capture. This confirms the effectiveness of our design of ChemSteer as it aggregates locally-grounded directions that respect the distributional symmetries of each subspace, yielding a richer characterization of the property-relevant geometry in the chemical representation space.     

\begin{table}[t]
\centering
\caption{Composite Sparse versus Single Global Steering Alignment (Cosine Similarity).}
\label{tab: sparse versus global cosine sim}
\small
\setlength{\tabcolsep}{6pt}
\begin{tabular}{l|ccc}
\toprule
Dataset & LogP & QED & SA \\
\midrule

ZINC   & 0.6214 & 0.5083 & 0.6606 \\
ChEMBL & 0.5670 & 0.5607 & 0.5098 \\
MOSES  & 0.5588 & 0.4542 & 0.4433 \\
QM9    & 0.6008 & 0.4671 & 0.6843 \\

\bottomrule
\end{tabular}
\end{table}

\section{Independent Analysis of Local Tangent-Space Variation}
\label{Appdx:tangent_variation}

A variation in local property-steering directions can arise from two distinct sources: changes in the geometry of the representation manifold and changes in the property gradient itself. Let $\mathcal{M}$ denote the manifold of molecular representations, and let $T_h\mathcal{M}$ denote its tangent space at representation $h$. Under the induced Euclidean metric, the local gradient of a property $y$ on $\mathcal{M}$ can be expressed as
\begin{equation}
    v_{\mathcal{M}}(h)
    =
    P_{T_h\mathcal{M}}\nabla \tilde{y}(h),
    \label{eq:manifold_gradient}
\end{equation}
where $\tilde{y}$ is an ambient extension of $y$ and $P_{T_h\mathcal{M}}$ is the orthogonal projection onto the local tangent space. Variation in $v_{\mathcal{M}}(h)$ may therefore reflect either (i) changes in $T_h\mathcal{M}$ as the representation manifold changes orientation, or (ii) changes in $\nabla\tilde{y}(h)$ within a fixed tangent space, arising from nonlinearity in the property landscape. The first source is intrinsic to the representation geometry and can be investigated independently of the property being optimized. We therefore conduct an additional analysis that directly measures local tangent-space variation across ChEMBL, MOSES, QM9, and ZINC.

\paragraph{Local tangent-space estimation.}
For each molecular cluster, we estimate a local tangent basis using principal component analysis (PCA) with $q=10$ components. This dimensionality matches the mean within-cluster rank reported in Appendix~H. Let $U_i\in\mathbb{R}^{d\times q}$ denote the resulting orthonormal basis for cluster $i$. We quantify the angular separation between two cluster tangent spaces using their mean principal angle,
\begin{equation}
    \theta_{ij}
    =
    \frac{1}{q}\sum_{\ell=1}^{q}
    \theta_{\ell}(U_i,U_j),
    \label{eq:mean_principal_angle}
\end{equation}
where $\theta_{\ell}(U_i,U_j)$ are the principal angles between the subspaces spanned by $U_i$ and $U_j$. Smaller values indicate greater alignment, while larger values indicate greater geometric separation.

\paragraph{Reference comparisons.}
We use two reference quantities to contextualize the observed between-cluster angles. First, we estimate a split-half reference by randomly dividing the molecules in each cluster into two subsets and independently estimating a $q$-dimensional PCA subspace for each subset. Because both subsets are drawn from the same cluster, the resulting angular discrepancy provides an empirical estimate of the variation attributable to finite-sample tangent estimation. We refer to this quantity as the \emph{split-half noise floor}. Second, we compute the mean principal angle between randomly sampled $q$-dimensional subspaces in the $d=4096$ dimensional ambient representation space. This provides a high-dimensional reference for comparison with unrelated subspaces. Across random draws, these subspaces have a mean principal angle of $87.62^\circ\pm0.18^\circ$, consistent with the near-orthogonality of random low-dimensional subspaces in a high-dimensional space.

\paragraph{Dependence on cluster separation.}
To test whether local geometric variation is associated with the spatial separation of molecular clusters, we compare the matrix of pairwise tangent-space angles $\{\theta_{ij}\}$ with the matrix of pairwise distances between cluster centroids. We use the same Mantel permutation procedure as in Table~2, with 10,000 permutations, to evaluate the association while accounting for the shared cluster indices in the two distance matrices.

\paragraph{Results.}
Table~\ref{tab:tangent_variation} summarizes the results. In every dataset, the mean between-cluster tangent-space angle exceeds the corresponding split-half reference. The excess ranges from $4.72^\circ$ for ChEMBL to $16.89^\circ$ for QM9. At the same time, the observed between-cluster angles remain below the random-subspace reference, indicating that molecular clusters retain substantial shared low-dimensional geometric structure rather than occupying unrelated orientations in the ambient representation space.

The normalized position between the split-half and random-subspace references is also reported. It is calculated as
\begin{equation}
    \rho
    =
    \frac{\theta_{\mathrm{between}}-\theta_{\mathrm{split}}}
    {\theta_{\mathrm{random}}-\theta_{\mathrm{split}}}
    \times 100\%,
    \label{eq:tangent_normalized_excess}
\end{equation}
where $\theta_{\mathrm{between}}$ is the mean between-cluster angle, $\theta_{\mathrm{split}}$ is the split-half reference, and $\theta_{\mathrm{random}}$ is the random-subspace reference. This quantity expresses the observed excess relative to the interval between the empirical split-half and random-subspace references; it should not be interpreted as a direct estimate of the fraction of intrinsic manifold curvature.

\begin{table}[t]
\centering
\small
\caption{Local tangent-space variation across molecular datasets. The split-half reference estimates finite-sample tangent estimation variability within clusters. The between-cluster angle is the mean principal angle between cluster tangent spaces. Excess is the difference between these two quantities. The normalized excess is measured relative to the interval between the split-half and random-subspace references. Mantel $r$ and $p$ quantify the association between pairwise cluster-centroid distances and tangent-space angles using 10,000 permutations. The random-subspace reference is $87.62^\circ\pm0.18^\circ$ for all datasets.}
\label{tab:tangent_variation}
\begin{tabular}{lccccc}
\toprule
Dataset
& Split-half
& Between
& Excess
& Normalized
& Mantel \\
& ($^\circ$)
& ($^\circ$)
& ($^\circ$)
& excess
& $r$ ($p$) \\
\midrule
ChEMBL
& $71.84\pm4.20$
& $76.56$
& $+4.72$
& $30\%$
& $+0.123$ ($0.0014$) \\
MOSES
& $64.01\pm5.87$
& $73.35$
& $+9.33$
& $40\%$
& $+0.219$ ($0.0001$) \\
QM9
& $59.47\pm5.50$
& $76.36$
& $+16.89$
& $60\%$
& $+0.501$ ($0.0001$) \\
ZINC
& $68.11\pm4.51$
& $76.75$
& $+8.64$
& $44\%$
& $+0.377$ ($0.0001$) \\
\bottomrule
\end{tabular}
\end{table}

The Mantel analysis further shows a positive association between cluster-centroid distance and tangent-space separation in all four datasets. This association is strongest for QM9 ($r=0.501$) and ZINC ($r=0.377$), and is weaker but remains statistically significant for MOSES ($r=0.219$) and ChEMBL ($r=0.123$). Thus, clusters that are farther apart in representation space tend, on average, to have more differently oriented local tangent spaces.

Together, these observations provide evidence of systematic variation in local representation geometry across molecular clusters, independently of the optimized property. In particular, the between-cluster angular separation consistently exceeds the within-cluster split-half reference, while its positive association with centroid distance suggests that this variation is structured rather than arbitrary. These results are consistent with a representation space whose local geometry changes across molecular regions. They do not, by themselves, establish a particular global manifold model or isolate geometric variation as the sole source of changes in property-steering directions.

\paragraph{Consistency with property-direction mismatch.}
As an additional internal consistency check, we compare the independently estimated tangent-space variation with the mismatch of property-steering directions across clusters. Specifically, we measure the component of a cluster's property-steering direction that lies outside another cluster's estimated tangent space, and calibrate this mismatch against the corresponding within-cluster split-half reference. The resulting excess closely matches the independently measured tangent-space excess across the four datasets: $4.7^\circ$ versus $4.7^\circ$ for ChEMBL, $8.8^\circ$ versus $9.3^\circ$ for MOSES, $16.6^\circ$ versus $16.9^\circ$ for QM9, and $8.3^\circ$ versus $8.6^\circ$ for ZINC. The two sets of four dataset-level values have a Pearson correlation of $r=0.9996$. Given that this comparison comprises only four aggregate measurements, we treat the correlation as descriptive rather than as an independent inferential result. The close numerical agreement nevertheless provides an internal consistency check: the observed cross-cluster mismatch of property-steering directions is quantitatively compatible with the independently measured variation in local tangent geometry.

\paragraph{Implications for ChemSteer.}
These results support representation geometry as one contributor to the variation of local property-steering directions. However, the motivation for ChemSteer does not depend on curvature being the sole, or even dominant, source of this variation. Even on a fixed tangent space, a nonlinear property landscape can produce location-dependent gradients; conversely, changes in tangent-space orientation can alter the projected gradient even when the ambient property gradient is unchanged. Either effect can make a single global steering direction suboptimal across a heterogeneous representation space. ChemSteer addresses this limitation empirically by estimating and applying cluster-local steering directions, rather than relying on one direction shared across all molecular representations.

\section{Source-to-Generated Molecular Structural Similarity}
\label{Appdx:source_generated_similarity}

To further characterize the structural properties of generated molecules, we evaluate their molecular similarity to the corresponding source molecules under steered, non-steered, and global-steering generation. Although Table~5 reports validity, uniqueness, and novelty, and Table~7 evaluates chemical coherence within the spectral co-clustering, these metrics do not directly quantify how structurally similar generated molecules are to molecules in their source datasets. We therefore compute Tanimoto similarity between the molecular fingerprints of each source molecule and its corresponding generated molecule.

For a source molecule $x_i$ and its generated counterpart $\hat{x}_i$, we calculate
\begin{equation}
    T(x_i,\hat{x}_i)
    =
    \frac{
        |\mathcal{F}(x_i)\cap\mathcal{F}(\hat{x}_i)|
    }{
        |\mathcal{F}(x_i)\cup\mathcal{F}(\hat{x}_i)|
    },
    \label{eq:source_generated_tanimoto}
\end{equation}
where $\mathcal{F}(\cdot)$ denotes the molecular fingerprint representation. We report the mean similarity across source-generated pairs for each dataset, generation condition, and optimization objective. As a reference, we also report the mean and standard deviation of Tanimoto similarity within each source dataset, providing context for the structural similarity characteristic of the underlying molecular collections.

\begin{table}[t]
\centering
\small
\caption{Reference Tanimoto similarity within each source dataset. Values are mean $\pm$ standard deviation of within-dataset molecular similarities.}
\label{tab:source_dataset_tanimoto}
\begin{tabular}{lc}
\toprule
Dataset & Within-dataset Tanimoto \\
\midrule
ChEMBL & $0.1114 \pm 0.0389$ \\
MOSES  & $0.1363 \pm 0.0544$ \\
QM9    & $0.0746 \pm 0.0577$ \\
ZINC   & $0.1200 \pm 0.0432$ \\
\bottomrule
\end{tabular}
\end{table}

Table~\ref{tab:source_generated_tanimoto} reports the source-to-generated similarities for all four datasets and three optimization objectives. ChemSteer achieves higher mean Tanimoto similarity than both non-steered generation and global steering in every dataset-objective comparison. This consistent improvement indicates that cluster-local steering produces molecules that retain greater structural resemblance to their corresponding source molecules than either comparison condition.

\begin{table}[t]
\centering
\small
\caption{Mean source-to-generated molecular Tanimoto similarity under steered, non-steered, and global-steering generation. Higher values indicate greater structural similarity to the corresponding source molecules.}
\label{tab:source_generated_tanimoto}
\begin{tabular}{llccc}
\toprule
Dataset & Condition & LogP & QED & SA \\
\midrule
\multirow{3}{*}{ChEMBL}
& Steered         & $0.8423$ & $0.8464$ & $0.8258$ \\
& Non-steered     & $0.7095$ & $0.6065$ & $0.7466$ \\
& Global steering & $0.7146$ & $0.7242$ & $0.6993$ \\
\midrule
\multirow{3}{*}{MOSES}
& Steered         & $0.1341$ & $0.1373$ & $0.1250$ \\
& Non-steered     & $0.1139$ & $0.1111$ & $0.1067$ \\
& Global steering & $0.1171$ & $0.1098$ & $0.1081$ \\
\midrule
\multirow{3}{*}{QM9}
& Steered         & $0.0481$ & $0.0464$ & $0.0469$ \\
& Non-steered     & $0.0370$ & $0.0367$ & $0.0417$ \\
& Global steering & $0.0444$ & $0.0333$ & $0.0357$ \\
\midrule
\multirow{3}{*}{ZINC}
& Steered         & $0.1439$ & $0.1482$ & $0.1444$ \\
& Non-steered     & $0.1234$ & $0.1169$ & $0.1177$ \\
& Global steering & $0.1229$ & $0.1190$ & $0.1160$ \\
\bottomrule
\end{tabular}
\end{table}

The within-dataset reference in Table~\ref{tab:source_dataset_tanimoto} provides additional context for interpreting these values. In particular, it characterizes the typical similarity between molecules drawn from the same source collection, whereas Table~\ref{tab:source_generated_tanimoto} measures similarity between corresponding source and generated molecules. These quantities capture different comparisons and should not be interpreted as interchangeable measures. The source-to-generated results show that ChemSteer consistently improves structural resemblance relative to both generation baselines, although the absolute similarity levels vary across datasets.

Taken together with the validity, uniqueness, novelty, and cluster-coherence results, this analysis provides a complementary characterization of the generated molecules. In particular, it shows that ChemSteer's property-directed optimization is accompanied by greater retention of source-associated molecular structure than non-steered generation or global steering. This supports the use of cluster-local steering as a means of optimizing molecular properties while maintaining greater structural correspondence to the source molecules.

\section{Mapped Individual Versus Composite Steering Vectors}
\label{Appdx:individual_composite}

We additionally investigate how steering performance depends on the application of individual cluster-local vectors versus the full ChemSteer composite vector. Specifically, we compare (i) applying the individual steering vector associated with a molecule's assigned cluster, restricted to that cluster's corresponding latent-coordinate subspace, and (ii) applying the full composite steering vector constructed by superposing the cluster-local directions. This comparison examines whether restricting the intervention to the mapped cluster subspace provides an advantage over applying the composite direction across the representation.

\begin{table*}[t]
\centering
\small
\setlength{\tabcolsep}{5pt}
\caption{Comparison of mapped individual-vector and ChemSteer composite-vector steering. Results are reported as mean $\pm$ standard deviation for the top-100 property-optimized molecules and the full generated set.}
\begin{tabular}{ll lccc}
\toprule
Dataset & Evaluation & Steering Method & LogP & QED & SA \\
\midrule
\multirow{4}{*}{ChEMBL}
& \multirow{2}{*}{Top-100}
& Mapped Individual & $5.48 \pm 3.41$ & $0.93 \pm 0.00$ & $1.55 \pm 0.12$ \\
& & ChemSteer Composite & $5.24 \pm 1.19$ & $0.94 \pm 0.10$ & $1.55 \pm 0.18$ \\
& \multirow{2}{*}{Overall}
& Mapped Individual & $3.08 \pm 1.69$ & $0.67 \pm 0.17$ & $2.62 \pm 0.62$ \\
& & ChemSteer Composite & $2.46 \pm 2.63$ & $0.73 \pm 0.15$ & $3.01 \pm 0.82$ \\
\midrule
\multirow{4}{*}{MOSES}
& \multirow{2}{*}{Top-100}
& Mapped Individual & $6.46 \pm 0.43$ & $0.95 \pm 0.00$ & $1.50 \pm 0.09$ \\
& & ChemSteer Composite & $6.68 \pm 0.64$ & $0.95 \pm 0.00$ & $1.50 \pm 0.08$ \\
& \multirow{2}{*}{Overall}
& Mapped Individual & $2.56 \pm 1.03$ & $0.79 \pm 0.11$ & $2.48 \pm 0.51$ \\
& & ChemSteer Composite & $2.30 \pm 0.74$ & $0.47 \pm 0.13$ & $4.26 \pm 0.40$ \\
\midrule
\multirow{4}{*}{QM9}
& \multirow{2}{*}{Top-100}
& Mapped Individual & $2.38 \pm 0.49$ & $0.87 \pm 0.02$ & $2.34 \pm 0.32$ \\
& & ChemSteer Composite & $2.70 \pm 0.16$ & $0.92 \pm 0.01$ & $1.61 \pm 0.17$ \\
& \multirow{2}{*}{Overall}
& Mapped Individual & $0.49 \pm 1.09$ & $0.52 \pm 0.12$ & $3.86 \pm 0.89$ \\
& & ChemSteer Composite & $0.24 \pm 0.93$ & $0.53 \pm 0.15$ & $3.88 \pm 0.95$ \\
\midrule
\multirow{4}{*}{ZINC}
& \multirow{2}{*}{Top-100}
& Mapped Individual & $6.83 \pm 1.02$ & $0.94 \pm 0.00$ & $1.59 \pm 0.10$ \\
& & ChemSteer Composite & $6.82 \pm 0.71$ & $0.94 \pm 0.00$ & $1.54 \pm 0.10$ \\
& \multirow{2}{*}{Overall}
& Mapped Individual & $2.69 \pm 1.30$ & $0.74 \pm 0.14$ & $2.77 \pm 0.67$ \\
& & ChemSteer Composite & $2.45 \pm 1.59$ & $0.81 \pm 0.16$ & $2.45 \pm 0.69$ \\
\bottomrule
\end{tabular}
\label{tab:mapped_vs_composite}
\end{table*}

Table~\ref{tab:mapped_vs_composite} reports the top-100 and full set average property scores. For the top-100 molecules, the two approaches exhibit broadly comparable performance. Differences are generally small across datasets and objectives: the mapped individual vector achieves slightly higher LogP on ChEMBL, whereas the composite vector achieves slightly higher LogP on MOSES; performance on QED and SA is otherwise similar. The ZINC results are also nearly identical.

Differences are more pronounced when considering the full generated sets. The mapped individual vector achieves higher mean LogP across ChEMBL, MOSES, and ZINC, while QED and synthetic accessibility exhibit dataset-dependent trade-offs. In particular, the composite vector improves QED on ChEMBL and ZINC but performs less favorably on MOSES. Its SA scores are also worse on ChEMBL and MOSES, but better on ZINC. Thus, neither vector application strategy uniformly dominates across all datasets and objectives.

Taken together, these results indicate that applying a cluster-mapped individual vector can achieve top-performing molecular optimization comparable to the full composite intervention, while differences in the overall generated distributions depend on the dataset and optimized property. The comparison highlights that the choice between a localized subspace intervention and the composite steering direction affects not only the strongest optimized molecules but also the distribution of outcomes across generated molecules.

\section{Sensitivity to Number of Clusters \texorpdfstring{($k$)}{(k)}}
\label{Appdx: k sensitivity}

\begin{figure}[h!]
    \centering
    \includegraphics[width=0.95\linewidth]{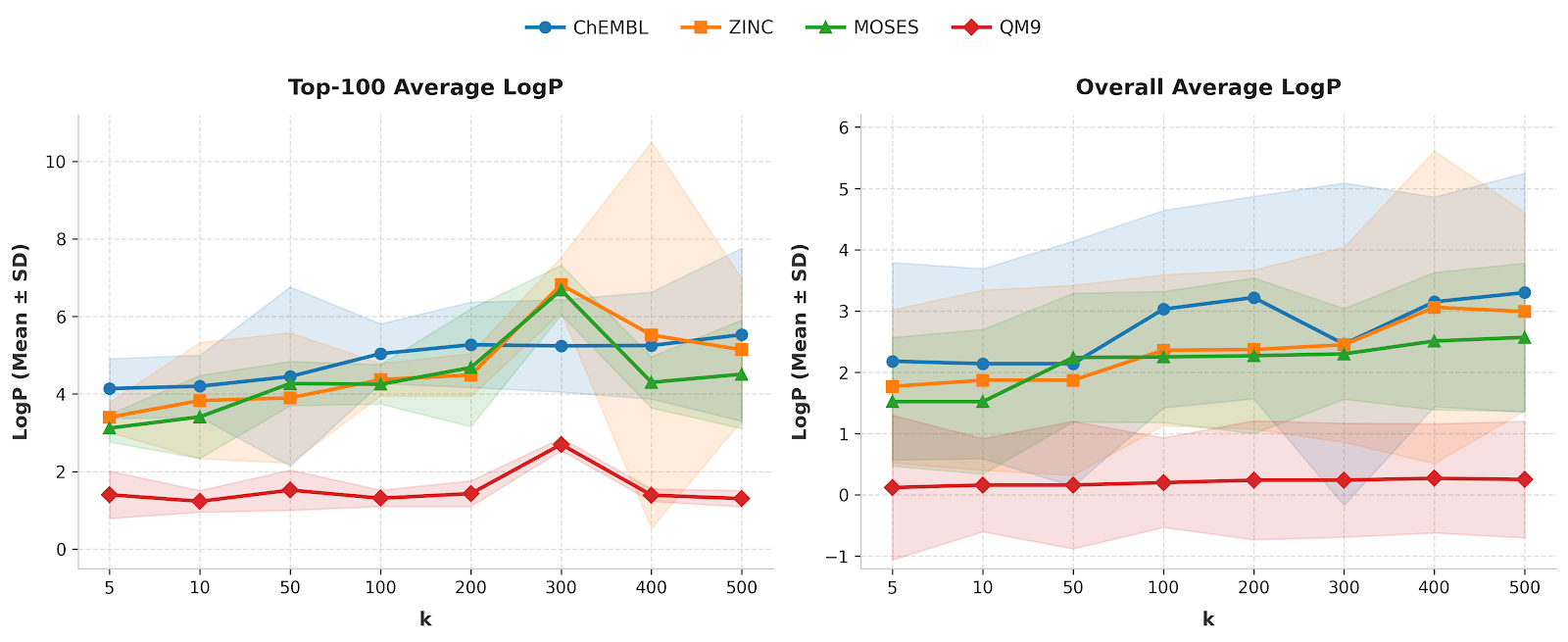}
    \caption{Sensitivity of LogP optimization to the number of clusters $k$. Mean LogP of generated molecules across ChEMBL, MOSES, QM9, and ZINC as a function of the number of clusters, evaluated over (left) the top 100 generated molecules and (right) the full generated distribution. Shaded regions indicate standard deviations. The results illustrate the dataset-dependent trade-off between finer local partitioning and the stability and expressivity of cluster-specific steering directions. The main experiments use $k=300$.}
    \label{fig:k_ablation}
\end{figure}

We perform a sensitivity analysis of ChemSteer to the number of clusters $k$, which determines the granularity of the joint molecule–coordinate partition used to construct the local steering directions. The main experiments use $k=300$. To evaluate this choice, we repeat the LogP optimization experiments for $k\in\{5,10,50,100,200,300,400,500\}$ across ChEMBL, MOSES, QM9, and ZINC. Figure \ref{fig:k_ablation} reports the resulting top-100 and overall average LogP scores.

The choice of $k$ involves a trade-off between local geometric fidelity and the stability and expressivity of the resulting steering directions. For smaller $k$, each cluster contains more molecules and generally covers a broader region of the representation manifold. When this manifold is curved, the local tangent spaces and projected property gradients can vary across a cluster, making a single cluster-level steering direction a less accurate approximation to the molecule-specific property direction. Increasing $k$ can mitigate this effect by producing more localized regions over which the local linear approximation is more appropriate.

Increasing $k$ also produces finer molecule–coordinate partitions and can restrict the coordinate support available to each local intervention. Although more localized supports may reduce irrelevant perturbations, overly restrictive supports may exclude dimensions needed to express the desired property direction. Moreover, smaller clusters provide fewer molecular observations for estimating each local steering vector, potentially increasing estimation variance. Thus, increasing $k$ does not necessarily improve steering monotonically because finer partitions can better accommodate geometric variation, but may simultaneously reduce the statistical stability and effective expressive capacity of the local interventions.

The empirical results reflect this trade-off. For top-100 optimization, $k=300$ achieves the highest average LogP on MOSES (6.68), QM9 (2.70), and ZINC (6.82), while ChEMBL achieves a comparable value at $k=300$ (5.24) to its maximum at $k=500$ (5.53). For the overall generated distributions, the best-performing values occur at $k=500$ for ChEMBL and MOSES and $k=400$ for QM9 and ZINC. The different trends for top-100 and overall averages indicate that partition granularity can affect the strongest optimization outcomes differently from the behavior of the full generated distribution.

\section{Generation Ablation of the Joint Molecule-Coordinate Partition}
\label{Appdx: joint partition}

To directly evaluate the contribution of the joint molecule-coordinate partition to generation performance, we compare ChemSteer against four randomized partitioning controls. These controls are constructed using the same procedure as ChemSteer, while selectively randomizing the molecule clusters, coordinate blocks, or their correspondence. The controls are: (1) Random (both): Both the molecule clusters and coordinate blocks are randomized; (2) Random (columns): The molecule clusters are retained, while the coordinate blocks are randomized; (3) Random (rows): The coordinate blocks are retained, while the molecule clusters are randomized; and (4) Shuffled pairing: Both the original molecule clusters and coordinate blocks are preserved, but their correspondence is randomly permuted.

The shuffled-pairing control is particularly informative because it preserves the marginal molecule and coordinate partitions, including their respective size distributions and the overall sparsity structure. It changes only which coordinate block is associated with each molecule cluster. Thus, this comparison isolates the contribution of the specific joint molecule coordinate assignment, independently of the individual partition structures.

All conditions use the same construction procedure and matched perturbation norms. Randomized controls are evaluated across multiple randomizations to account for variability due to the random partition assignments. Generation was performed on the full 15,000-molecule evaluation set used in our other experiments. We report the overall property means and standard deviations for these generated molecules. Results are provided in Tables~\ref{tab: joint ablation}.

\begin{table}[t]
\centering
\small
\setlength{\tabcolsep}{8pt}
\renewcommand{\arraystretch}{1.15}
\begin{tabular}{llccc}
\toprule
Dataset & Condition & LogP & QED & SA \\
\midrule
\multirow{5}{*}{ChEMBL}
& \textbf{ChemSteer}    & $\mathbf{2.640 \pm 1.238}$ & $\mathbf{0.733 \pm 0.140}$ & $\mathbf{2.959 \pm 0.838}$ \\
& Random (both)         & $1.819 \pm 0.584$ & $0.288 \pm 0.109$ & $4.548 \pm 1.492$ \\
& Random (columns)      & $1.899 \pm 0.669$ & $0.524 \pm 0.054$ & $4.363 \pm 0.782$ \\
& Random (rows)         & $1.443 \pm 0.870$ & $0.427 \pm 0.048$ & $4.225 \pm 0.456$ \\
& Shuffled pairing      & $1.742 \pm 1.010$ & $0.525 \pm 0.046$ & $4.312 \pm 0.814$ \\
\midrule
\multirow{5}{*}{MOSES}
& \textbf{ChemSteer}    & $\mathbf{2.389 \pm 0.655}$ & $\mathbf{0.493 \pm 0.032}$ & $\mathbf{3.917 \pm 0.576}$ \\
& Random (both)         & $-0.086 \pm 0.785$ & $0.356 \pm 0.028$ & $5.016 \pm 0.719$ \\
& Random (columns)      & $-0.249 \pm 0.747$ & $0.364 \pm 0.027$ & $4.827 \pm 0.659$ \\
& Random (rows)         & $-0.295 \pm 0.739$ & $0.384 \pm 0.044$ & $5.211 \pm 1.278$ \\
& Shuffled pairing      & $-0.049 \pm 0.807$ & $0.343 \pm 0.035$ & $4.979 \pm 0.691$ \\
\midrule
\multirow{5}{*}{QM9}
& \textbf{ChemSteer}    & $\mathbf{0.243 \pm 0.882}$ & $\mathbf{0.543 \pm 0.124}$ & $\mathbf{3.786 \pm 0.947}$ \\
& Random (both)         & $-0.613 \pm 0.738$ & $0.370 \pm 0.173$ & $4.450 \pm 0.179$ \\
& Random (columns)      & $-0.621 \pm 0.740$ & $0.391 \pm 0.169$ & $4.146 \pm 0.688$ \\
& Random (rows)         & $-0.219 \pm 0.919$ & $0.335 \pm 0.082$ & $4.594 \pm 0.823$ \\
& Shuffled pairing      & $-0.848 \pm 0.831$ & $0.092 \pm 0.007$ & $4.665 \pm 0.593$ \\
\midrule
\multirow{5}{*}{ZINC}
& \textbf{ChemSteer}    & $\mathbf{2.538 \pm 0.780}$ & $\mathbf{0.821 \pm 0.089}$ & $\mathbf{2.429 \pm 0.470}$ \\
& Random (both)         & $1.161 \pm 0.332$ & $0.507 \pm 0.023$ & $4.023 \pm 1.184$ \\
& Random (columns)      & $1.120 \pm 0.726$ & $0.516 \pm 0.086$ & $3.903 \pm 1.325$ \\
& Random (rows)         & $1.652 \pm 0.777$ & $0.527 \pm 0.081$ & $4.470 \pm 1.048$ \\
& Shuffled pairing      & $-0.652 \pm 1.423$ & $0.482 \pm 0.112$ & $5.452 \pm 0.906$ \\
\bottomrule
\end{tabular}
\caption{Comparison of ChemSteer against random and shuffled-pairing controls across four molecular datasets. Results are reported as mean $\pm$ standard deviation.}
\label{tab: joint ablation}
\end{table}

Across all four datasets and all three properties, ChemSteer achieves the best mean performance among the five conditions, yielding the highest LogP and QED and the lowest SA in all 12 dataset-property comparisons. This advantage is consistent across the four randomized controls, including the shuffled-pairing condition. 
The shuffled-pairing comparison provides the most direct evidence for the importance of the joint partition. Because this control preserves both marginal partitions and their size and sparsity structure, its degradation relative to ChemSteer indicates that the individual molecule and coordinate partitions alone are insufficient to reproduce the observed generation performance. Rather, the specific correspondence between molecule clusters and coordinate blocks contributes meaningfully to the effectiveness of the resulting local steering directions and their composition into a global intervention.

The independently randomized controls provide complementary evidence that neither the molecule partition nor the coordinate partition alone is sufficient to recover the same performance. Taken together, these generation-level ablations support the contribution of the structured joint molecule-coordinate partition beyond arbitrary decompositions with comparable block structure and sparsity.

\section{Computer Resources}
\label{Appdx: computer resources}

All experiments were run on either CPU or NVIDIA H200 GPUs. ChemSteer requires no model training or fine-tuning; the primary computational costs are (1) representation extraction, (2) spectral co-clustering, and (3) steered generation. For a dataset of 15,000 molecules, representation extraction from SmileyLlama (layer 24) takes approximately $5-6$ hours, spectral co-clustering with 300 clusters takes approximately $5$ minutes using scikit-learn's SpectralCoclustering, and generation of 15,000 steered molecules takes approximately $5-6$ hours. Total wall-clock time per dataset-property pair is approximately 12 hours.

\end{document}